\pdfoutput=1
\documentclass[11pt]{article}

\usepackage[margin=1in]{geometry}
\usepackage{amsmath,amssymb,amsthm,mathtools}
\usepackage{microtype}
\usepackage{needspace}
\usepackage{enumitem}
\usepackage{graphicx}
\usepackage{subcaption}
\usepackage{xcolor}
\usepackage{tikz}
\usetikzlibrary{arrows.meta,decorations.pathreplacing,calc,shapes.geometric}
\usepackage[round,authoryear]{natbib}
\usepackage[hidelinks]{hyperref}
\let\cite\citep

\makeatletter
\renewcommand{\fps@figure}{t}
\makeatother

\definecolor{frontierblue}{HTML}{0072B2}
\definecolor{arbitragered}{HTML}{D55E00}
\definecolor{wrong}{HTML}{BB3E40}
\definecolor{correct}{HTML}{DCEAD5}
\definecolor{softgray}{HTML}{777777}

\theoremstyle{plain}
\newtheorem{theorem}{Theorem}[section]
\newtheorem{lemma}[theorem]{Lemma}
\newtheorem{proposition}[theorem]{Proposition}
\newtheorem{corollary}[theorem]{Corollary}
\theoremstyle{definition}
\newtheorem{definition}[theorem]{Definition}
\newtheorem{hypothesis}[theorem]{Hypothesis}
\theoremstyle{remark}
\newtheorem{remark}[theorem]{Remark}

\newcommand{\cM}{\mathcal M}
\newcommand{\cB}{\mathcal B}
\newcommand{\E}{\mathbb E}
\newcommand{\R}{\mathbb R}
\newcommand{\err}{\operatorname{err}}
\newcommand{\agree}{\operatorname{same-err}}
\newcommand{\acc}{\operatorname{acc}}
\newcommand{\KL}{\operatorname{KL}}
\newcommand{\1}{\mathbf 1}
\let\Pr\relax
\DeclareMathOperator{\Pr}{Pr}
\newcommand{\proofstep}[1]{\par\smallskip\noindent\textit{#1.}\enspace}

\title{The AI Efficient Market Hypothesis:\\ Ensemble Arbitrage and Model Monoculture\footnote{The proofs and experimental results in this work were obtained with the assistance of OpenAI, Anthropic, and Google models. The authors have checked all technical material and written the expository content themselves. The authors take full responsibility for any errors.}}
\author{%
Surbhi Goel$^{1}$ \qquad Meena Jagadeesan$^{1}$ \qquad Michael Kearns$^{1}$\\[0.35em]
Sophia Pi$^{1}$ \qquad Aaron Roth$^{1,2}$\\[0.85em]
\small $^{1}$University of Pennsylvania\qquad \small $^{2}$Resolution}
\date{}

\begin{document}
\pagestyle{plain}
\maketitle

\begin{abstract}
In a competitive market for AI models, should it be possible to substantially outperform the best single model at a given price simply by combining cheaper models already on the market? Motivated by the no-arbitrage principle underlying the efficient market hypothesis from finance and economics, we formulate the \emph{AI Efficient Market Hypothesis} (AIEMH): at any snapshot in time, simple ensembling methods that respect a given per-query inference budget should yield little improvement over the single-model cost--performance frontier at that budget. We investigate what assuming the AIEMH implies about the underlying models on or near the frontier, and show across three common families of ensembles---voting, routing, and verified selection---that a no-arbitrage condition forces concrete forms of \emph{model monoculture}.

Specifically, a lack of arbitrage opportunities using voting ensembles implies that the mistakes of jointly affordable models must be concentrated on a small fraction of queries and forces them to share a large \emph{hard core} of mutually difficult queries. A lack of arbitrage opportunities under routing ensembles precludes the existence of specialist models with substantial advantages on common, recognizable query categories.
A lack of arbitrage opportunities using selection with a reliable verifier or judge forces high rates of systemic failure in which all models err on nearly the same queries.

Together, these results offer a market-based explanation for correlated model failures that applies even for models that do not share the same training data or architecture. We study five quarterly snapshots of commercial language models on the MMLU benchmark, which validates our theoretical findings. We observe small arbitrage gaps, as well as the structural properties our theory predicts from these small gaps: strongly concentrated errors, large shared hard cores, and limited specialization.
\end{abstract}

\section{Introduction}

\label{sec:intro}
\begin{figure}[!ht]
    \centering
        \begin{tikzpicture}
            \node[inner sep=0] (frontier) {\includegraphics[width=0.8\linewidth]{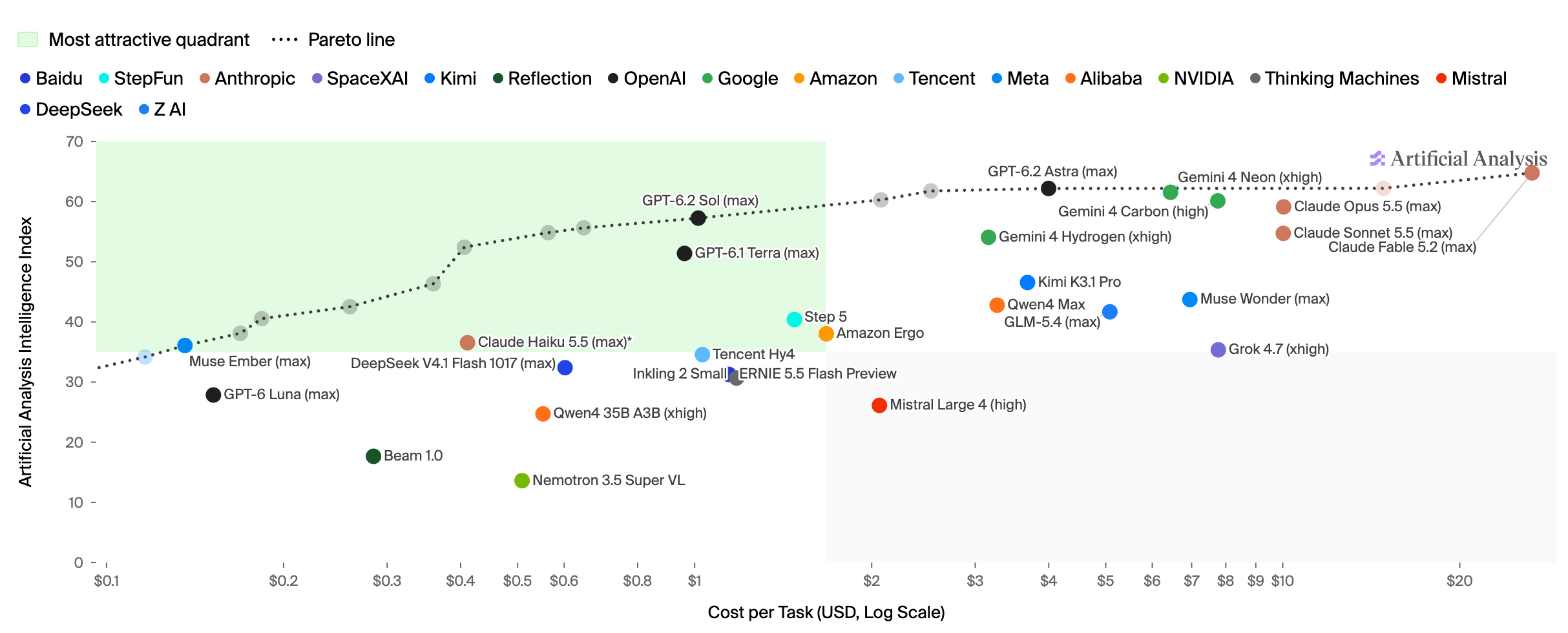}};
            \fill[white] ([xshift=-0.065\linewidth]frontier.south east)
                rectangle ([yshift=0.057\linewidth]frontier.south east);
        \end{tikzpicture}
    \caption{
    A sample Pareto frontier of current foundation models from the website \href{https://artificialanalysis.ai/models/}{\underline{Artificial Analysis}}. The x-axis measures model inference cost on a log scale, while the y-axis measures model performance. Our later frontiers measure model error rather than accuracy and thus are inverted. 
    }
    \label{fig:intro-frontier-monoculture}
\end{figure}

There is now a highly competitive commercial market for general-purpose foundation models. The participants in this market include frontier labs such as OpenAI and Anthropic, large technology companies such as Alphabet and Meta, and a growing set of organizations releasing open-weight models served by third-party cloud providers. Downstream of the model providers sits an ecosystem of routing layers, harnesses, and orchestration tools that make it easy for users and developers to combine multiple models.

To be sure, this industry is far from mature or settled---the rapid advance in the capabilities of frontier models in mathematics alone over the last six months has surprised even experts. Even so, it is both interesting and useful to ask what a mature, stable model market looks like at a snapshot in time, and what structural properties of the underlying models that stability entails. In this paper, we formulate and explore this question both theoretically and empirically in a setting centered on \emph{model arbitrage}.

Our starting point is the \emph{Efficient Market Hypothesis} (EMH) from financial economics \cite{fama1970}. While the EMH has many formulations of differing strength and generality, a common implication is \emph{no arbitrage}: there should not be feasible, risk-free trades that yield positive expected profits after accounting for all costs. We formulate an analogue for model markets, which we call the \emph{AI Efficient Market Hypothesis} (AIEMH). Informally, in a mature market for AI models, there should similarly be no cheap, profitable arbitrages---now over simple methods of \emph{combining} AI models. More specifically, for a given task or benchmark, we consider the \emph{cost--performance frontier} (or efficient frontier) of currently available models: the lowest error obtainable for any given per-query budget, measured by inference cost in dollars (see Figure~\ref{fig:intro-frontier-monoculture} for an example of such a frontier for current models). Because API prices across commercial models span more than two orders of magnitude, a provider  can often afford to query multiple cheaper models in place of a single expensive one, and would have incentive to do so if this strategy could deliver lower error at the same price. The AIEMH posits that, at any snapshot in time, it should not be possible to significantly improve on the single-model efficient frontier using simple model ensembling methods that fall within the same overall budget. This is because if such an easy improvement existed, a provider could package and sell the ensemble directly, competing away this ``arbitrage'' opportunity.

\begin{figure}[t]
    \centering
    \includegraphics[height=2in]{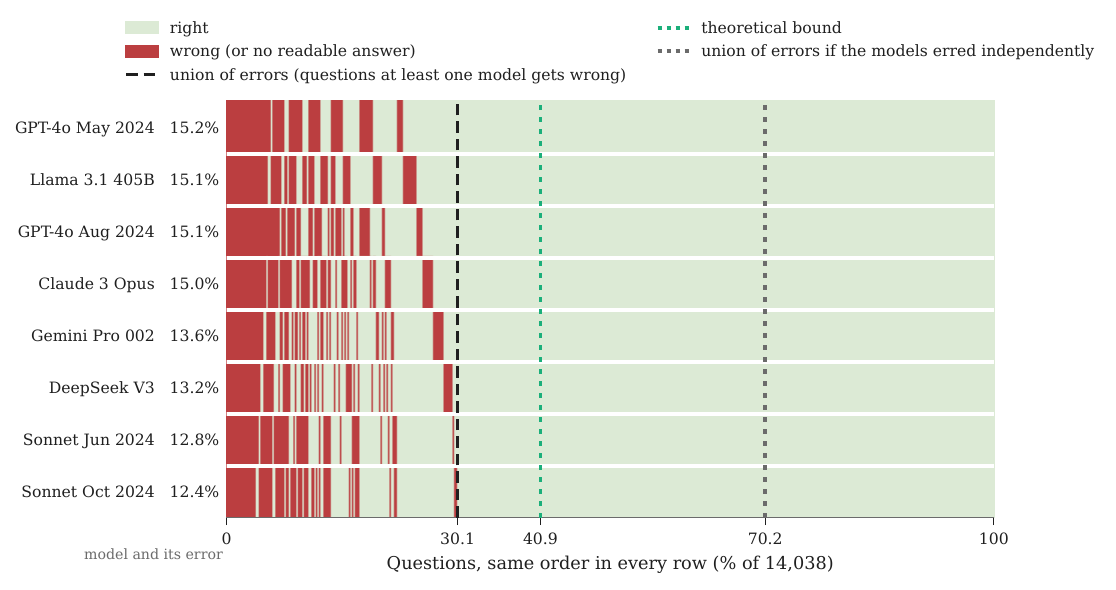}\hfill
    \includegraphics[height=1.9in]{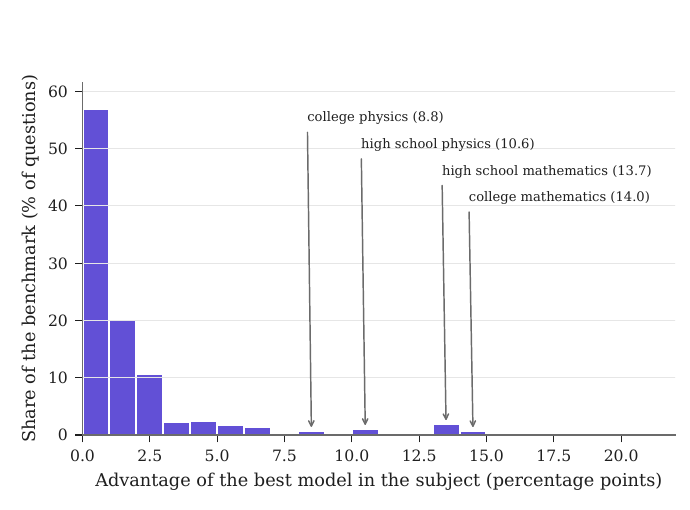}
    \caption{Model monoculture in the January 2025 market on MMLU. \textbf{Left:} As predicted by our theoretical results for voting ensembles, the errors (red bars) of the eight most accurate frontier models are strongly concentrated on a common set of queries. \textbf{Right:} As predicted by our theoretical results for routing, specialist advantages are small: on subjects covering most of the benchmark, the best model on the subject is within a few percentage points of the best model overall. Each blue bar represents a different MMLU topic. See Section~\ref{sec:exp-structure} for details.}
    \label{fig:intro-monoculture}
\end{figure}

The central question we investigate is what the AIEMH implies about the common structure of commercially viable models: \emph{for each of several common ensembling methods, what does assuming the non-existence of arbitrage opportunities imply about the models at or near the efficient frontier?} We analyze three broad categories of ensembling methods---voting, routing, and verified selection---and show that in every case, assuming the AIEMH implies a concrete form of \emph{model monoculture}, meaning strong correlation or structural similarity among models near the frontier (see Figure~\ref{fig:intro-monoculture} for an experimental visualization).
There is already a large literature studying how shared training data, architectures, and optimization procedures can produce similar models (either organically or by design). Our work provides a complementary, market-based explanation: once ensemble arbitrage is eliminated by competition, jointly affordable models cannot retain large amounts of complementary signal, even if they have very different architectures and were trained on different data.

\subsection{Overview of our results}
For a given ensemble class and per-query budget $B$, we measure the violation of the no-arbitrage condition by the \emph{arbitrage gap}---the largest reduction in error achievable by an affordable ensemble in the class over the best single model costing at most $B$ (formal definitions in Section~\ref{sec:setup}). Under the $\varepsilon$-no-arbitrage assumption, this gap is at most $\varepsilon$. Our theoretical results then follow from a common recipe. First, we identify a condition on a collection of models that would allow a particular type of ensemble of them to provably increase accuracy sufficiently to violate the $\varepsilon$-no-arbitrage assumption. We then conclude by contrapositive that if the $\varepsilon$-no-arbitrage assumption is satisfied, the set of models in the market \emph{cannot} satisfy that condition. Hence the simplicity of the ensembling methods we study is a strength of our approach rather than a weakness: our structural conclusions follow from the \emph{failure} of these ensembling methods to produce commercially valuable improvements in model performance. We execute this recipe across two classes of voting ensembles, as well as routing and verified selection.

\paragraph{Weighted plurality voting and error concentration (Section~\ref{sec:voting}).}
 In a weighted plurality vote, each model in a group receives a fixed non-negative weight which it contributes as a ``vote'' towards the label it predicts: the voting rule outputs the answer with the greatest total weight. We show that no-arbitrage for weighted plurality ensembles---and in fact even for a much narrower subclass we call \emph{unanimous corrections}, which keep a default model's answer unless all other models in the group unanimously agree on a different answer---forces \emph{error concentration} (Theorem~\ref{thm:voting-emh}). Under an exact no-arbitrage assumption, any jointly affordable group of models that match the frontier error rate must confine all of their errors to a fraction of the dataset that is at most twice the frontier error rate, regardless of group size. For example, five such $90\%$-accurate models must all answer correctly on a common set of at least $80\%$ of queries (rather than spreading their errors evenly), and whenever they disagree, at least half of the models err together on average (Corollary~\ref{cor:voting-shared}).

\paragraph{Generalized weighted votes and hard cores (Section~\ref{sec:shared-ambiguity}).}
A model that is consistently \emph{wrong} provides signal about the right answer (in the binary case, predict the opposite!), but cannot contribute usefully under weighted plurality voting. A richer ensembling class called \emph{generalized weighted voting} is able to exploit this kind of signal by allowing models' predictions to contribute votes for labels different from themselves. In the binary case, this simply corresponds to letting the weighted plurality vote use negative weights. For $k$-class prediction problems it additionally requires specifying a remapping of the labels for each model. Although this is a modest generalization of weighted plurality voting, its (assumed) failure to provide additional arbitrage opportunities lets us derive stronger consequences for model monoculture. 

On binary tasks, whenever the best affordable ensemble in this class makes errors, every affordable group of models must share a \emph{hard core}: a weighted subset of queries, of mass at least twice the best affordable ensemble's error, on which every model in the group is right only half the time (i.e. no better than random guessing)---even conditional on its output. We extend this characterization to $K$-class prediction (Theorem~\ref{thm:multi-core}), showing that every affordable group shares a multiclass hard core of mass at least $\frac{K}{K-1}$ times the remaining error, on which no model's answer--label statistics can distinguish the true labels from an incorrect alternative labeling. We also give a ``marketwise'' hard core theorem which produces a single weighting of queries that simultaneously constrains every model in the market, pushing models closer to chance (or indistinguishability) the cheaper they are relative to the budget (Theorem~\ref{thm:multi-price}).

\paragraph{Routing and model specialization (Section~\ref{sec:routing}).}
We next study ensembling methods that leverage additional information. A \emph{router} observes a cheap signal about the query (such as the topic or task, e.g. coding, proving a theorem, summarizing a document, etc.) and dispatches it to a chosen model. No-arbitrage assumptions on this class of ensembles imply limits on how much any specialist model can outperform the best overall model on common, cheaply recognizable categories (Proposition~\ref{prop:specialists}). 
In practice, users often select different models for visibly different tasks (for instance, programmers and designers may already gravitate to different models), so a router that merely separates those groups creates no real arbitrage. We capture this with a weaker \emph{segmented-market} no-arbitrage condition, under which specialization is bounded only \emph{within} each user segment rather than across segments (Proposition~\ref{prop:specialists-segmented}).

\paragraph{Verified selection and systemic failure (Section~\ref{sec:verification}).}
Finally, we consider ensembles based on a \emph{selector}, which queries a group of models and uses an external verifier or judge to select from their candidate answers. When the verifier or judge is inexpensive and reliable, a no-arbitrage assumption on this class of ensembles implies tighter error concentration, and directly lower-bounds the \emph{systemic failure rate}---the fraction of queries on which every model in the group fails together (Proposition~\ref{prop:verification}).
\paragraph{Empirical illustration (Section~\ref{sec:empirical}).}
Because our structural bounds depend only on observable model errors, prices, and arbitrage gaps, they yield directly testable predictions. We evaluate both the AIEMH and its structural consequences across five quarterly market snapshots of commercial language models (2024--2025) on the MMLU benchmark, combining query-level responses from HELM~\cite{liang2023helm} with historical API prices. Across snapshots, measured arbitrage gaps are modest even when ensembles are chosen in hindsight, with the AIEMH holding most tightly for coarse-grained (supercategory) routing, followed by unanimous correction and then fine-grained (subject) routing (Figure~\ref{fig:exp-gaps}). Consistent with the theory---and often more strongly than our bounds require---near-frontier models exhibit pronounced monoculture: in January 2025, the eight most accurate models err collectively on only about $30\%$ of queries, compared to $70\%$ if their errors were independent (Figure~\ref{fig:exp-concentration}); their shared hard core is nearly as large as that of the single best model alone (Figure~\ref{fig:exp-hardcore}); and specialist advantages over the best overall model are negligible outside a few small STEM subjects (Figure~\ref{fig:exp-specialization}).

\subsection{Related work}

Our work relates to the literature on ensembling in market settings, algorithmic monoculture, and hardcore lemmas.

\paragraph{The classical efficient market hypothesis and trade arbitrage.}
We take inspiration from the efficient market hypothesis in finance, under which prices reflect available information, leaving little scope for traders to use that information to earn persistent excess returns~\cite{fama1970}. Classical no-arbitrage results impose structural restrictions on assets: for example, in the standard finite-state, frictionless setting, there exists a common reweighting of possible joint returns under which every asset's expected return equals the risk-free return~\cite{dybvigross2003}. Related results link expected returns to common-factor exposures under additional factor and diversification assumptions~\cite{ross1976}, or to covariance with the market portfolio under additional equilibrium assumptions~\cite{sharpe1964}. In our work, the underlying objects are AI models rather than financial assets, and we study model ensembles rather than trading portfolios.

\paragraph{Arbitrage in AI markets.} Related work has also studied arbitrage in AI model markets. In model pricing, a seller can rule out arbitrage by setting prices so that matching a model's accuracy by combining cheaper models costs at least as much as buying it directly~\cite{chen2019pricing}. For language model APIs, routing queries to different models or selectively calling a second model can reduce the average cost of achieving a given level of performance~\cite{chen2024frugalgpt, ong2025routellm}, although \citet{zhang2026predictable} bound the gain from predicting whether a model will answer a query correctly by the model's suboptimality together with the gain available from the predictor's added capacity. Such combinations are now also sold as products \cite{sakana2026fugu}. 

Perhaps most closely related to our work, \citet{olmedo2026} formalize a notion of computational arbitrage in AI markets, and investigate the availability of arbitrage in the context of software engineering, and theoretically study its economic implications on consumer prices and provider revenue; \citet{okati2026circumventing} show that finding an optimal arbitrage strategy is NP-hard in general. 

While these works document evidence that arbitrage opportunities exist in current markets, we
expect that as the market matures, such opportunities will become more scarce. We therefore take no-arbitrage as a hypothesis and study the structural implications for the models on the market.

\paragraph{Algorithmic monoculture and model multiplicity.} We contribute to a rich line of work on \textit{algorithmic monoculture} \cite{kleinberg2021monoculture, creel2022leviathan} and model multiplicity \cite{marx2020multiplicity, black2022multiplicity}.  
In the context of large language models, several works have empirically measured the extent to which models tend to make correlated mistakes \cite{kim2025correlated, goel2025great, gorecki2025monoculture, wu2024generative}. While prior empirical work typically measures monoculture via pairwise error correlation between models, we study groupwise structures (concentrated error unions, shared hard cores, and joint systemic failures) and show implications for pairwise error correlation in Section~\ref{sec:voting}. 

Monoculture is typically attributed to properties of the learning pipeline. Common explanations include shared training data~\cite{mccoy2019right, geirhos2021partial, bommasani2022monoculture}, shared architectures~\cite{geirhos2020beyond, kim2025correlated} or pretrained models~\cite{bommasani2021foundation}, and common practices~\cite{mania2019similarity}. 
Other works provide alternate learning-based explanations for when independent samples lead to similar models  \cite{impagliazzo2022reproducibility, eaton2026anchoring}.
In contrast, our work provides a market-based explanation for monoculture, showing how it is implied by forms of the AIEMH without needing any shared architecture, training data, or learning pipeline. 

A related line of work studies when competition among model providers can create incentives for monoculture versus differentiation. These works show how factors such as the quality of data representations \cite{jagadeesan2023bayesrisk}, the temperature of the model \cite{raghavan2024competition}, leaderboard objectives \cite{donahue2026aggregation, raman2026leaderboards}, and repeated interaction~\cite{collina2025emergent} shape model-provider incentives to create similar versus distinct predictors. \citet{dasaratha2025markets} show that even symmetric firms may choose different forecasting methods when a buyer can combine their predictions in a weighted average. Like these works, we study when monoculture arises in model-provider markets. However, a key difference is that we take the models in the market as given and study what no-arbitrage for ensembles implies about the models in the market.

\paragraph{Hardcore lemmas.}
Our hard-core results in Section~\ref{sec:shared-ambiguity} draw on the classical connection between weak learning, boosting, and hard distributions for Boolean functions~\cite{impagliazzo1995,klivansservedio2003}. Our multiple-choice benchmarks require multiclass versions, but earlier multiclass extensions assume hardness against small circuits~\cite{lee2011computational,li2025hardness}, which no-arbitrage does not imply since it only restricts affordable ensembles of the models' answers. We instead define a multiclass hard core via an incorrect alternative key that preserves each model's confusion matrix, and characterize its maximum mass using multiclass hinge-loss duality. Independently and concurrently, \citet*{gopalan2026masking} develop a broader framework via \emph{masking channels} that recovers this duality and extends to other losses and approximate indistinguishability. For our market setting, we additionally show how to round the resulting hinge-loss predictor into a generalized weighted vote on the same group of models, so that no-arbitrage applies at the original budget.

\section{The Frontier and the Hypothesis}
\label{sec:setup}

In this section, we formalize the market for AI models, its
cost--performance frontier, and the efficient market hypothesis.

\paragraph{Market and benchmark.}
We consider a market of AI models, denoted by the finite set $\cM$, in
which users can choose among different model providers. Each model
$h\in\cM$ takes in a query $x$ and returns an answer $h(x)$ at a price
of $c_h\ge0$ per query. We evaluate only this final answer and ignore
any intermediate reasoning.

We use a benchmark of $n$ query--answer pairs
$(x_1,y_1),\ldots,(x_n,y_n)$, where $y_i$ is the correct answer to $x_i$
(e.g., multiple-choice questions and their answer key). Let $(X,Y)$ denote a random sample from the empirical distribution: in particular, it equals $(x_i,y_i)$ with probability $1/n$ for each
$i \in [n]$. Now we can measure the \emph{error} of any \textit{prediction rule} $f$ which maps from queries to answers as
\[
 \err(f)=\Pr[f(X)\ne Y],
\]
where the randomness is over $(X,Y)$ and the randomness of $f$. In particular, for each model $h \in \cM$, the error on the benchmark is $p_h:=\err(h)$.

\begin{figure}
\centering
\begin{tikzpicture}[x=0.96cm,y=0.94cm,>=Latex,
    every node/.style={font=\footnotesize},
    guide/.style={densely dotted,softgray!75,line width=0.45pt}]
  \draw[->,line width=0.55pt] (0,0) -- (9.8,0);
  \draw[->,line width=0.55pt] (0,0) -- (0,4.15);
  \node[below] at (4.9,-0.39) {price per query};
  \node[rotate=90] at (-0.46,2.05) {error rate};

  \coordinate (origin) at (0,0);
  \coordinate (model) at (2.30,3.35);
  \coordinate (frontier) at (5.45,2.00);
  \coordinate (ensemble) at (5.45,1.15);
  \draw[guide] (model |- origin) -- (model);
  \draw[guide] (frontier |- origin) -- (frontier);
  \draw[guide] (model) -- (model -| frontier);
  \node[below] at (model |- origin) {$c_h$};
  \node[below] at (frontier |- origin) {$B$};

  \foreach \point in {(1.85,3.20),(2.75,3.15),(3.55,2.60),(4.25,3.00),(4.90,2.35),
                       (6.90,3.05),(7.85,2.70),(8.55,3.45),(9.20,2.85)}
    \fill[softgray!45] \point circle (1.7pt);
  \draw[frontierblue,line width=1.2pt] (0,3.72) -- (1.55,3.72)
      -- (1.55,2.85) -- (3.00,2.85) -- (3.00,2.00) -- (8.80,2.00)
      -- (8.80,1.50) -- (9.50,1.50);
  \foreach \point in {(1.55,2.85),(3.00,2.00),(8.80,1.50)}
    \fill[frontierblue] \point circle (2.1pt);
  \draw[arbitragered,line width=1.2pt] (4.55,2.00) -- (4.55,1.15) -- (9.50,1.15);

  \fill[black!75] (model) circle (2.1pt);
  \node[above right=1pt,inner sep=2pt] at (model) {model $h$, error $p_h$};
  \draw[<->,black!70,shorten <=1pt,shorten >=2pt]
       (frontier) -- node[right=3pt] {$\delta_h(B)$} (model -| frontier);
  \draw[<->,arbitragered,shorten <=2pt,shorten >=2pt]
       (frontier) -- node[right=3pt,text=arbitragered!85!black] {$\Delta_{\mathcal F}(B)$} (ensemble);
  \node[anchor=south west,frontierblue,inner sep=2pt] at (5.85,2.00)
       {single-model frontier $R(B)$};
  \node[diamond,fill=arbitragered,draw=white,inner sep=2.0pt] at (4.55,1.15) {};
  \node[anchor=east,text=arbitragered!85!black,inner sep=2pt] at (4.40,1.15) {ensemble};
  \node[anchor=north west,text=arbitragered!85!black,inner sep=2pt] at (5.85,1.15)
       {ensemble frontier $R_{\mathcal F}(B)$};
\end{tikzpicture}
\caption{The cost--performance frontier (dots are models) and the arbitrage gap. At budget $B$, the best single model has error $R(B)$ and the best affordable ensemble (diamond) has error $R_{\mathcal F}(B)$. The difference is the arbitrage gap $\Delta_{\mathcal F}(B)$, which is at most $\varepsilon$ under $\varepsilon$-no-arbitrage. Model $h$ costs $c_h$ and has excess error $\delta_h(B)=p_h-R(B)$, measured at budget $B$, not at its own price.}
\label{fig:frontier}
\end{figure}
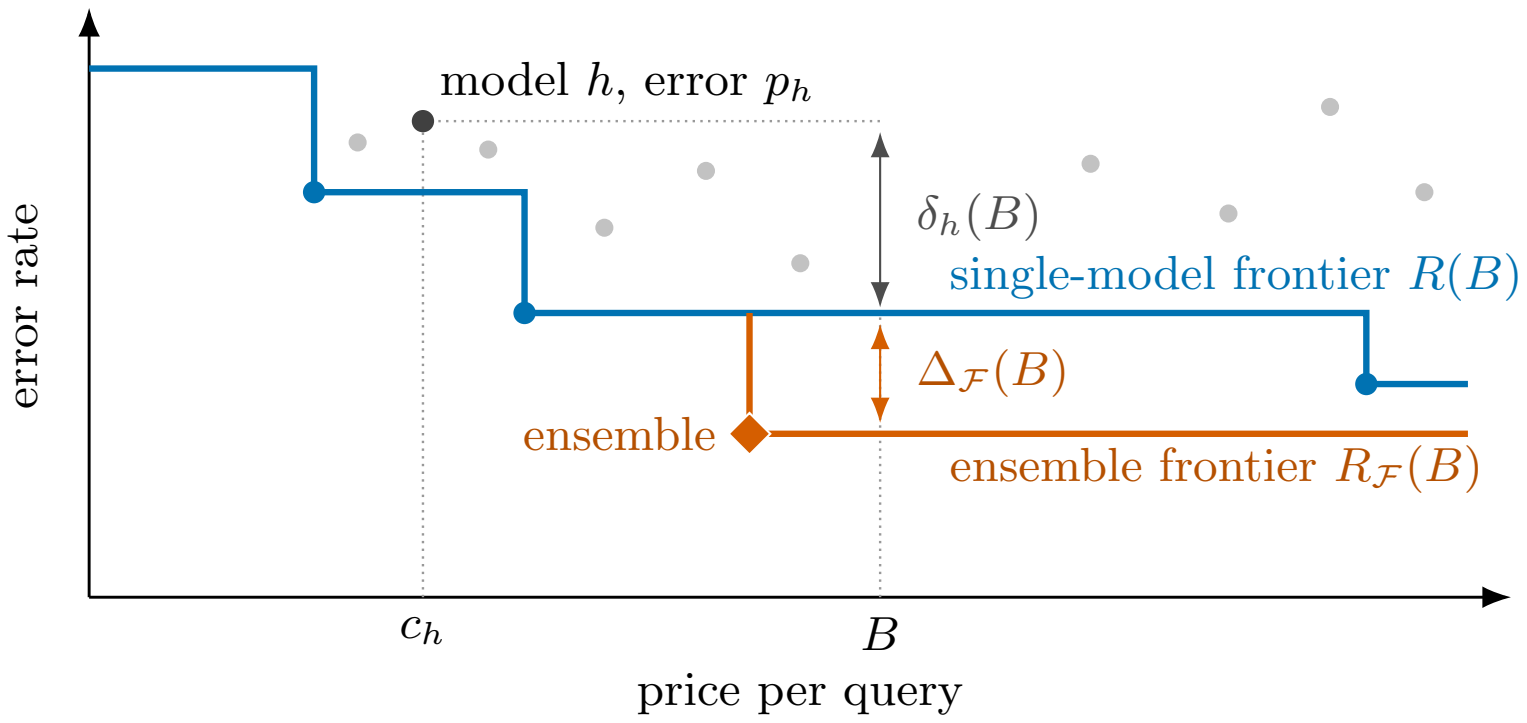

\paragraph{Cost--performance frontier.}
A user with a budget of $B\ge0$ per query can afford the models
$\cM_B=\{h\in\cM:c_h\le B\}$. The \emph{cost--performance frontier}
characterizes the best performance achievable by any affordable model at each budget $B$, that is, 
\[
 R(B)=\min_{h\in\cM_B}p_h.
\]
To ensure that this is well-defined for all budgets $B\ge0$ (and to reflect the trivial baseline on imbalanced tasks), we assume that $\cM$ contains, at price zero, the constant rules that give the same answer to every query.
We say that a model $h\in\cM_B$ has \emph{excess error} $\delta_h(B)=p_h-R(B)$ at budget $B$. 
Figure~\ref{fig:frontier} gives an illustrative visualization of this frontier. 

\paragraph{Ensembles.}
A provider can also offer an \emph{ensemble}, that is, a prediction rule that calls several models in the market and combines their answers using some aggregation rule. For example, a natural prediction rule is \textit{plurality voting}, which counts the number of votes for each answer and chooses the one that receives the highest count, breaking ties arbitrarily. Note that a model in $\cM$ may itself be an ensemble offered through a single call. In that case, we treat it as a single model.

We quantify the cost of an ensemble on a given query as the total price of the models it calls on that query, plus any additional cost of combining their answers. We say that an ensemble is affordable at budget $B$ if this cost is at most $B$ on every query. For ensembles such as voting (Sections~\ref{sec:voting}--\ref{sec:shared-ambiguity}) that call every model in a group $G \subseteq \cM$, we write $C(G) = \sum_{h \in G} c_h$ for the total cost of the group, and we say that $G$ is \textit{affordable} at budget $B$ if $C(G) \leq B$. 
Routers, however, only call one of their models on each query; we define their cost in Section~\ref{sec:routing}. For an \emph{ensemble class} $\mathcal F$, we write $\mathcal F(B)$ for the ensembles in $\mathcal F$ that are affordable at budget $B$, and denote their lowest error by
\[R_{\mathcal F}(B)=\inf_{f\in\mathcal F(B)}\err(f).\]
We set $R_{\mathcal F}(B)=+\infty$ if $\mathcal F(B)$ is empty. 

\paragraph{Arbitrage gap for ensembles and AIEMH.}
For an ensemble class $\mathcal F$, the \emph{arbitrage gap} measures how much the best affordable ensemble in the class improves on the best affordable single model at any budget $B$. We denote this arbitrage gap by
\[
  \Delta_{\mathcal F}(B)=\max\{0,\,R(B)-R_{\mathcal F}(B)\}.
\]

\begin{definition}[No-Arbitrage]
\label{def:no-arbitrage}
Fix an ensemble class $\mathcal F$ and a tolerance $\varepsilon\ge0$. The market
satisfies \emph{$\varepsilon$-no-arbitrage} for this class at budget $B$
if $\Delta_{\mathcal F}(B)\le\varepsilon$. We say that the market satisfies \textit{exact} no-arbitrage when $\Delta_{\mathcal F}(B)=0$.
\end{definition}

For example, if at a fixed budget the best affordable single model has error
$10\%$ and the best affordable ensemble in the class has error $9\%$,
 we say that the market satisfies $0.01$-no-arbitrage.

Our central hypothesis is that efficient markets should leave no arbitrage for simple ensembles. 
\begin{hypothesis}[Efficient Market Hypothesis for AI]
\label{hyp:emh}
Let $\cB$ be a range of per-query budgets. The \emph{efficient market
hypothesis for AI} holds on a particular benchmark task and for an ensemble class $\mathcal F$ over this
range if there is a small tolerance $\varepsilon$ such that
$\Delta_{\mathcal F}(B)\le\varepsilon$ for every $B\in\cB$.
\end{hypothesis}
The hypothesis is of course more plausible for simpler classes of ensembles and for more economically valuable tasks. 

\Needspace{8\baselineskip}
\section{Voting and Error Concentration}
\label{sec:voting}\label{sec:error-concentration}

We begin with voting, the simplest way to aggregate models' answers. We show that the efficient market hypothesis for \emph{weighted plurality} voting (and in fact for a much smaller class of ensembles we call \emph{unanimous corrections}) implies \emph{error concentration}. Specifically, the mistakes of any jointly affordable group of near-frontier models must be concentrated on a small fraction of the benchmark, regardless of the group's size.

\paragraph{Setup.} We restrict our benchmark to multiple-choice tasks with $K\ge2$ possible answers. A provider chooses a nonempty set of models $G\subseteq\cM$ and calls each model on every query in the benchmark. We assume that the cost of counting the votes is zero, so the vote fits the budget $B$ exactly when $C(G)\le B$. For simplicity, we further assume that each model $h\in G$ gives a deterministic answer $h(x)\in[K]=\{1,\ldots,K\}$ (the same bounds we prove in this section also hold for randomized models, where all probabilities are taken also over the randomness of the models). We define $E_h=\{h(X)\ne Y\}$ as the event that $h$ makes an error on a uniformly sampled query from the benchmark, and $p_h=\Pr(E_h)$ to be the fraction of benchmark queries that $h$ answers incorrectly.

\subsection{Voting rules}\label{sec:vote-setup}
We first describe the two voting rules we consider.
\paragraph{Weighted plurality votes.}
In a plurality vote, each model contributes one vote to the answer it gives. A \emph{weighted plurality vote} allows the provider to give some models more weight than others. In particular, the provider fixes weights $\lambda=(\lambda_h)_{h\in G}$ with $\lambda_h\ge0$ and $\sum_{h\in G}\lambda_h>0$, and uses the same weights on every query. The weighted plurality vote then returns the answer with the largest total weighted vote, breaking ties as necessary in a fixed order. More formally, its prediction on query $x$ is given by
\[
 \mathsf{WP}_{G,\lambda}(x)= \operatorname*{arg\,max}_{a\in[K]} \sum_{h\in G}\lambda_h\,\mathbf 1\{h(x)=a\}.
\]
Note that setting all weights to be equal gives us ordinary plurality, hence this class generalizes plurality voting. We define the class of weighted plurality votes affordable at budget $B$ by
\[
 \mathcal F_{\rm WP}(B)
 =\bigl\{\mathsf{WP}_{G,\lambda} :
   \emptyset\ne G\subseteq\cM,\ C(G)\le B,\
   \lambda_h\ge 0 \text{ for all } h \in G,\ \textstyle\sum_{h\in G}\lambda_h > 0\bigr\},
\]
and write $\Delta_{\rm WP}(B)$ for its arbitrage gap.

\paragraph{Unanimous corrections.} A simpler/more restricted way to combine  model responses is to fix a \emph{default} model and use a set of other models as a \emph{panel} to decide when and how to revise its answer. A simple such rule which we call \emph{unanimous correction} keeps the answer of the default model unless all the other models unanimously agree on the same alternative. For a group $G$ and default $h\in G$, the rule is
\[
 \mathsf{UC}_{G\setminus\{h\},h}(x)=
 \begin{cases}
   a    & \text{if } |G|\ge2 \text{ and } g(x)=a\text{ for every }g\in G\setminus\{h\},\\
   h(x) & \text{otherwise}.
 \end{cases}
\]
Note that when $|G|=1$, the rule returns the default model's answer, and when $|G|=2$, it returns the other model's answer. We define the class of unanimous correction votes affordable at budget $B$ by
\[\mathcal F_{\rm UC}(B) = \bigl\{\mathsf{UC}_{G\setminus\{h\},h} : G\subseteq\cM,\ C(G)\le B,\ h\in G\bigr\},\]
and we write $\Delta_{\rm UC}(B)$ for its arbitrage gap.

We observe that unanimous correction is a subclass of weighted plurality. This implies that assuming no-arbitrage for unanimous corrections is a weaker requirement than assuming no-arbitrage for weighted plurality, and thus only more likely for the market to satisfy.
\begin{proposition}\label{prop:unanimous-plurality}
Every unanimous correction on a group $G$ can be implemented by a weighted plurality vote on $G$ at the same cost. Thus at every budget $B$,
\[
 \mathcal F_{\rm UC}(B)\subseteq\mathcal F_{\rm WP}(B),\qquad \Delta_{\rm UC}(B)\le\Delta_{\rm WP}(B).
\]
In particular, $\varepsilon$-no-arbitrage for weighted plurality implies $\varepsilon$-no-arbitrage for unanimous correction.
\end{proposition}
\begin{proof}
For any group $G\subseteq\cM$ of size $k = |G|$ and default model $h\in G$, it suffices to construct nonnegative weights $\lambda = (\lambda_g)_{g\in G}$ such that $\mathsf{WP}_{G,\lambda} = \mathsf{UC}_{G\setminus\{h\},h}$. Since both rules call the same models at cost $C(G)$, this immediately implies $\mathcal{F}_{\rm UC}(B)\subseteq\mathcal{F}_{\rm WP}(B)$ and hence $\Delta_{\rm UC}(B)\le\Delta_{\rm WP}(B)$ at every budget $B$.

For $k=1$, setting $\lambda_h = 1$ returns the default model's answer, as desired. For $k\ge2$, we set $\lambda_h = k - \frac{3}{2}$ and $\lambda_{h'} = 1$ for all $h' \in G\setminus\{h\}$. When all $k-1$ panelists agree on a label, their combined weight for the label is $k-1$, which is larger than $\lambda_h$, so the vote returns their unanimous answer. Otherwise, at most $k-2$ panelists agree on any single label, so every label other than $h(x)$ gets weight at most $k-2 < \lambda_h$, and the weighted vote returns $h(x)$. Thus $\mathsf{WP}_{G,\lambda} = \mathsf{UC}_{G\setminus\{h\},h}$, completing the proof.
\end{proof}
For the rest of this section we focus on no-arbitrage for unanimous correction. The results automatically hold under no-arbitrage for weighted plurality by substituting the corresponding arbitrage gap. 

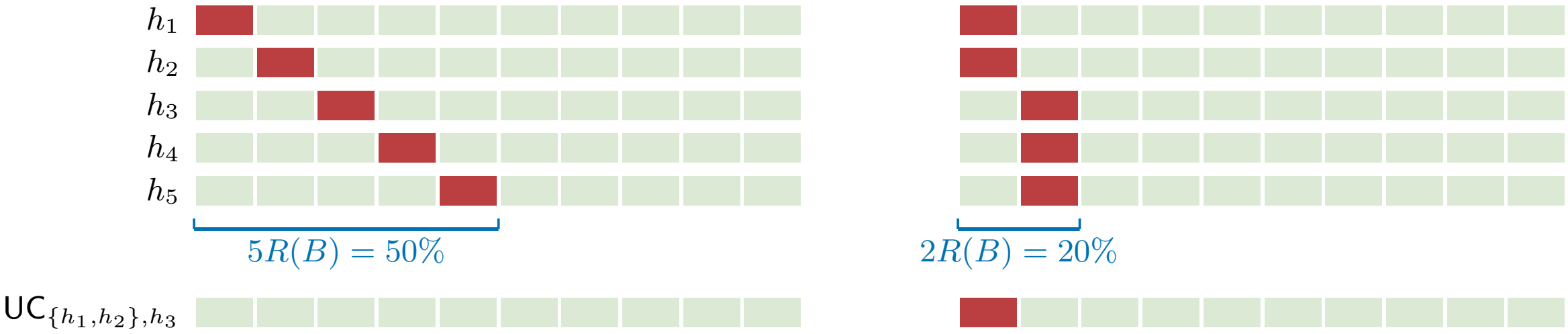
\begin{figure}[t]
\centering
\newcommand{\votingerrorpanel}[5]{%
  \begin{tikzpicture}[x=0.60cm,y=0.42cm,every node/.style={font=\footnotesize}]
    \path[use as bounding box] ({-3.25*#5},-3.4) rectangle (10,4.55);
    \foreach \modelindex/\missedblock in {#1} {
      \pgfmathtruncatemacro{\rowindex}{5-\modelindex}
      \ifnum#5=1\relax
        \node[anchor=east,inner sep=1.5pt] at (-0.13,\rowindex) {$h_{\modelindex}$};
      \fi
      \foreach \colindex in {0,...,9} {
        \ifnum\colindex=\missedblock\relax
          \fill[wrong] ({\colindex+0.035},{\rowindex-0.34})
                            rectangle ({\colindex+0.965},{\rowindex+0.34});
        \else
          \fill[correct] ({\colindex+0.035},{\rowindex-0.34})
                            rectangle ({\colindex+0.965},{\rowindex+0.34});
        \fi
      }
    }
    \draw[frontierblue,line width=1.1pt] (0,-0.9) -- (#2,-0.9);
    \draw[frontierblue,line width=0.7pt] (0,-0.65) -- (0,-0.9)
                                        (#2,-0.65) -- (#2,-0.9);
    \node[below,frontierblue,inner sep=2pt] at ({#2/2},-0.9) {#3};
    \ifnum#5=1\relax
      \node[anchor=east,inner sep=1.5pt] at (-0.13,-2.85) {$\mathsf{UC}_{\{h_1,h_2\},h_3}$};
    \fi
    \foreach \colindex in {0,...,9} {
      \ifnum\colindex=#4\relax
        \fill[wrong] ({\colindex+0.035},-3.19)
                          rectangle ({\colindex+0.965},-2.51);
      \else
        \fill[correct] ({\colindex+0.035},-3.19)
                          rectangle ({\colindex+0.965},-2.51);
      \fi
    }
  \end{tikzpicture}%
}
\begin{subfigure}[t]{0.485\linewidth}
  \centering
  \votingerrorpanel{1/0,2/1,3/2,4/3,5/4}{5}{$5R(B)=50\%$}{-1}{1}
  \caption{Disjoint errors.}
  \label{fig:voting-disjoint}
\end{subfigure}\hfill
\begin{subfigure}[t]{0.485\linewidth}
  \centering
  \votingerrorpanel{1/0,2/0,3/1,4/1,5/1}{2}{$2R(B)=20\%$}{0}{0}
  \caption{Shared errors.}
  \label{fig:voting-sharp}
\end{subfigure}
\caption{Error spread for five jointly affordable models, each with frontier error $R(B)=10\%$. Each column represents 10\% of the benchmark. Red cells mark mistakes. The bracket spans the columns that at least one model misses, that is, the error spread. The bottom row shows the unanimous correction with default model $h_3$ and panel $\{h_1, h_2\}$.}
\label{fig:voting-spread}
\end{figure}

\subsection{Error concentration under no-arbitrage}\label{sec:localization}

We now derive the structural consequences of no-arbitrage for unanimous correction. Our key observation is that no-arbitrage limits the \emph{error spread} of any affordable group: the fraction of queries that at least one model in the group makes a mistake on. In particular, if each model in a group of size $k$ matches the frontier error rate $R(B)$, then under exact no-arbitrage, the group's errors are concentrated on at most a $2R(B)$ fraction of the benchmark, irrespective of $k$ (see Figure~\ref{fig:voting-sharp}). By contrast, a direct union bound argument implies an upper bound of only $kR(B)$ on the error spread which grows linearly in $k$, which is the best conclusion one could reach without making a no-arbitrage assumption (see Figure~\ref{fig:voting-disjoint}). 

\begin{theorem}[Error concentration]\label{thm:voting-emh}
Let $G$ be an affordable group of size $k\ge2$ at budget $B$. Let $E_\cup=\bigcup_{h\in G}E_h$ be the event that at least one model is incorrect on the sampled query, and $E_\cap=\bigcap_{h\in G}E_h$ the event that all the models are incorrect. Then the error spread of $G$ satisfies
\begin{equation}\label{eq:voting-emh}
 \underbrace{\Pr(E_\cup)}_{\textnormal{error spread}} \le \underbrace{\vphantom{\sum_{h\in G}\delta_h(B)}2R(B)}_{\textnormal{2x frontier error}} -\underbrace{\vphantom{\sum_{h\in G}\delta_h(B)}\Pr(E_\cap)}_{\textnormal{all models incorrect}} +\underbrace{\sum_{h\in G}\delta_h(B)}_{\textnormal{total excess model error}} +\underbrace{\vphantom{\sum_{h\in G}\delta_h(B)}(k-2)\Delta_{\rm UC}(B)}_{\textnormal{voting gap}} .
\end{equation}
In particular, if each model in $G$ has error $R(B)$, then under exact no-arbitrage for unanimous correction, the errors are concentrated on a fraction of the benchmark of size at most $2R(B) -\Pr(E_\cap)$.
\end{theorem}
Observe how each term in~\eqref{eq:voting-emh} shapes the error spread. Even when models do not lie strictly on the frontier or satisfy exact no-arbitrage, their errors remain tightly concentrated whenever their excess errors $\delta_h(B)$ and the arbitrage gap $\Delta_{\rm UC}(B)$ are small. Moreover, the $-\Pr(E_\cap)$ term shows that universal failures tighten concentration even further: in the extreme case where every model errs on the exact same $R(B)$ fraction of queries (perhaps the hard queries), the bound collapses to $R(B)$. 
\begin{proof}
We bound $\Pr(E_\cup) + \Pr(E_\cap)$ iteratively by adding the models in $G$ one by one, using a unanimous correction at each step to control how much the sum can grow. Fix an arbitrary ordering $h_1,\dots,h_k$ of $G$, and let $E_\cup^{(j)}$ and $E_\cap^{(j)}$ denote the union and intersection of the error events of the first $j$ models. For $j=2$, inclusion--exclusion gives
\[
    \Pr(E_\cup^{(2)}) + \Pr(E_\cap^{(2)}) = \Pr(E_{h_1}) + \Pr(E_{h_2}) = p_{h_1} + p_{h_2}.
\]

Now consider adding $h_j$ for any $j \in \{3,\dots,k\}$, and compare the errors of $h_j$ with the unanimous correction $f_j = \mathsf{UC}_{\{h_1,\dots,h_{j-1}\}, h_j}$ having default model $h_j$ and panelists $h_1,\dots,h_{j-1}$:
\begin{itemize}
    \item \emph{Fixes:} $f_j$ fixes a mistake of $h_j$ if and only if $h_j$ errs while all $j-1$ panelists unanimously output the correct label. This is precisely the event $E_\cup^{(j)} \setminus E_\cup^{(j-1)}$, so
    \[
        \Pr(E_\cup^{(j)}) - \Pr(E_\cup^{(j-1)}) = \Pr(f_j \text{ fixes } h_j).
    \]
    \item \emph{False overrides:} $f_j$ turns a correct answer from $h_j$ into an error if and only if $h_j$ is correct and all $j-1$ panelists unanimously agree on the same wrong label. Every such query lies in $E_\cap^{(j-1)} \setminus E_\cap^{(j)}$ (with strict inclusion possible when $K>2$ and the panelists err with different wrong labels), so
    \[
        \Pr(E_\cap^{(j-1)}) - \Pr(E_\cap^{(j)}) \ge \Pr(f_j \text{ falsely overrides } h_j).
    \]
\end{itemize}
On every other query, $f_j$ and $h_j$ are either both correct or both incorrect, so $p_{h_j} - \err(f_j) = \Pr(f_j \text{ fixes } h_j) - \Pr(f_j \text{ falsely overrides } h_j)$. Combining this with the two relations above gives
\[
    \Pr(E_\cup^{(j)}) + \Pr(E_\cap^{(j)}) - \bigl(\Pr(E_\cup^{(j-1)}) + \Pr(E_\cap^{(j-1)})\bigr) \le p_{h_j} - \err(f_j).
\]
Summing this telescoping bound over $j = 3,\dots,k$ (which is vacuous when $k=2$) yields
\[
    \Pr(E_\cup) + \Pr(E_\cap) \le \sum_{h\in G} p_h - \sum_{j=3}^k \err(f_j).
\]
Since model prices are nonnegative, each $f_j$ costs at most $C(G) \le B$ and hence belongs to $\mathcal F_{\rm UC}(B)$, which implies $\err(f_j) \ge R(B) - \Delta_{\rm UC}(B)$. Substituting this bound together with $p_h = R(B) + \delta_h(B)$ and rearranging gives~\eqref{eq:voting-emh}.
\end{proof}

\paragraph{Tightness.}
The factor of two in~\eqref{eq:voting-emh} is tight for every group size $k\ge2$ and every attainable frontier error up to one half. Fix a target error $r=m/n\in(0,\tfrac12]$, where $n$ is the number of benchmark queries. Consider a market consisting of the constant rules and $k$ models jointly affordable at budget $B$. Choose two disjoint sets of $m$ queries each. The correct answer is $1$ on the first set and $2$ on the second. On both sets the models return the same answer vector. On every other query, all $k$ models are correct. Each of the $k$ models therefore makes errors on exactly one set. Any vote (and any constant rule) must also miss at least one entire set, since it gives the same answer on both. Thus $R(B)=r$ and $\Delta_{\rm UC}(B)=0$. The models' errors cover both sets, and no query is missed by all, so $\Pr(E_\cup)=2R(B)$ and $\Pr(E_\cap)=0$.%

\subsection{Error overlap and monoculture}
Theorem~\ref{thm:voting-emh} bounds the size of the region on which the models' errors fall. We now show that it also constrains how these errors are arranged within this region. We specifically show shared failures at a group-level and show a tradeoff between two forms of monoculture for pairs of models. 

\paragraph{Group-level shared failures.} With $k$ models each having error rate $R(B)$, the expected number of model errors per query is $kR(B)$. Because no-arbitrage concentrates all of these errors into at most a $2R(B)$ fraction of the benchmark, failures must be shared across models. To better understand this, we consider the \textit{disagreement set} $E_\cup \setminus E_\cap$ of queries where at least one model is right and at least one model is wrong, and we consider the expected number of models ($\E\left[\sum_{h\in G} \mathbf{1}[h(X) \neq Y] \mid E_\cup \setminus E_\cap \right]$) that err on the disagreement set.  In particular, we show each individual model errs on at least half of the disagreement set, and at least half of the group errs on average on these queries.

\begin{corollary}[Shared failures]\label{cor:voting-shared}
Suppose the market satisfies exact no-arbitrage for unanimous correction at budget $B$. 
Let $G$ be an affordable group of $k\ge 2$ models, each with error $R(B)$. Then every model $h\in G$ satisfies
\[
    \underbrace{\Pr(E_h \setminus E_\cap)}_{\textnormal{non-universal errors of $h$}}
    \ge
    \frac{1}{2}\underbrace{\Pr(E_\cup \setminus E_\cap)}_{\textnormal{disagreement set}}.
\]
Moreover, if the disagreement set  $E_\cup \setminus E_\cap$ is nonempty ($\Pr(E_\cup \setminus E_\cap) > 0$), then the average number of models that err on the disagreement set is bounded as 
\[\E\left[\sum_{h\in G} \mathbf{1}[h(X) \neq Y] ~\middle|~ E_\cup \setminus E_\cap\right] \ge \frac{k}{2}.\] 
\end{corollary}
\begin{proof}
Under exact no-arbitrage with $p_h = R(B)$, Theorem~\ref{thm:voting-emh} gives $\Pr(E_\cup) + \Pr(E_\cap) \le 2R(B)$. Subtracting $2\Pr(E_\cap)$ from both sides and using $E_\cap \subseteq E_h \subseteq E_\cup$ gives
\[
    \Pr(E_\cup \setminus E_\cap)
    = \Pr(E_\cup) - \Pr(E_\cap)
    \le 2\bigl(R(B) - \Pr(E_\cap)\bigr)
    = 2\Pr(E_h \setminus E_\cap).
\]
Let $S = \sum_{h\in G} \mathbf{1}[h(X) \neq Y]$ denote the number of models that err on $(X,Y)$. Summing over all $h\in G$ yields $\E[S\cdot\mathbf{1}_{E_\cup \setminus E_\cap}] \ge \frac{k}{2}\Pr(E_\cup \setminus E_\cap)$, and dividing by $\Pr(E_\cup \setminus E_\cap) > 0$ gives the desired result.
\end{proof}

Corollary \ref{cor:voting-shared} shows that whenever the models split between right and wrong, the models that err are on average at least as numerous as the models that are correct. Figure~\ref{fig:voting-sharp} illustrates this structure, where each of the five models errs on exactly half of the error spread. Because every model also errs on $E_\cap$, the same bounds hold on the full error spread $E_\cup$. We refer the reader to Appendix~\ref{app:shared-failures} for extensions to unequal model errors and nonzero arbitrage gaps.

\paragraph{Pairwise error and wrong-answer agreement.}
Prior empirical work measures monoculture for pairs of models $(h,g)$ in two ways. The first is how often the two models err on the same queries~\cite{mania2019similarity},
\[
    \err(h,g) := \Pr\bigl[h(X)\ne Y, g(X)\ne Y\bigr],
\]
where the randomness is over $(X,Y)$ and the independent randomness of $h$ and $g$. We refer to this as their \emph{pairwise error rate}. The second is how often the two models choose the same wrong answer when both err~\cite{kim2025correlated},
\[
    \agree(h,g) := \Pr\bigl[h(X)=g(X)\mid h(X)\ne Y, g(X)\ne Y\bigr]
\]
(with $\agree(h,g):=0$ if $\err(h,g)=0$). We refer to this as their \emph{wrong-answer agreement rate}.

We show that no-arbitrage implies a trade-off between these two rates. Observe that this does not directly follow from Corollary~\ref{cor:voting-shared}, which by itself does not force any particular pair of models to share errors: two models can each err on half of $E_\cup$ and still make their mistakes on disjoint sets of queries (as the first two models do in the tightness example of Section~\ref{sec:localization}). However, under no-arbitrage, three models cannot all make their mistakes on disjoint sets of queries. More precisely, the less often a pair of models errs together, the more often the pair must choose the same wrong answer when it does. Perhaps surprisingly, this holds even when no model in the group matches the frontier.

\begin{proposition}[Pairwise errors]\label{prop:voting-pairwise-conditional}
Suppose the market satisfies exact no-arbitrage for unanimous correction at budget $B$, and that $R(B)>0$. Let $G$ be any affordable group of $k\ge 3$ models at budget $B$, and let $(h,g)$ be two distinct models chosen uniformly at random from $G$. 
Then
\[
    \E_{(h,g)}\left[\err(h,g)(2 + \agree(h,g))\right]\ge R(B),
\]
and the expected pairwise error rate $\E_{(h,g)}\bigl[\err(h,g)\bigr]$ is at least $R(B)/3 > 0$.
\end{proposition}
\begin{proof}
Consider drawing a uniformly random pair of distinct models $(h,g)$ from $G$. Then form a unanimous correction by drawing a third model $d$ uniformly at random from the remaining models in $G$ to serve as the default. Conditioned on $(d,h,g)$, observe that the unanimous correction errs only if either $d$ and at least one of $\{h,g\}$ err, or if $h$ and $g$ agree on the same wrong answer. By the union bound over $(X,Y)$, the first event has probability at most $\err(d,h) + \err(d,g)$, while the second event has probability $\Pr\bigl[h(X)=g(X)\ne Y\mid d,h,g\bigr] = \err(h,g)\,\agree(h,g)$. Taking expectations over $(d,h,g)$, under which $(d,h)$ and $(d,g)$ are each uniformly random pairs of distinct models from $G$, and using that the unanimous correction is affordable at budget $B$ yields
\[
    \E_{(h,g)}\bigl[2\,\err(h,g) + \err(h,g)\,\agree(h,g)\bigr] \ge R(B).
\]
Since $\agree(h,g) \le 1$, the left-hand side is at most $3\,\E_{(h,g)}\bigl[\err(h,g)\bigr]$, so the expected pairwise error rate is at least $R(B)/3 > 0$. Factoring out $\err(h,g)$ inside the expectation gives the claim.
\end{proof}

Proposition~\ref{prop:voting-pairwise-conditional} captures a direct trade-off: under no-arbitrage, affordable models cannot simultaneously exhibit low pairwise error rates and low wrong-answer agreement. First, because $\E_{(h,g)}\bigl[\err(h,g)\bigr] \ge R(B)/3$, any three jointly affordable models must contain at least one pair with pairwise error rate at least $R(B)/3$, regardless of how accurate the individual models are. Second, wrong-answer agreement can vanish across all pairs only when $\E_{(h,g)}\bigl[\err(h,g)\bigr] \ge R(B)/2$. If every pair has pairwise error rate at most $a < R(B)/2$, then the group's average wrong-answer agreement rate satisfies $\E_{(h,g)}\bigl[\agree(h,g)\bigr] \ge R(B)/a - 2 > 0$, approaching $1$ as $a$ nears $R(B)/3$. Intuitively, when pairs rarely err on the same queries, a third model is typically correct whenever two models err together, so avoiding arbitrage requires the two erring models to agree on the same wrong answer and override the third. Thus, while current LLMs already exhibit both high error overlap and high wrong-answer agreement~\cite{mania2019similarity,kim2025correlated}, no-arbitrage implies that even explicitly decorrelating which queries models miss cannot eliminate both forms of monoculture at once. Note that, all of these statements carry over to $\varepsilon$-no-arbitrage with $R(B)-\varepsilon$ in place of $R(B)$ whenever $R(B)>\varepsilon$.

\section{Hard Cores and Marketwide Structure}\label{sec:shared-ambiguity}

In Section~\ref{sec:voting}, we showed that the efficient market hypothesis for weighted plurality voting concentrates model errors on a small set of queries. Naturally, assuming no-arbitrage for a more powerful class of ensembles should imply stronger structural constraints. In this section, we study \emph{generalized weighted votes}, which can use each model's answer as evidence for any label. On binary tasks, we show that no-arbitrage for this class forces the models to share a classical \emph{hard core}~\cite{impagliazzo1995,klivansservedio2003}: a weighted set of queries on which every model in the group is no better than random guessing. We extend this notion to multiclass tasks and establish both a fixed-group hard core (Theorem~\ref{thm:multi-core}) and a marketwide counterpart that constrains all inexpensive models simultaneously (Theorem~\ref{thm:multi-price}). Throughout this section, we assume that model responses are deterministic on the benchmark.

\subsection{Generalized weighted votes}\label{sec:weighted-votes}

A weighted plurality vote assigns each model's weight only to the answer it outputs. However, in some instances, the model's answer may also carry useful signal about \emph{other} labels. For example, a model may swap two labels, or default to a particular choice when uncertain. In such cases, observing a model output can serve as positive or negative evidence for other labels, allowing an ensemble to recover the correct answer even when no model in the group outputs it.

A \emph{generalized weighted vote} allows each model's answer to contribute to the score of every possible label. More formally, for a nonempty group $G\subseteq\cM$, the provider fixes weights $\lambda=\bigl(\lambda_h(o, a)\bigr)_{h\in G,\,o,a\in[K]}$ with $\lambda_h(\cdot, \cdot)\in\R$. For each model $h$, the generalized weighted vote adds $\lambda_h(o,a)$ to the score of label $a$ whenever $h$ outputs $o$. It then returns the answer with the largest total score, breaking ties as necessary in a fixed label order\footnote{On a finite benchmark, adding an arbitrarily small perturbation to the weights can break all ties without changing any strict comparison.}. Formally,
\[
 \mathsf{GW}_{G,\lambda}(x)=\operatorname*{arg\,max}_{a\in[K]} F_a(x),\qquad
 F_a(x)=\sum_{h\in G}\lambda_h\bigl(h(x), a\bigr).
\]
We define the class of generalized weighted votes affordable at budget $B$ by
\[
 \mathcal F_{\rm GW}(B)
 =\bigl\{\mathsf{GW}_{G,\lambda} :
   \emptyset\ne G\subseteq\cM,\ C(G)\le B,\
   \lambda_h(o,a)\in\R \text{ for all } h\in G,\ o,a\in[K]\bigr\},
\]
and write $\Delta_{\rm GW}(B)$ for its arbitrage gap. Observe that setting $\lambda_h(o, a)=\lambda_h\mathbf 1\{o=a\}$ recovers $\mathsf{WP}_{G,\lambda}$, so $\mathcal F_{\rm WP}(B)\subseteq\mathcal F_{\rm GW}(B)$ and $\Delta_{\rm WP}(B)\le\Delta_{\rm GW}(B)$. 

\subsection{Hard cores}\label{sec:hard-core-definition}

We now formalize the notion of a hard core for a group of models $G$, beginning with the binary case and then extending to $K\ge 2$ labels. For a weighting $w\in[0,1]^n$ of positive \emph{mass} $|w|=\frac{1}{n}\sum_{i=1}^n w_i$, let $\Pr_w$ denote the distribution that samples query $i$ with probability proportional to $w_i$.

\paragraph{Binary hard cores.}
On a binary task ($K=2$, with labels $\pm 1$), a classical \emph{hard core}~\cite{impagliazzo1995,klivansservedio2003} for $G$ is a weighting $w$ on which every model in $G$ is no better than random guessing: under $\Pr_w$, the labels are balanced ($\Pr_w[Y=+1]=\Pr_w[Y=-1]=\frac12$) and every model $h\in G$ is correct with probability exactly $1/2$, even conditional on its answer. Equivalently, if we define the flipped key $Y' = -Y$, then the true key $Y$ and the wrong key $Y'$ have the same label frequencies and the same joint distribution with every model's answers under $\Pr_w$.

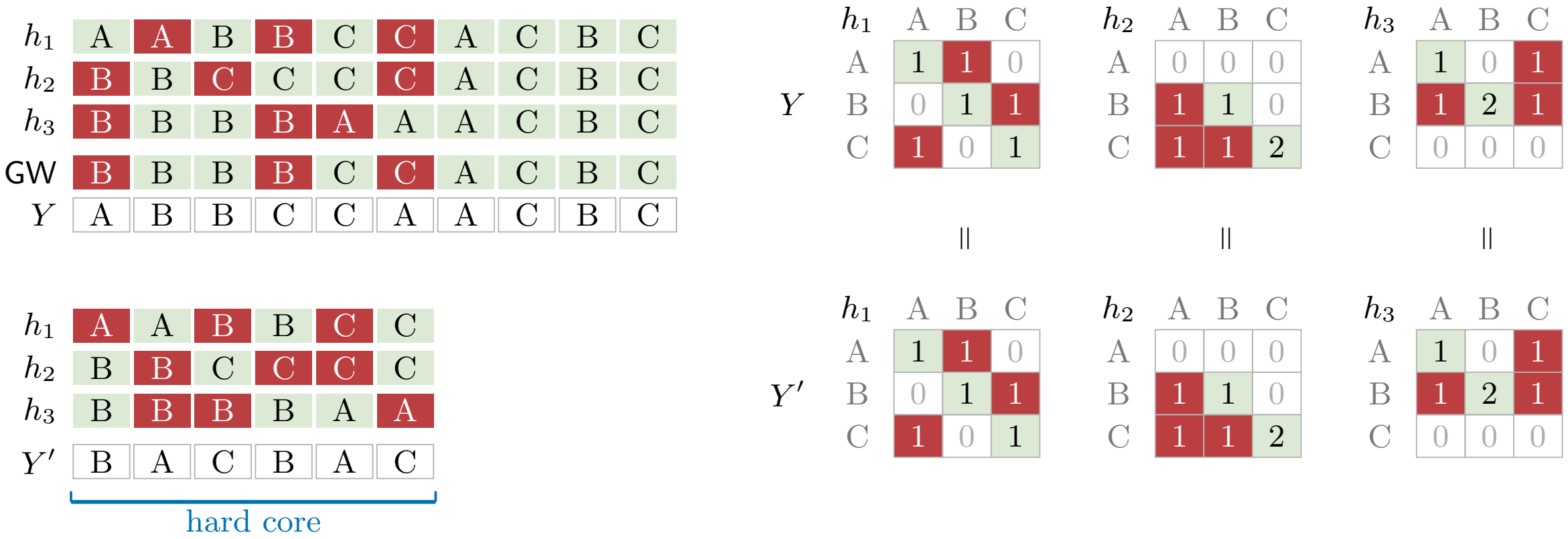
\begin{figure}[t]
\centering
\newcommand{\hardcorerow}[3]{%
  \node[anchor=east,inner sep=1.5pt] at (-0.13,#2) {#1};
  \foreach \choice/\status [count=\colindex from 0] in {#3} {
    \if\status c\relax
      \fill[correct] ({\colindex+0.035},{#2-0.40})
                        rectangle ({\colindex+0.965},{#2+0.40});
      \node at ({\colindex+0.5},#2) {\choice};
    \else\if\status w\relax
      \fill[wrong] ({\colindex+0.035},{#2-0.40})
                        rectangle ({\colindex+0.965},{#2+0.40});
      \node[text=white] at ({\colindex+0.5},#2) {\choice};
    \else
      \draw[softgray!55,line width=0.35pt] ({\colindex+0.035},{#2-0.40})
                        rectangle ({\colindex+0.965},{#2+0.40});
      \node at ({\colindex+0.5},#2) {\choice};
    \fi\fi
  }
}
\newcommand{\hardcoreconfusion}[4]{%
  \node at (#1,#2+1) {#3};
  \foreach \choice [count=\j from 0] in {A,B,C} {
    \node[text=softgray] at ({#1+1+0.8*\j},#2+1) {\choice};
    \node[text=softgray] at (#1,{#2-\j}) {\choice};
  }
  \foreach \rowcounts [count=\i from 0] in {#4} {
    \foreach \count [count=\j from 0] in \rowcounts {
      \ifnum\count=0\relax
        \node[confusion cell,text=softgray!60] at ({#1+1+0.8*\j},{#2-\i}) {\count};
      \else\ifnum\i=\j\relax
        \node[confusion cell,fill=correct] at ({#1+1+0.8*\j},{#2-\i}) {\count};
      \else
        \node[confusion cell,fill=wrong,text=white] at ({#1+1+0.8*\j},{#2-\i}) {\count};
      \fi\fi
    }
  }
}
\begin{subfigure}[t]{0.44\linewidth}
  \centering
  \begin{tikzpicture}[x=0.60cm,y=0.42cm,every node/.style={font=\footnotesize}]
    \path[use as bounding box] (-1.35,-3.95) rectangle (10,9.95);
    \hardcorerow{$h_1$}{9}{A/c,A/w,B/c,B/w,C/c,C/w,A/c,C/c,B/c,C/c}
    \hardcorerow{$h_2$}{8}{B/w,B/c,C/w,C/c,C/c,C/w,A/c,C/c,B/c,C/c}
    \hardcorerow{$h_3$}{7}{B/w,B/c,B/c,B/w,A/w,A/c,A/c,C/c,B/c,C/c}
    \hardcorerow{$\mathsf{GW}$}{5.8}{B/w,B/c,B/c,B/w,C/c,C/w,A/c,C/c,B/c,C/c}
    \hardcorerow{$Y$}{4.8}{A/k,B/k,B/k,C/k,C/k,A/k,A/k,C/k,B/k,C/k}
    \hardcorerow{$h_1$}{2.2}{A/w,A/c,B/w,B/c,C/w,C/c}
    \hardcorerow{$h_2$}{1.2}{B/c,B/w,C/c,C/w,C/w,C/c}
    \hardcorerow{$h_3$}{0.2}{B/c,B/w,B/w,B/c,A/c,A/w}
    \hardcorerow{$Y'$}{-1.0}{B/k,A/k,C/k,B/k,A/k,C/k}
    \draw[frontierblue,line width=1.1pt] (0,-1.95) -- (6,-1.95);
    \draw[frontierblue,line width=0.7pt] (0,-1.70) -- (0,-1.95)
                                        (6,-1.70) -- (6,-1.95);
    \node[below,frontierblue,inner sep=2pt] at (3,-1.95) {hard core};
  \end{tikzpicture}
  \vspace{-0.5cm}\caption{Answers graded against each key.}
  \label{fig:hard-core-answers}
\end{subfigure}\hfill
\begin{subfigure}[t]{0.54\linewidth}
  \centering
  \begin{tikzpicture}[x=0.60cm,y=0.42cm,every node/.style={font=\footnotesize},
      confusion cell/.style={minimum width=0.48cm,minimum height=0.42cm,inner sep=0pt,
                             draw=softgray!55,line width=0.35pt}]
    \path[use as bounding box] (-1.6,-3.95) rectangle (12.0,9.95);
    \node[anchor=east,inner sep=1.5pt] at (-0.75,7.4) {$Y$};
    \node[anchor=east,inner sep=1.5pt] at (-0.75,0.6) {$Y'$};
    \hardcoreconfusion{0}{8.4}{$h_1$}{{1,1,0},{0,1,1},{1,0,1}}
    \hardcoreconfusion{4.3}{8.4}{$h_2$}{{0,0,0},{1,1,0},{1,1,2}}
    \hardcoreconfusion{8.6}{8.4}{$h_3$}{{1,0,1},{1,2,1},{0,0,0}}
    \hardcoreconfusion{0}{1.6}{$h_1$}{{1,1,0},{0,1,1},{1,0,1}}
    \hardcoreconfusion{4.3}{1.6}{$h_2$}{{0,0,0},{1,1,0},{1,1,2}}
    \hardcoreconfusion{8.6}{1.6}{$h_3$}{{1,0,1},{1,2,1},{0,0,0}}
    \node[rotate=90] at (1.8,4.25) {$=$};
    \node[rotate=90] at (6.1,4.25) {$=$};
    \node[rotate=90] at (10.4,4.25) {$=$};
  \end{tikzpicture}
  \vspace{-0.5cm}\caption{Confusion matrices on the hard core.}
  \label{fig:hard-core-confusion}
\end{subfigure}
\vspace{-0.1cm}\caption{A hard core shared by three models that err on different queries. Each column represents 10\% of the benchmark, and the bracket spans the hard core. \textbf{Left:} Red cells mark answers that disagree with the key below them; $\mathsf{GW}$ is a best generalized weighted vote. \textbf{Right:} Each model's confusion matrix (rows: answers, columns: labels) is the same under both keys. Every row agrees with $Y'$ as often as with $Y$, so none is correct on more than half of the hard core.}
\label{fig:hard-core-keys}
\end{figure}

\paragraph{Multiclass hard cores.}
When $K>2$, there is no unique opposite label, and requiring every model to have accuracy $1/K$ is too strong: models can rule out some obviously wrong answers while still having no ability to distinguish between two plausible answers. Instead, the formulation above extends directly to $K$ classes by replacing $-Y$ with a (possibly randomized) incorrect \emph{alternative key} $Y'\ne Y$---i.e. an alternative labeling that assigns an incorrect label to every example in the benchmark. It formalizes the idea that, on a hard core, a model's answers cannot distinguish the right answers from \emph{some specific} set of wrong answers: the model's confusion matrix is the same against both (see Figure~\ref{fig:hard-core-keys}). In particular, the model's answers agree with these wrong answers as often as with the right ones.

\begin{definition}[Hard core]\label{def:multi-core}
A \emph{hard core} for a nonempty group $G$ is a weighting $w\in[0,1]^n$ of positive mass $|w|$ together with a (possibly randomized) alternative key $Y'\ne Y$ that differs from $Y$ on every query with positive weight, such that
\[
 \Pr_w[h(X)=o,Y=a]=\Pr_w[h(X)=o,Y'=a] \text{ for all $h\in G$ and $o,a\in[K]$.}
\]
We write $\beta(G)$ for the maximum mass of a hard core for $G$, or $0$ if none exists.
\end{definition}

Unlike error concentration (Section~\ref{sec:voting}), which only restricts where the models' errors fall, a hard core imposes a stronger structural obstruction on their full answer--label distributions. On a hard core for $G$, no model $h\in G$ can be correct more than half the time, even after applying any fixed remapping $\sigma:[K]\to[K]$ to its answers. Indeed, $\sigma\circ h$ has the same probability of being correct under $Y$ and under $Y'$, and the two keys never agree, so its accuracy under $\Pr_w$ is at most $1/2$. Moreover, because every model's answers have the same joint distribution with $Y$ as with $Y'$, every generalized weighted vote $F$ on $G$ satisfies $\mathbb{E}_w[F_Y(X) - F_{Y'}(X)] = 0$. Therefore, it cannot assign a strictly higher score to $Y$ than to $Y'$ on every query in the hard core, and so must make errors on the hard core.

\subsection{Hard core under no-arbitrage}\label{sec:multiclass}
We now derive the structural consequences of no-arbitrage for generalized weighted votes. Our key result is that under no-arbitrage, any affordable group $G$ must admit a large hard core whose mass scales with the frontier error $R(B)$.

\begin{theorem}[Common hard core]\label{thm:multi-core}
Let $G$ be an affordable group at budget $B$ on a task with $K\ge2$
labels. Then
\begin{equation}\label{eq:multi-size}
 \beta(G)
 \ge\frac{K}{K-1} \bigl[R(B)-\Delta_{\rm GW}(B)\bigr],
\end{equation}
which is at least $\frac{K}{K-1}R(B)$ under
exact no-arbitrage for generalized weighted votes.
\end{theorem}
Observe that the bound is independent of how many models are in $G$ or how inaccurate individual members may be. For instance, on binary tasks ($K=2$) and under an exact no-arbitrage assumption, the theorem states that every affordable group shares a hard core of mass at least $2R(B)$ on which every model is right exactly half the time. We defer the full proof to Appendix~\ref{sec:core-certificate} and present a proof sketch here.
\begin{proof}[Proof sketch]
The proof proceeds in two steps: (1) we use linear programming duality to equate the maximum hard-core mass $\beta(G)$ to the minimum multiclass hinge loss of a generalized weighted vote on $G$, and (2) we round a vote with small hinge loss to one with small $0\text{--}1$ error.

First, we encode a weighting $w \in [0,1]^n$ and a randomized alternative key $Y'\ne Y$ through their joint query--label weights. Finding the largest hard core for $G$ is then a linear program subject to the balance constraints of Definition~\ref{def:multi-core}. We introduce dual variables $\lambda_h(o,a) \in \R$ for these balance constraints, which act directly as the weights of a generalized weighted vote with scores $F_a(x) = \sum_{h\in G}\lambda_h(h(x),a)$. Strong LP duality gives us
\[
\beta(G) = \inf_{\lambda} \frac{1}{n}\sum_{i=1}^n \max\left\{0, 1 -  \left(F_{y_i}(x_i) - \max_{r \ne y_i} F_r(x_i)\right)\right\}.
\]
Observe that the right-hand side is exactly the average multiclass hinge loss. Given that it is a surrogate for $0\text{--}1$ error, it upper-bounds the $0\text{--}1$ error of the vote and implies $\beta(G) \ge R(B) - \Delta_{\rm GW}(B)$. We obtain the sharper $\frac{K}{K-1}$ factor by applying by applying a multiclass analogue of random thresholding (adding a uniform random shift in $(0,1)$ to a single randomly chosen label's score) which converts any vote with hinge loss $\ell$ into an affordable generalized weighted vote in $\mathcal{F}_{\rm GW}(B)$ with $0\text{--}1$ error at most $\frac{K-1}{K}\ell$. Using the arbitrage gap, we can lower bound this vote's error by $R(B) - \Delta_{\rm GW}(B)$ giving us the desired result.
\end{proof}

\paragraph{Tightness.}
The factor $\frac{K}{K-1}$ in~\eqref{eq:multi-size} reflects the $(K-1)/K$ error rate of guessing among $K$ equally frequent labels and turns out to be tight. To see this, consider the simple case where all $K$ labels occur equally often and the market contains only constant rules. In this case, a cyclic shift changes every label while preserving its frequency, so the entire benchmark is a hard core ($\beta(G)=1$) while every vote has error $(K-1)/K$. We refer the reader to Appendix~\ref{sec:core-certificate} for the more general argument that handles smaller hard-core mass.

\subsection{Marketwide hard core}\label{sec:price}

So far we have shown the existence of an exact hard core for every affordable group $G$, but the resulting weighting and alternative key may depend on $G$. If all models in $\cM$ are jointly affordable, taking $G=\cM$ yields a single exact hard core for the entire market, but generally this will not be the case. We now ask what a single weighting and alternative key can guarantee for the whole market even in the (common) case when the whole market is not jointly affordable.

To measure how close a model $h\in\cM$ is to satisfying the exact conditions of Definition~\ref{def:multi-core}, we compare the joint distributions of $(h(X),Y)$ and $(h(X),Y')$ under $\Pr_w$ using \emph{total variation distance} denoted by $\operatorname{TV}_w\bigl((h(X),Y),(h(X),Y')\bigr)$. Perhaps surprisingly, we show that we can retain the full hard-core mass from~\eqref{eq:multi-size} while bounding this distance for every model in the market in terms of its price relative to $B$.
\begin{theorem}[Marketwide hard core]\label{thm:multi-price}
On a task with $K\ge2$ labels, suppose the best generalized weighted vote affordable at budget $B>0$ has positive error, i.e., $R(B)-\Delta_{\rm GW}(B)>0$. Then there exist a weighting $w\in[0,1]^n$ of mass
\begin{equation}\label{eq:marketwide-mass}
 |w|=\frac{K}{K-1}\bigl[R(B)-\Delta_{\rm GW}(B)\bigr]
\end{equation}
and a possibly randomized alternative key $Y'\ne Y$ preserving each label's frequency under $w$ ($\Pr_w[Y=a]=\Pr_w[Y'=a]$ for all $a\in[K]$), such that for every model $h\in\cM$,
\begin{equation}\label{eq:multi-price}
 \operatorname{TV}_w\bigl((h(X),Y),(h(X),Y')\bigr)
 \le
 \sqrt{\frac{c_h}{B}}
 \cdot
 \sqrt{1+2\log\frac{K-1}{|w|}}.
\end{equation}
\end{theorem}
Observe that the strength of the bound above is governed by the price of the model $h$. In particular, the cheaper a model is relative to the budget $B$, the closer its answer--label distribution on this shared hard core is to being indistinguishable from the alternative key $Y'$. Intuitively, if many inexpensive models had distinct, recoverable signal on this region, a provider could combine them into an ensemble that is affordable at budget $B$ and beats the frontier. In contrast, models whose price is close to $B$ cannot be cheaply combined with others and are left less constrained. 

It is helpful to look at the $K=2$ case to understand the TV guarantee. In the binary case, the alternative key must flip every label. The event that $h$'s answer matches the label therefore has probability $\acc_w(h)=\Pr_w[h(X)=Y]$ under the true key and $1-\acc_w(h)$ under the alternative. Their absolute difference is at most the total variation distance in~\eqref{eq:multi-price}, implying
\begin{equation}\label{eq:binary-price}
 \left|\acc_w(h)-\tfrac12\right|
 \le \tfrac12\sqrt{\frac{c_h}{B}}\cdot\sqrt{1+2\log\frac{1}{|w|}} .
\end{equation}
Thus, under the efficient market hypothesis for generalized weighted votes, all sufficiently inexpensive binary models have accuracy close to one half on the same weighted set of queries. More generally, for any $K\ge 2$ and any fixed remapping $\sigma:[K]\to[K]$ of $h$'s outputs, the events $\{\sigma(h(X))=Y\}$ and $\{\sigma(h(X))=Y'\}$ are disjoint since $Y'\ne Y$, so their probabilities under $\Pr_w$ sum to at most $1$ while differing by at most $d_h := \operatorname{TV}_w\bigl((h(X),Y),(h(X),Y')\bigr)$. Hence $\Pr_w[\sigma(h(X))=Y] \le \frac{1 + d_h}{2}$, meaning that no fixed remapping of any sufficiently inexpensive model can achieve accuracy much above $1/2$ on this shared weighting.

While we defer the full proof to Appendix~\ref{app:core-price-proof}, we present a proof sketch here for intuition.
\begin{proof}[Proof sketch]
We build an affordable group $G \subseteq \cM$ iteratively from $G = \emptyset$, maintaining at each step an exact hard core for $G$ of the target mass~\eqref{eq:marketwide-mass}. Whenever some model $h \in \cM$ violates~\eqref{eq:multi-price} on the current hard core, we add $h$ to $G$ and update the hard core until no model violates~\eqref{eq:multi-price}. The main challenge is ensuring that the total cost $C(G)$ never exceeds the budget $B$ before this process terminates.

To control the cost of $G$, at each step we select the hard core for $G$ whose distribution over query--wrong-label pairs minimizes KL divergence from the uniform distribution, using this minimum KL divergence as a potential function. Because each query's weight is capped at $w_i \le 1$, this potential is uniformly bounded above by $\log\frac{K-1}{|w|}$. On the other hand, whenever a model $h$ violates~\eqref{eq:multi-price}, we show that (1) $h$ must be cheap enough that $G \cup \{h\}$ is still affordable at budget $B$ (so a valid hard core of the same mass continues to exist by Theorem~\ref{thm:multi-core}), and (2) enforcing exact balance on $h$ forces a large shift in total variation distance from the current hard core. By Pinsker's inequality, this forces the KL potential to increase by an amount proportional to $c_h / B$. Because the KL potential is bounded above, the cumulative cost $C(G)$ can never exceed $B$, and since $\cM$ is finite, the process must terminate.
\end{proof}

\section{Extensions: Routing and Selection}\label{sec:extensions}
While we have thus far focused on voting rules, there are a number of other natural ways to combine models. In this section, we analyze the implications of the efficient market hypothesis for routing and for selection. We defer the consideration of other ensemble methods to future work.

\subsection{Routing and specialists}\label{sec:routing}

First, we study routing, showing that the efficient market hypothesis places constraints on model specialization. We perform this analysis for the efficient market hypothesis as defined in Hypothesis \ref{hyp:emh} as well as a weaker variant of the efficient market hypothesis. Our high-level observation is that the efficient market hypothesis for routing limits model specialization. 

\paragraph{Routers.} At a high level, a router observes a signal about a query (e.g., its category) and chooses the model that tends to perform best on queries of that type. More formally, we assume that the signal $V$ is a function of the query $X$ (i.e., it is computable from the query), and that $V$ takes on finitely many values. Given a signal $V$, the class of routers $\mathcal F_{\text{router}}$ consists of all functions $f$ mapping values of $V$ to models in $\cM$. A router incurs two costs: (1) the cost $d \ge 0$ of determining which model in $\cM$ to query, and (2) the cost $c_{h}$ of querying the model $h \in \cM$. To capture this, we define the cost of a router $f$ to be $d + \max_{v : \Pr[V=v] > 0} c_{f(v)}$. 
This means that, for $B\ge d$, the class $\mathcal F_{\text{router}}(B)$ of routers that cost at most $B$ is given by the routers $f$ that map every signal $v$ to a model in $\cM_{B-d}$ (if $B<d$, no router is affordable and $\mathcal F_{\text{router}}(B)=\emptyset$).

\paragraph{Specialization.} We show that the efficient market hypothesis for routing restricts model specialization: specifically, it implies that no model can perform significantly better on a signal $v$ than the best overall model performs on that signal. More formally, let $h^{\star, B-d} = \operatorname*{arg\,min}_{h \in \cM_{B-d}} \err(h)$ be the best overall model in $\cM_{B-d}$. Given a signal value $v$ with positive probability $\Pr[V = v] > 0$, we let the conditional error of a model
$h$ be $\err(h\mid v)=\Pr[h(X)\ne Y\mid V=v]$. Given any model $h \in \cM_{B-d}$, let $\eta_v:=\err(h^{\star, B-d}\mid v)-\err(h\mid v)$ denote the advantage of the model $h$ on the signal $v$. The following result bounds $\eta_v$ in terms of the arbitrage gap of routing. 

\begin{proposition}[Specialists]
\label{prop:specialists}
Let $\mathcal F_{\text{router}}$ be the class of routers corresponding to signal $V$ and cost $d \ge 0$, and let $h^{\star, B-d} = \operatorname*{arg\,min}_{h \in \cM_{B-d}} \err(h)$ be the best overall model in $\cM_{B-d}$. For any category $v$ such that $\Pr[V = v] > 0$ and any $h \in\cM_{B-d}$, the advantage
$\eta_v=\err(h^{\star, B-d} \mid v)-\err(h\mid v)$ is bounded as:
\[
\eta_v\le\frac{R(B-d)-R(B)+\Delta_{\mathcal F_{\text{router}}}(B)}{\Pr[V=v]}.
\]
\end{proposition}
\begin{proof}
Consider the router $f$ that calls $h$ when $V=v$ and $h^{\star, B-d}$ otherwise.
This router $f$ belongs to $\mathcal{F}_{\text{router}}(B)$ and has error
$R(B-d)-\Pr[V=v]\,\eta_v$. By the definition of the arbitrage gap, this means that:
\[
R(B-d)-\Pr[V=v]\,\eta_v\ge R(B)-\Delta_{\mathcal F_{\text{router}}}(B).
\]
Rearranging gives the bound.
\end{proof}

Proposition \ref{prop:specialists} has interesting implications for model specialization. Specifically, let $h_v$ be the best possible ``specialist'' on the signal $v$: that is, the model in $\cM_{B-d}$ that minimizes $\err(h | v)$. When the arbitrage gap is small, applying Proposition \ref{prop:specialists}, we see that this specialist $h_v$
may only retain a large advantage in one of two cases: (1) the signal value $v$ is rare (which captures a rare niche category of queries), (2) the signal $V$ is expensive to recognize and thus causes a
large frontier drop $R(B-d)-R(B)$. We note that if the best overall model $h^{\star, B-d}$ is itself a routed service, the bound limits only specialization beyond what that
service already exploits.

\paragraph{Segmented markets.} Proposition \ref{prop:specialists} assumes that the efficient market hypothesis holds for routing. When the benchmark mixes several distinct
tasks, we highlight two ways that this hypothesis is likely to be strong in practice. First, a user can themselves perform a form of routing, where they choose a model according to the task that a query
belongs to (e.g., coding queries vs. interior design queries). For very different tasks that the user makes at different points in time (e.g. at work vs. at home on weekends), the user may already be very cheaply performing this routing implicitly, thus leaving little economic room for arbitrage. Second,
demand for different tasks may come from non-overlapping populations of
users, such as designers and programmers, and each population can use the model that is best on its own tasks. For both of these reasons, an ensemble that outperforms the frontier on a benchmark mixing design and coding queries  need not improve on what
either population already achieves, and removes the economic incentive for arbitrage. 

Thus motivated, we introduce a weaker variant of the efficient market hypothesis that captures these nuances. We model the market as \emph{segmented}: a \emph{segmentation} is a fixed signal $U$ that
users observe at no cost and that takes finitely many values, such as the
task type of a query or the population of users who send it. The queries
with $U=u$ form \emph{segment} $u$. For each segment of positive
probability $\Pr[U=u] > 0$, let $\err(h| u)=\Pr[h(X)\ne Y\mid U=u]$ be the
error of $h$ on segment $u$. The lowest error available on segment $u$ at
budget $B$ is $\min_{h\in\cM_B}\err(h | u)$, and choosing a best model separately in each segment gives the
\emph{segmented cost-performance frontier} $R^U$ given by: 
\[
R^U(B):=\sum_u\Pr[U = u] \cdot \min_{h\in\cM_B}\err(h | u).
\]
\noindent Using the segmented frontier $R^U$, we define the \textit{segmented arbitrage gap} at budget $B$ to be: 
\[\Delta_{\mathcal F}^{U}(B)=\max\{0,\,R^U(B)-R_{\mathcal F}(B)\}.\] 
This is the analogue of the arbitrage gap where we replace the error $R(B)$ with the segmented error $R^U(B)$. When there is a single user segment, it is easy to see that these two definitions coincide (i.e., $\Delta_{\mathcal F}^{U}(B) = \Delta_{\mathcal F}(B)$). At any budget $B$, as the segmentation $U$ becomes more fine-grained, the value $R^U(B)$ weakly decreases; this means that the arbitrage gap $\Delta_{\mathcal F}^{U}(B)$ also weakly decreases. As in Definition \ref{def:no-arbitrage}, we say that a market satisfies $\varepsilon$-no-arbitrage in a segmented market for an ensemble class $\mathcal{F}$ at budget $B$ if $\Delta_{\mathcal F}^{U}(B)\le\varepsilon$. We define the \emph{efficient market hypothesis for a
segmented market} analogously to Hypothesis~\ref{hyp:emh}. 

We now prove a variant of Proposition \ref{prop:specialists} that replaces the arbitrage gap $\Delta_{\mathcal F_{\text{router}}}(B)$ with the (weakly smaller) segmented arbitrage gap $\Delta_{\mathcal F_{\text{router}}}^{U}(B)$. For this result, assume that the router's
signal is sufficiently expressive that it fully determines the user segment: that is, there exists a function $\phi$ such that $U=\phi(V)$. For each segment $u$, let $h^{\star,B-d}_u = \operatorname*{arg\,min}_{h \in \cM_{B-d}} \err(h | u)$
be the best model in $\cM_{B-d}$ on user segment $u$. 

\begin{proposition}[Specialists in segmented markets]
\label{prop:specialists-segmented}
Let $\mathcal F_{\text{router}}$ be the class of routers corresponding to signal $V$ and cost $d \ge 0$, and let $U = \phi(V)$ be a user segmentation. For each segment $u$, let $h^{\star,B-d}_u = \operatorname*{arg\,min}_{h \in \cM_{B-d}} \err(h | u)$
be the best model in $\cM_{B-d}$ on user segment $u$. For any category $v$ such that $\Pr[V = v] > 0$ and any $h \in\cM_{B-d}$, the advantage  $\eta_v=\err(h^{\star,B-d}_{\phi(v)}\mid v)-\err(h \mid v)$ is bounded as:
\[
\eta_v\le\frac{R^U(B-d)-R^U(B)+\Delta_{\mathcal F_{\text{router}}}^{U}(B)}{\Pr[V=v]}.
\]
\end{proposition}
\begin{proof}
Consider the router $f$ that calls $h$ when $V = v$ and calls $h^{\star,B-d}_{\phi(v')}$ when $V = v' \neq v$. This router belongs to $\mathcal{F}_{\text{router}}(B)$, and has error $R^U(B-d) - \Pr[V = v] \eta_v$. By the definition of the segmented arbitrage gap, this means that:
\[ R^U(B-d) - \Pr[V = v] \eta_v \ge R^U(B) - \Delta_{\mathcal F_{\text{router}}}^{U}(B).\]
Rearranging gives the bound.
\end{proof}

Proposition~\ref{prop:specialists-segmented} leads to the following implications for model specialization in segmented markets. While these implications are weaker than those of Proposition~\ref{prop:specialists}, we regard the premise that the segmented arbitrage gap is small as more realistic than the premise that the arbitrage gap is small. As before, let $h_v$ be the best possible ``specialist'' on the signal $v$ (the model in $\cM_{B-d}$ that minimizes $\err(h| v)$).
When the segmented arbitrage gap is small, applying Proposition~\ref{prop:specialists-segmented}, we see that this specialist $h_v$
may only retain a large advantage over the best overall model $h^{\star,B-d}$ in one of three cases: (1) the signal value $v$ is rare (which captures a rare niche category of queries), (2) the signal value $v$ is recognizable by the user, in which case the advantage can be captured by the best model $h^{\star,B-d}_{\phi(v)}$ on $v$'s user segment or (3) the signal $V$ is expensive to recognize and thus causes a
large frontier drop $R^U(B-d)-R^U(B)$. Relative to Proposition~\ref{prop:specialists}, the second case is new, and captures that specialization can persist if users can take advantage of it on their own. For example, if designers form a user segment, a
design specialist can remain under the efficient market hypothesis:
designers already use it, so routing design queries to it gains nothing.

\subsection{Selection and systemic failure}\label{sec:verification}

Next, we turn to selection using an external system. Like voting, this approach calls a set of models on every query. However, the answer is selected by a separate judge or verifier rather than by a vote among the models.\footnote{This approach is most meaningful in open-ended tasks where generation can be significantly harder than verification.}
We show that no-arbitrage for selection guarantees error concentration, and additionally provides guarantees on systemic failure (that is, a region where \textit{all} of the models are wrong) which is a common measure of monoculture in prior work \cite{bommasani2022monoculture,toups2023ecosystem, kim2025correlated}. 

\paragraph{Selection.} Fix a \emph{selection rule} $\mathsf S$, such as
an LLM judge or a verifier. Given a set
$G \subseteq \mathcal{M}$ of models, the selector $\mathsf S_G$ chooses one of the models' responses $h(x)$ for $h \in G$ on each query $x$. The cost of selection is 
$C(G)+d_{\mathsf S}(G)$, where $d_{\mathsf S}(G)$ is the cost of
choosing among these candidates and $C(G)$ is the cost of generating responses from every model in $G$. This means that the class $\mathcal F_{\mathsf S}(B)$ that costs at most $B$ is given by selectors $\{\mathsf S_G:G\ne\emptyset,\ C(G)+d_{\mathsf S}(G)\le B\}$.  

\paragraph{Error concentration and systemic failure.}
We show that the efficient market hypothesis for selection provides a strong guarantee on error concentration and additionally bounds systemic failure. Given a set of models $G \subseteq \mathcal{M}$, let $E_h = \left\{h(X) \neq Y\right\}$ be the event that model $h$ returns a wrong answer (so
$\Pr(E_h)=p_{h}$). Let the \emph{selection error} $\nu(\mathsf S_G)$ be the
probability that at least one candidate is correct \textit{and} the selector
returns an incorrect answer.\footnote{For multiple choice, if the set $G$ consists of the $K$ constant rules (one for each label), a perfect selector with $\nu(\mathsf S_G) = 0$ would achieve zero error on the benchmark; however, such a selector would effectively need to solve the task on its own.  No-arbitrage at budget $B$ requires that either (1) the selector is sufficiently imperfect on this set (i.e., $\nu(\mathsf S_G) \ge R(B) - \Delta_{\mathcal F_{\mathsf S}}(B)$), or (2) the selector is costly on this set (i.e., $d_{\mathsf S}(G) > B$). }
\begin{proposition}[Selection Concentrates Errors]
\label{prop:verification}
Fix a budget $B$, a selection rule $\mathsf S$, and a set
$G$ of $k=|G|$ models with cost $C(G)+d_{\mathsf S}(G)\le B$.
Then the error spread can be bounded as:
\begin{equation}\label{eq:verification}
 \underbrace{\Pr\left(\bigcup_{h \in G} E_h\right)}_{\textnormal{error spread}}
 \le
 \underbrace{R(B)}_{\textnormal{frontier error}}
 +\underbrace{\sum_{h \in G} \delta_{h}(B)}_{\textnormal{total excess model error}}
 +\underbrace{(k-1)\bigl[\Delta_{\mathcal F_{\mathsf S}}(B)\bigr]}_{\textnormal{selection gap}} + 
\underbrace{(k-1)\bigl[\nu(\mathsf S_G)\bigr]}_{\textnormal{error from imperfect selection}}. 
\end{equation}
Moreover, the systemic failure rate can be bounded as:
\[
 \Pr\Bigl(\bigcap_{h \in G} E_h\Bigr)
 \ge R(B)-\Delta_{\mathcal F_{\mathsf S}}(B)-\nu(\mathsf S_G).
\]
\end{proposition}
\begin{proof}
First, we bound the systemic failure rate. Let 
$q=\Pr(\bigcap_{h \in G} E_h)$. The selector fails either because all
models fail or because it chooses an incorrect answer when a correct
one is available, meaning that $q=\err(\mathsf S_G)-\nu(\mathsf S_G)$. 
Since the selector is affordable at budget $B$, this gives
\[
q=\err(\mathsf S_G)-\nu(\mathsf S_G)
\ge R(B)-\Delta_{\mathcal F_{\mathsf S}}(B)-\nu(\mathsf S_G).
\]
To bound error concentration, observe that $\sum_{h \in G} p_{h}$ counts
every query with an error at least once, and counts each query where
all models fail $k$ times. Thus: \[
\begin{aligned}
\Pr\Bigl(\bigcup_{h \in G} E_h\Bigr)
&\le \sum_{h \in G} p_{h}-(k-1)q \\
&\le R(B)+\sum_{h \in G}\delta_{h}(B)
 +(k-1)\bigl[\Delta_{\mathcal F_{\mathsf S}}(B)+\nu(\mathsf S_G)\bigr],
\end{aligned}
\]
where the last step uses $p_{h}=R(B)+\delta_{h}(B)$.
\end{proof}

Proposition \ref{prop:verification} shows a form of error concentration. To interpret this bound, we compare it with the voting bound in Theorem \ref{thm:voting-emh}. One way that the bound in Proposition \ref{prop:verification} is stronger is that the leading
term is $R(B)$ rather than $2R(B) - \Pr[E_{\cap}]$; note that $2R(B) - \Pr[E_{\cap}] \ge R(B)$ as long as the frontier model is in the group.
Moreover, there is also an additional error term from imperfect selection, so the stronger bound relies on the selector being sufficiently good at differentiating between correct and incorrect answers. The cost of the selector also needs to be sufficiently low. Such a guarantee may be possible if the selector has access to reasoning traces, or if the selector operates on open-ended tasks where verification is easy even when generation is more challenging. 

Proposition \ref{prop:verification} also shows a bound on the systemic failure: that is, the probability that all of the models fail. This shows a connection between the efficient market hypothesis for selection and the systemic failure rate \cite{bommasani2022monoculture, toups2023ecosystem, kim2025correlated}
which has commonly been used to measure monoculture. 

\section{Empirical Illustration on MMLU}\label{sec:empirical}

We use the Massive Multitask Language Understanding (MMLU) benchmark to provide an empirical illustration of the AIEMH and its consequences. We first compute the arbitrage gap for unanimous correction and routing, thereby evaluating the extent to which the AIEMH holds. These computed gaps
are the tolerances $\varepsilon$ for which each market satisfies
$\varepsilon$-no-arbitrage. Then, we evaluate the extent to which the models in the market satisfy the structural consequences derived in Sections \ref{sec:error-concentration}-\ref{sec:extensions}. 

\begin{figure}[!t]
  \centering
  \includegraphics[width=0.9\linewidth]{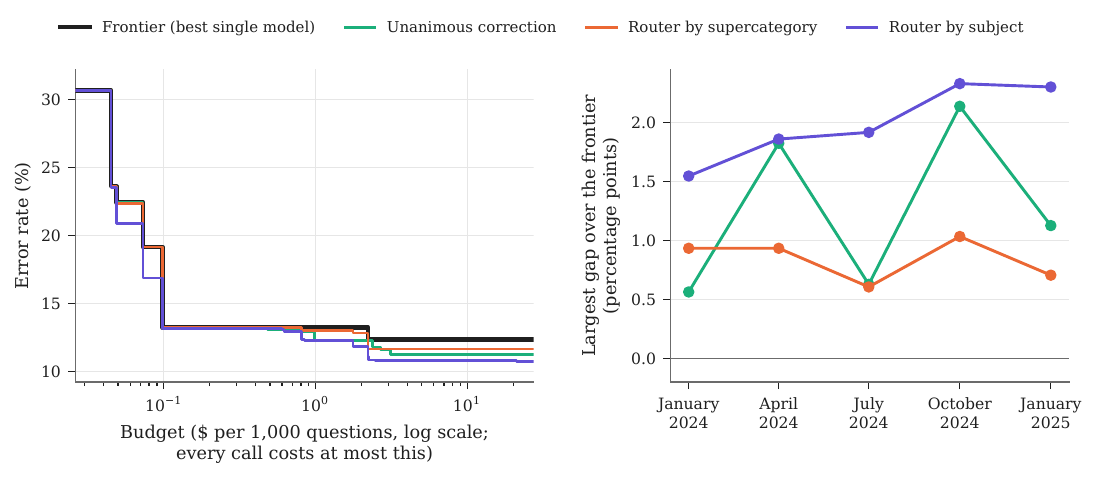}
  \caption{\textbf{Left:} the single-model frontier $R(B)$ and the lowest
  error $R_{\mathcal F}(B)$ of each ensemble class in the January 2025
  market (51 commercial models), against the budget in dollars per 1{,}000 queries
  on a logarithmic scale. \textbf{Right:} the largest arbitrage gap
  $\max_B\Delta_{\mathcal F}(B)$ of each class in each of the five
  markets, in percentage points.}
  \label{fig:exp-gaps}
\end{figure}

Our key findings are as follows. The AIEMH holds most strongly for routing by supercategory, followed by unanimous correction, followed by routing by subject (Figure \ref{fig:exp-gaps}). The models also exhibit strong forms of correlated failures. Specifically, the errors of near-frontier models are far more concentrated than if the models had made independent errors (Figure \ref{fig:exp-concentration}). Groups of near-frontier models also have a hard core almost as large as that of a single frontier model (Figure \ref{fig:exp-hardcore}), and model specialization is limited across most types of questions (Figure \ref{fig:exp-specialization}).

\subsection{Setup}\label{sec:exp-setup}

We instantiate the framework of Section~\ref{sec:setup} as follows. The benchmark is the test split of MMLU which consists of $n = 14{,}038$ non-malformed queries.\footnote{The test split of MMLU has 14{,}042 questions. In four of them, two identical answer options are both marked correct, so the question has no single correct answer. We drop these four (Appendix~\ref{app:exp-data}).} For each question, there are $K=5$ labels: the four answer options, one of which is correct, and a `no parse' label for any response that is not exactly one of the letters A, B, C or D (Appendix~\ref{app:exp-data}). We consider five markets given by different cutoff dates $t \in \left\{1/1/2024, 4/1/2024, 7/1/2024, 10/1/2024, 1/1/2025\right\}$. The market $\cM^t$ consists of all models on HELM's MMLU leaderboard \cite{liang2023helm} that are commercially available on date $t$
(Appendix~\ref{app:exp-markets}). To be consistent with the theory (Section~\ref{sec:setup}), we also add the four constant rules (that is, the rules that give the same answer option (A, B, C or D) on every question) to every market.\footnote{Including them is also realistic: a provider could, in principle, add a free constant rule to an ensemble. In our markets this rarely helps. Without the constant rules, the largest arbitrage gap of every ensemble class is the same in all five markets, and the largest improvement that we observe across all frontiers and all budgets is a mere $0.4$ percentage points.} This results in markets with 15, 29, 46, 43, and 51 commercial models in increasing order of cutoff date, together with the four constant rules. None of the commercial models is a reasoning model (Appendix~\ref{app:exp-markets}). For each commercial model $h$ and query $x_i$, we take $h(x_i)$ to be the pre-generated model response on HELM~\cite{liang2023helm}. The costs $\left\{c^t_h\right\}$ capture the average cost across the benchmark (MMLU test split) for model $h$ based on the prices at date $t$.\footnote{The prices of the commercial models are given by the lower of the price provided by the service HELM used to query the model (often Together AI) and the price posted by the model's own provider. The constant rules have price zero.} We assume that performing ensembling is itself costless.

We compute the frontiers and arbitrage gaps at a finite set of budgets $\mathcal{B}^t$, from the price of the cheapest commercial model up to the price of the most expensive model in $\cM^t$, which is exact because every frontier is a step function of the budget. Below the price of the cheapest commercial model, only the constant rules are affordable. For the single-model frontier and routing, $\mathcal{B}^t$ need only contain the distinct model prices, since these frontiers can change only where a model becomes newly affordable; for unanimous correction, it also contains the prices of the groups more accurate than every cheaper group, which we find with an exact branch-and-bound search (Appendix~\ref{app:exp-prices}). 
See Appendices~\ref{app:exp-data}--\ref{app:exp-prices} for further details.  

\paragraph{Ensemble classes.} We consider three ensemble classes $\mathcal{F}$ and compute the arbitrage gap $\Delta_{\mathcal F}(B)$ exactly for each market $t$ and each budget $B \in \mathcal{B}^t$. The first is unanimous correction $\mathcal F_{\rm UC}$ (Section~\ref{sec:vote-setup}). We compute the unanimous correction frontier by using the same branch-and-bound search (Appendix~\ref{app:exp-prices}) to find the lowest error that any affordable unanimous correction ensemble can achieve at budget $B$. The other two ensembles are routers (Section~\ref{sec:routing}). The first router uses a query's supercategory (4 values) as its signal, and the second uses the query's subject (57 values); both signals are given by MMLU \cite{hendrycks2021mmlu}, so we take the routing cost to be $d=0$. We compute each router frontier as the weighted sum, over the signal values $v$, of the lowest error of an affordable model on the queries with value $v$: $R_{\mathcal F_{\text{router}}}(B)=\sum_v\Pr[V=v]\min_{h\in\cM_B}\err(h\mid v)$. See Appendix~\ref{app:exp-gaps} for further details. Throughout, we choose every ensemble and every specialist using the correct answers to the same queries on which we evaluate it (that is, the entire 14{,}038-question test split), so all of our results are computed in hindsight. The arbitrage gaps we report are therefore upper bounds on the arbitrage that a provider could hope to gain without knowing the correct answers in advance.

\paragraph{Properties of models.} We also compute the structural properties of model errors derived in Sections~\ref{sec:voting}--\ref{sec:extensions}. First, for the eight most accurate models in each market, we compute the error spread $\Pr(E_{\cup})$, the fraction of queries that at least one of the models gets wrong. We compare it with the bound of Theorem~\ref{thm:voting-emh} and with the error spread the models would have if they erred independently (Proposition~\ref{prop:independent-spread}; Appendix~\ref{app:exp-concentration}). Second, we compute the mass $\beta(G)$ of the largest hard core of Definition~\ref{def:multi-core} exactly, by solving the linear program of Appendix~\ref{sec:core-certificate}, for the same eight models and for a group of three models.\footnote{Here no-parse is the fifth label, $K=5$. No question has no-parse as its correct answer, so the constraints of Definition~\ref{def:multi-core} also keep the alternative key from assigning it.} We compare it with the lower bound of Remark~\ref{rem:gw-group} and with the hard core of the most accurate model on its own (Appendix~\ref{app:exp-cores}). Finally, at a budget equal to the price of the most expensive model,\footnote{At this budget, every model in the market is affordable, so a router can send the queries of each supercategory or subject to whichever model has the lowest error on them.} we compute the advantage $\eta_v$ of the best model on each supercategory or subject $v$ over the best model overall, and compare it with the bound of Proposition~\ref{prop:specialists} (Appendix~\ref{app:exp-spec}). 

\subsection{Arbitrage gaps}\label{sec:exp-gaps}

Figure~\ref{fig:exp-gaps} depicts the arbitrage gap $\Delta_{\mathcal F}(B)$ of each of three ensemble classes. 
The left 
panel of Figure~\ref{fig:exp-gaps} depicts the single-model frontier $R(B)$ and the ensembled frontier $R_{\mathcal{F}}(B)$ for each ensemble class in the January 2025 market; here, the arbitrage gap $\Delta_{\mathcal{F}}(B) = R(B) - R_{\mathcal{F}}(B)$ is the gap between the two lines. The right panel shows the largest arbitrage gap $\sup_{B \in \mathcal{B}^t} \Delta_{\mathcal{F}}(B)$ over budget levels, separately for each of the five markets. Figure~\ref{fig:app-gap-lines} in Appendix~\ref{app:earlier-gaps} shows the left panel for the four earlier markets.

We observe a fairly consistent order across markets: generally, the router by subject achieves the largest arbitrage gap, followed by unanimous correction, and then the router by supercategory. The fact that subject routing leads to a higher arbitrage gap than supercategory routing is expected: 
since each subject belongs to one supercategory, subject signals are always at least as informative as supercategory signals. Our experiments further reveal that unanimous correction finds a smaller gap than the
subject router in every market, and a larger gap than the router
by supercategory in every market except January 2024. This means that the AIEMH holds most strongly for routing by supercategory, followed by unanimous correction, followed by routing by subject.  

To provide further intuition, we look in more detail at the January 2025 market. Unanimous correction turns out to use a subset of 3 models (Claude 3.5 Sonnet (October 2024), DeepSeek V3, and Gemini 1.5 Pro 002). The output of the default model, Claude 3.5 Sonnet (October 2024), is kept on 13{,}331 of 14{,}038 instances; on the 707 questions where an override occurs, the override leads to 394 correct answers, introduces 236 wrong answers, and replaces one wrong answer with another on the remaining 77. The supercategory router retains Claude 3.5 Sonnet (October 2024) on 2 of 4 supercategories and routes to alternative models on the other 2, gaining 97 questions on STEM and 2 questions on Humanities. On the other hand, the subject router retains Claude 3.5 Sonnet (October 2024) on only 13 of 57 subjects and switches to alternative models on the remaining 44, resulting in an aggregate gain of 229 questions. Observe that the aggregate gain from unanimous correction (158 questions) lies above the gain from routing to alternate models on 2 supercategories (99 questions) and below the gain from routing to alternate models on 44 subjects (229 questions).

\begin{figure}[!t]
  \centering
  \includegraphics[width=0.75\linewidth]{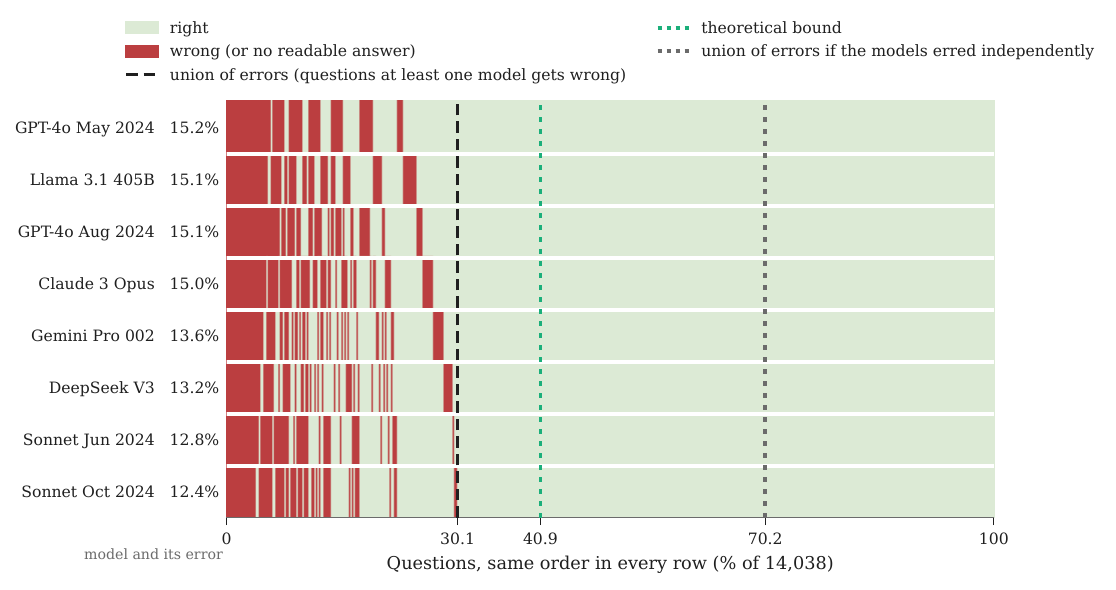}
  \caption{Errors of the eight most accurate models in the January 2025
  market. In each row, green marks questions the model answers correctly; red marks errors, including unparseable responses. Questions appear in the same order in every row. The dashed line marks the error spread, the fraction of
  queries missed by at least one model. The green dotted line marks the
  theoretical bound of Theorem~\ref{thm:voting-emh}, at a budget $B$
  equal to the eight models' combined price. The gray dotted line marks the error spread the models
  would have if they erred independently at the same error rates
  (Proposition~\ref{prop:independent-spread}).}
  \label{fig:exp-concentration}
\end{figure}

\subsection{Consequences of AIEMH}\label{sec:exp-structure}

Using the arbitrage gaps computed in Section~\ref{sec:exp-gaps}, we now
examine the resulting structural properties of model errors derived in our theoretical results. We find that the models' errors are strikingly correlated, and
in some cases more so than our bounds require.

\begin{figure}[!t]
  \centering
  \includegraphics[width=\linewidth]{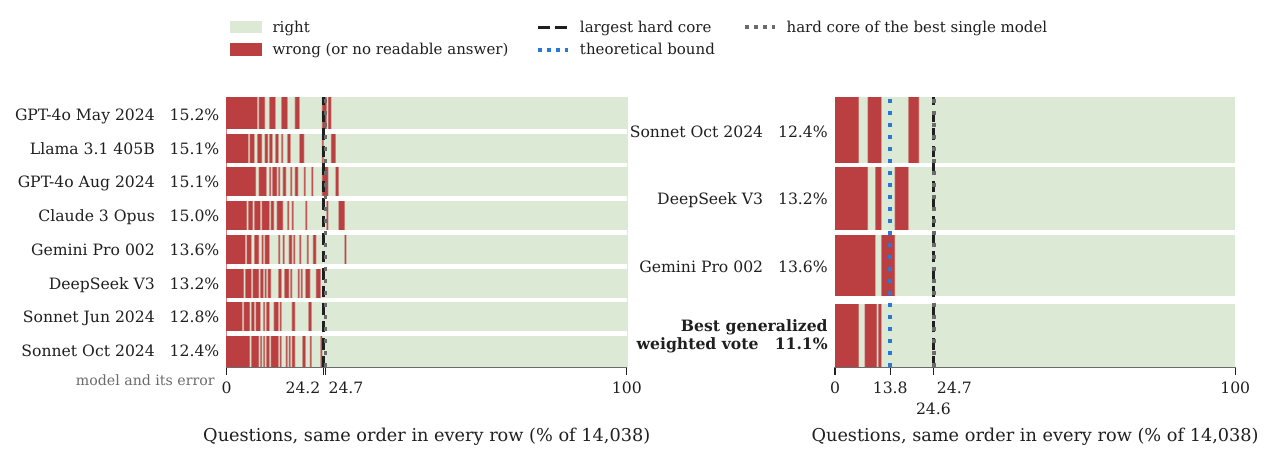}
  \caption{Largest hard cores in the January 2025 market.
  \textbf{Left:} the eight models of Figure~\ref{fig:exp-concentration}.
  \textbf{Right:} Claude 3.5 Sonnet (October 2024), DeepSeek V3 and
  Gemini 1.5 Pro 002 (combined price \$3.12 per 1{,}000 queries), with the best generalized
  weighted vote on these three models in the bottom row. Rows are models,
  with each model's error rate; columns are queries, in the same order in
  every row, with the queries in the hard core first, in decreasing order of
  weight. Red marks an error, including a no-parse. The dashed line marks
  the hard core mass $\beta(G)$. The gray dotted line marks the largest hard
  core of the most accurate member on its own. The blue dotted line marks the theoretical bound of Remark~\ref{rem:gw-group}, with $K=5$: $\frac54$ times the lowest error $\alpha(G)$ of a generalized weighted vote on the three models.}
  \label{fig:exp-hardcore}
\end{figure}
\paragraph{Error concentration.}
We find that the errors of near-frontier models are far more
concentrated than they would be if the models erred independently.
Figure~\ref{fig:exp-concentration} shows this for the eight most
accurate models in the January 2025 market. If these models erred
independently at their measured error rates, at least one of them would
be wrong on $70.2\%$ of queries
(Proposition~\ref{prop:independent-spread}). Instead, at least one of
them is wrong on only $30.1\%$ of queries. The errors are also more
concentrated than Theorem~\ref{thm:voting-emh} requires. This illustrates a strong form of correlated failures across models. 
Figure~\ref{fig:app-top8-union} in Appendix~\ref{app:earlier-structure} shows the same plot for the
four earlier markets.

\paragraph{Hard core.}
We find that groups of near-frontier models have a hard core which is almost as large as
the hard core of a single frontier model on its own. Figure~\ref{fig:exp-hardcore}
shows this for eight near-frontier models (left) and three (right). In January 2025 the most accurate model on its own has a hard core of
$24.7\%$ of queries. The largest hard core nearly matches it: $24.2\%$
for the eight models and $24.6\%$ for the three. Moreover, the hard core
barely shrinks as the group grows from three models to eight. This again depicts a strong form of correlated failures across the near-frontier models. 

For the three-model group, we additionally plot the theoretical bound
on the hard core: with $K=5$, its largest hard core is at least $\frac54$ times the
lowest error of a generalized weighted vote on the group.\footnote{This
is the bound of Remark~\ref{rem:gw-group}, not of
Theorem~\ref{thm:multi-core}, due to computational limitations. The
theorem uses the lowest error of a generalized weighted vote on any
affordable group in the market, and computing the lowest error for each group requires solving its own
mixed-integer program. The remark needs only the plotted group. The remark's
bound is at least as large as the theorem's.} The
measured hard core is far larger than this guarantee. We rank providers by the accuracy of their best model and select that model from each of the top three providers. We restrict this comparison to three
models because computing the lowest error of a generalized weighted
vote requires solving a mixed-integer program that becomes computationally expensive
for larger groups (Appendix~\ref{app:exp-cores}).
Figures~\ref{fig:app-top8-cores} and~\ref{fig:app-thm-cores} in Appendix~\ref{app:earlier-structure} show the same plots for the
four earlier markets.

\begin{figure}[!t]
  \centering
  \begin{subfigure}[b]{0.505\linewidth}
    \centering
    \includegraphics[height=2.2in]{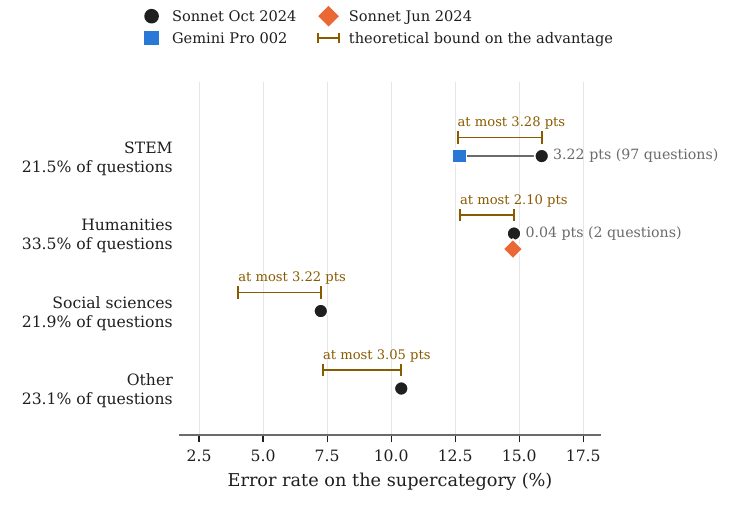}
    \caption{Supercategories.}
  \end{subfigure}\hfill
  \begin{subfigure}[b]{0.475\linewidth}
    \centering
    \includegraphics[height=2.2in]{figures/consequences/specialization/subjects/subjects_2025-01.pdf}
    \caption{Subjects.}
  \end{subfigure}
  \caption{Best model overall against the best model on each type of
  question in the January 2025 market, at a budget equal to the price of the most expensive model. (a) For each supercategory, the error of the best model
  overall (circle) and of the best model on that supercategory if it is a
  different model. The bracket above each row runs from the best model's
  error down by the bound of Proposition~\ref{prop:specialists}: the
  gap of the supercategory router divided by the share of the queries in
  that supercategory. (b) Histogram over the 57 subjects of the advantage of
  the best model in each subject over the best model overall, in percentage points,
  with each subject weighted by its share of the queries. The four
  subjects with the largest advantages are named.}
  \label{fig:exp-specialization}
\end{figure}
\paragraph{Specialization.}
We find that model specialization is limited: on most types of questions, the best model overall performs about as well as the best model for that type of question. The exceptions are STEM-related categories. We compare
the two at a budget equal to the price of the most expensive model, so the best model overall is
Claude 3.5 Sonnet (October 2024). Figure~\ref{fig:exp-specialization}(a) performs this analysis when the types of questions are given by the 4 supercategories. We observe that on humanities, social sciences
and other, no model improves meaningfully on the best model overall. However, on
STEM, Gemini 1.5 Pro 002 does better, and its advantage nearly reaches
the limit that Proposition~\ref{prop:specialists} allows.\footnote{To apply Proposition \ref{prop:specialists}, we take the budget to be equal to the price of the most expensive model in the market, and compute the arbitrage gap at that budget level.}
Figure~\ref{fig:exp-specialization}(b) does the same for the 57 subjects.
In most subjects, the best model is close to the best model overall, and the
large advantages occur on a few small mathematics and physics subjects.
This pattern is consistent with Proposition~\ref{prop:specialists}: a
specialist's advantage on a type of question is limited by the routing
gap divided by that type's share of the queries, so large advantages can
persist only on rare query categories. 
Figures~\ref{fig:app-supercategories} and~\ref{fig:app-subjects} in Appendix~\ref{app:earlier-structure} show the same plots for the
four earlier markets.

\section*{Acknowledgments}
This project was supported in part by NSF grant RI-2551608, NSF CAREER \#2543725, the Simons Collaboration on Algorithmic Fairness, a gift from Coefficient Giving, and a gift from Apple.

\bibliographystyle{plainnat}
\bibliography{references}

@misc{olmedo2026,
  author        = {Olmedo, Ricardo and Sch{\"o}lkopf, Bernhard and Hardt, Moritz},
  title         = {Computational Arbitrage in {AI} Model Markets},
  year          = {2026},
  eprint        = {2603.22404},
  archiveprefix = {arXiv},
  howpublished  = {arXiv preprint arXiv:2603.22404},
  url           = {https://arxiv.org/abs/2603.22404}
}

@article{fama1970,
  author  = {Fama, Eugene F.},
  title   = {Efficient Capital Markets: A Review of Theory and Empirical Work},
  journal = {The Journal of Finance},
  volume  = {25},
  number  = {2},
  pages   = {383--417},
  year    = {1970}
}

@inproceedings{li2025hardness,
  author    = {Li, Yunqi and Vasudevan, Prashant Nalini},
  title     = {Hardness Amplification for Real-Valued Functions},
  booktitle = {40th Computational Complexity Conference (CCC 2025)},
  series    = {Leibniz International Proceedings in Informatics (LIPIcs)},
  volume    = {339},
  pages     = {2:1--2:25},
  publisher = {Schloss Dagstuhl -- Leibniz-Zentrum f{\"u}r Informatik},
  year      = {2025},
  doi       = {10.4230/LIPIcs.CCC.2025.2}
}

@inproceedings{lee2011computational,
  author    = {Lee, Chia-Jung and Lu, Chi-Jen and Tsai, Shi-Chun},
  title     = {Computational Randomness from Generalized Hardcore Sets},
  booktitle = {Fundamentals of Computation Theory (FCT 2011)},
  series    = {Lecture Notes in Computer Science},
  volume    = {6914},
  pages     = {78--89},
  publisher = {Springer},
  year      = {2011},
  doi       = {10.1007/978-3-642-22953-4_7}
}

@misc{gopalan2026masking,
  author        = {Gopalan, Parikshit and Prabhakaran, Manoj and Tankala, Pranay},
  title         = {Universal Hardness From Masking Channels},
  year          = {2026},
  eprint        = {2611.05296},
  archiveprefix = {arXiv},
  primaryclass  = {cs.LG},
  howpublished  = {\href{https://arxiv.org/abs/2611.05296}{arXiv:2611.05296}},
  doi           = {10.48550/arXiv.2611.05296},
  url           = {https://arxiv.org/abs/2611.05296}
}

@inproceedings{dasaratha2025markets,
  author        = {Dasaratha, Krishna and Ortner, Juan and Zhu, Chengyang},
  title         = {Markets for Models},
  booktitle     = {Proceedings of the 26th ACM Conference on Economics and Computation},
  pages         = {252},
  publisher     = {ACM},
  year          = {2025},
  eprint        = {2503.02946},
  archiveprefix = {arXiv},
  primaryclass  = {econ.TH},
  doi           = {10.1145/3736252.3742524},
  url           = {https://doi.org/10.1145/3736252.3742524},
  note          = {Full version: \url{https://arxiv.org/abs/2503.02946}}
}

@inproceedings{bommasani2022monoculture,
  author    = {Bommasani, Rishi and Creel, Kathleen A. and Kumar, Ananya and Jurafsky, Dan and Liang, Percy},
  title     = {Picking on the Same Person: Does Algorithmic Monoculture Lead to Outcome Homogenization?},
  booktitle = {Advances in Neural Information Processing Systems},
  volume    = {35},
  pages     = {3663--3678},
  year      = {2022},
  url       = {https://proceedings.neurips.cc/paper_files/paper/2022/hash/17a234c91f746d9625a75cf8a8731ee2-Abstract-Conference.html}
}

@inproceedings{goel2025great,
  author    = {Goel, Shashwat and Str{\"u}ber, Joschka and Auzina, Ilze Amanda and Chandra, Karuna K. and Kumaraguru, Ponnurangam and Kiela, Douwe and Prabhu, Ameya and Bethge, Matthias and Geiping, Jonas},
  title     = {Great Models Think Alike and this Undermines {AI} Oversight},
  booktitle = {Proceedings of the 42nd International Conference on Machine Learning},
  series    = {Proceedings of Machine Learning Research},
  volume    = {267},
  pages     = {19621--19678},
  publisher = {PMLR},
  year      = {2025},
  url       = {https://proceedings.mlr.press/v267/goel25b.html}
}

@inproceedings{kim2025correlated,
  author    = {Kim, Elliot Myunghoon and Garg, Avi and Peng, Kenny and Garg, Nikhil},
  title     = {Correlated Errors in Large Language Models},
  booktitle = {Proceedings of the 42nd International Conference on Machine Learning},
  series    = {Proceedings of Machine Learning Research},
  volume    = {267},
  pages     = {30038--30066},
  publisher = {PMLR},
  year      = {2025},
  url       = {https://proceedings.mlr.press/v267/kim25e.html}
}

@inproceedings{eaton2026anchoring,
  author    = {Eaton, Eric and Goel, Surbhi and Hussing, Marcel and Kearns, Michael and Roth, Aaron and Sengupta, Sikata Bela and Sorrell, Jessica},
  title     = {Model Agreement via Anchoring},
  booktitle = {Proceedings of Thirty Ninth Conference on Learning Theory},
  series    = {Proceedings of Machine Learning Research},
  volume    = {336},
  pages     = {5625--5661},
  publisher = {PMLR},
  year      = {2026},
  url       = {https://proceedings.mlr.press/v336/eaton26a.html}
}

@article{klivansservedio2003,
  author  = {Klivans, Adam R. and Servedio, Rocco A.},
  title   = {Boosting and Hard-Core Set Construction},
  journal = {Machine Learning},
  volume  = {51},
  number  = {3},
  pages   = {217--238},
  year    = {2003},
  doi     = {10.1023/A:1022949332276},
  url     = {https://doi.org/10.1023/A:1022949332276}
}

@article{chen2024frugalgpt,
  author  = {Chen, Lingjiao and Zaharia, Matei and Zou, James},
  title   = {{FrugalGPT}: How to Use Large Language Models While Reducing Cost and Improving Performance},
  journal = {Transactions on Machine Learning Research},
  year    = {2024},
  url     = {https://openreview.net/forum?id=cSimKw5p6R}
}

@inproceedings{ong2025routellm,
  author    = {Ong, Isaac and Almahairi, Amjad and Wu, Vincent and Chiang, Wei-Lin and Wu, Tianhao and Gonzalez, Joseph E. and Kadous, M. Waleed and Stoica, Ion},
  title     = {{RouteLLM}: Learning to Route {LLM}s from Preference Data},
  booktitle = {The Thirteenth International Conference on Learning Representations},
  year      = {2025},
  url       = {https://proceedings.iclr.cc/paper_files/paper/2025/hash/5503a7c69d48a2f86fc00b3dc09de686-Abstract-Conference.html}
}

@inproceedings{impagliazzo1995,
  author    = {Impagliazzo, Russell},
  title     = {Hard-Core Distributions for Somewhat Hard Problems},
  booktitle = {Proceedings of the 36th Annual IEEE Symposium on Foundations of Computer Science},
  pages     = {538--545},
  publisher = {IEEE},
  year      = {1995},
  doi       = {10.1109/SFCS.1995.492584},
  url       = {https://doi.org/10.1109/SFCS.1995.492584}
}

@inproceedings{geirhos2020beyond,
  author    = {Geirhos, Robert and Meding, Kristof and Wichmann, Felix A.},
  title     = {Beyond Accuracy: Quantifying Trial-by-Trial Behaviour of {CNNs} and Humans by Measuring Error Consistency},
  booktitle = {Advances in Neural Information Processing Systems},
  year      = {2020}
}

@inproceedings{toups2023ecosystem,
  author    = {Toups, Connor and Bommasani, Rishi and Creel, Kathleen A. and Bana, Sarah H. and Jurafsky, Dan and Liang, Percy},
  title     = {Ecosystem-level Analysis of Deployed Machine Learning Reveals Homogeneous Outcomes},
  booktitle = {Advances in Neural Information Processing Systems},
  year      = {2023}
}

@inproceedings{hendrycks2021mmlu,
  title     = {Measuring Massive Multitask Language Understanding},
  author    = {Hendrycks, Dan and Burns, Collin and Basart, Steven and Zou, Andy and Mazeika, Mantas and Song, Dawn and Steinhardt, Jacob},
  booktitle = {International Conference on Learning Representations},
  year      = {2021}
}

@article{liang2023helm,
  title   = {Holistic Evaluation of Language Models},
  author  = {Liang, Percy and Bommasani, Rishi and Lee, Tony and Tsipras, Dimitris and Soylu, Dilara and Yasunaga, Michihiro and Zhang, Yian and Narayanan, Deepak and Wu, Yuhuai and Kumar, Ananya and others},
  journal = {Transactions on Machine Learning Research},
  year    = {2023}
}

@article{huangfu2018highs,
  title   = {Parallelizing the dual revised simplex method},
  author  = {Huangfu, Qi and Hall, J. A. Julian},
  journal = {Mathematical Programming Computation},
  volume  = {10},
  number  = {1},
  pages   = {119--142},
  year    = {2018}
}

@misc{okati2026circumventing,
  author        = {Okati, Nastaran and Olmedo, Ricardo and Hardt, Moritz},
  title         = {Circumventing the Computational Hardness of Computational Arbitrage},
  year          = {2026},
  eprint        = {2610.40831},
  archiveprefix = {arXiv},
  howpublished  = {arXiv preprint arXiv:2610.40831},
  url           = {https://arxiv.org/abs/2610.40831}
}

@misc{donahue2026aggregation,
  author        = {Donahue, Kate and Raghavan, Manish},
  title         = {Impacts of Aggregation on Model Diversity and Consumer Utility},
  year          = {2026},
  eprint        = {2602.23293},
  archiveprefix = {arXiv},
  howpublished  = {arXiv preprint arXiv:2602.23293},
  url           = {https://arxiv.org/abs/2602.23293}
}

@article{kleinberg2021monoculture,
  author  = {Kleinberg, Jon and Raghavan, Manish},
  title   = {Algorithmic Monoculture and Social Welfare},
  journal = {Proceedings of the National Academy of Sciences},
  volume  = {118},
  number  = {22},
  pages   = {e2018340118},
  year    = {2021}
}

@inproceedings{jagadeesan2023bayesrisk,
  author    = {Jagadeesan, Meena and Jordan, Michael I. and Steinhardt, Jacob and Haghtalab, Nika},
  title     = {Improved {Bayes} Risk Can Yield Reduced Social Welfare Under Competition},
  booktitle = {Advances in Neural Information Processing Systems},
  year      = {2023}
}

@misc{raman2026leaderboards,
  author        = {Raman, Naveen and Fang, Fei and Chen, Yiling},
  title         = {Strategic Competition and Convergence in {LLM} Leaderboards},
  year          = {2026},
  eprint        = {2611.09780},
  archiveprefix = {arXiv},
  howpublished  = {arXiv preprint arXiv:2611.09780},
  url           = {https://arxiv.org/abs/2611.09780}
}

@misc{raghavan2024competition,
  author        = {Raghavan, Manish},
  title         = {Competition and Diversity in Generative {AI}},
  year          = {2024},
  eprint        = {2412.08610},
  archiveprefix = {arXiv},
  howpublished  = {arXiv preprint arXiv:2412.08610},
  url           = {https://arxiv.org/abs/2412.08610}
}

@inproceedings{impagliazzo2022reproducibility,
  author    = {Impagliazzo, Russell and Lei, Rex and Pitassi, Toniann and Sorrell, Jessica},
  title     = {Reproducibility in Learning},
  booktitle = {Proceedings of the 54th Annual ACM Symposium on Theory of Computing (STOC)},
  pages     = {818--831},
  year      = {2022}
}

@incollection{dybvigross2003,
  author    = {Dybvig, Philip H. and Ross, Stephen A.},
  title     = {Arbitrage, State Prices and Portfolio Theory},
  booktitle = {Handbook of the Economics of Finance},
  volume    = {1B},
  pages     = {605--637},
  publisher = {Elsevier},
  year      = {2003},
  doi       = {10.1016/S1574-0102(03)01019-7}
}

@article{ross1976,
  author  = {Ross, Stephen A.},
  title   = {The Arbitrage Theory of Capital Asset Pricing},
  journal = {Journal of Economic Theory},
  volume  = {13},
  number  = {3},
  pages   = {341--360},
  year    = {1976},
  doi     = {10.1016/0022-0531(76)90046-6}
}

@article{sharpe1964,
  author  = {Sharpe, William F.},
  title   = {Capital Asset Prices: A Theory of Market Equilibrium under Conditions of Risk},
  journal = {The Journal of Finance},
  volume  = {19},
  number  = {3},
  pages   = {425--442},
  year    = {1964},
  doi     = {10.1111/j.1540-6261.1964.tb02865.x}
}

@article{creel2022leviathan,
  author  = {Creel, Kathleen and Hellman, Deborah},
  title   = {The Algorithmic Leviathan: Arbitrariness, Fairness, and Opportunity in Algorithmic Decision-Making Systems},
  journal = {Canadian Journal of Philosophy},
  volume  = {52},
  number  = {1},
  pages   = {26--43},
  year    = {2022},
  doi     = {10.1017/can.2022.3}
}

@inproceedings{marx2020multiplicity,
  author    = {Marx, Charles and Calmon, Flavio and Ustun, Berk},
  title     = {Predictive Multiplicity in Classification},
  booktitle = {Proceedings of the 37th International Conference on Machine Learning},
  series    = {Proceedings of Machine Learning Research},
  volume    = {119},
  pages     = {6765--6774},
  year      = {2020}
}

@inproceedings{black2022multiplicity,
  author    = {Black, Emily and Raghavan, Manish and Barocas, Solon},
  title     = {Model Multiplicity: Opportunities, Concerns, and Solutions},
  booktitle = {Proceedings of the 2022 ACM Conference on Fairness, Accountability, and Transparency},
  pages     = {850--863},
  year      = {2022},
  doi       = {10.1145/3531146.3533149}
}

@inproceedings{gorecki2025monoculture,
  author    = {Gorecki, Mila and Hardt, Moritz},
  title     = {Monoculture or Multiplicity: Which Is It?},
  booktitle = {Advances in Neural Information Processing Systems},
  year      = {2025}
}

@misc{wu2024generative,
  author        = {Wu, Fan and Black, Emily and Chandrasekaran, Varun},
  title         = {Generative Monoculture in Large Language Models},
  year          = {2024},
  eprint        = {2407.02209},
  archiveprefix = {arXiv},
  howpublished  = {arXiv preprint arXiv:2407.02209},
  url           = {https://arxiv.org/abs/2407.02209}
}

@misc{bommasani2021foundation,
  author        = {Bommasani, Rishi and others},
  title         = {On the Opportunities and Risks of Foundation Models},
  year          = {2021},
  eprint        = {2108.07258},
  archiveprefix = {arXiv},
  howpublished  = {arXiv preprint arXiv:2108.07258},
  url           = {https://arxiv.org/abs/2108.07258}
}

@inproceedings{mania2019similarity,
  author    = {Mania, Horia and Miller, John and Schmidt, Ludwig and Hardt, Moritz and Recht, Benjamin},
  title     = {Model Similarity Mitigates Test Set Overuse},
  booktitle = {Advances in Neural Information Processing Systems},
  year      = {2019}
}

@inproceedings{chen2019pricing,
  author    = {Chen, Lingjiao and Koutris, Paraschos and Kumar, Arun},
  title     = {Towards Model-based Pricing for Machine Learning in a Data Marketplace},
  booktitle = {Proceedings of the 2019 International Conference on Management of Data (SIGMOD)},
  pages     = {1535--1552},
  year      = {2019},
  doi       = {10.1145/3299869.3300078}
}

@inproceedings{mccoy2019right,
  author    = {McCoy, R. Thomas and Pavlick, Ellie and Linzen, Tal},
  title     = {Right for the Wrong Reasons: Diagnosing Syntactic Heuristics in Natural Language Inference},
  booktitle = {Proceedings of the 57th Annual Meeting of the Association for Computational Linguistics},
  pages     = {3428--3448},
  year      = {2019},
  doi       = {10.18653/v1/P19-1334}
}

@inproceedings{geirhos2021partial,
  author    = {Geirhos, Robert and Narayanappa, Kantharaju and Mitzkus, Benjamin and Thieringer, Tizian and Bethge, Matthias and Wichmann, Felix A. and Brendel, Wieland},
  title     = {Partial Success in Closing the Gap Between Human and Machine Vision},
  booktitle = {Advances in Neural Information Processing Systems},
  year      = {2021}
}

@misc{sakana2026fugu,
  author       = {{Sakana AI}},
  title        = {Sakana {Fugu}: One Model to Command Them All},
  year         = {2026},
  month        = jun,
  howpublished = {Blog post, \url{https://sakana.ai/fugu-release/}},
  note         = {Accessed December 3, 2026}
}

@misc{collina2025emergent,
  author        = {Collina, Natalie and Goel, Surbhi and Roth, Aaron and Ryu, Emily and Shi, Mirah},
  title         = {Emergent Alignment via Competition},
  year          = {2025},
  eprint        = {2509.15090},
  archiveprefix = {arXiv},
  howpublished  = {arXiv preprint arXiv:2509.15090},
  url           = {https://arxiv.org/abs/2509.15090}
}

@misc{zhang2026predictable,
  author        = {Zhang, Guanhua and Hardt, Moritz},
  title         = {Predictable Performance Is Suboptimal, and What It Means for Model Routing},
  year          = {2026},
  eprint        = {2610.31428},
  archiveprefix = {arXiv},
  howpublished  = {arXiv preprint arXiv:2610.31428},
  url           = {https://arxiv.org/abs/2610.31428}
}

\appendix
\section{Omitted Details for Voting}\label{app:consequences}

\subsection{General bounds on shared failures}\label{app:shared-failures}\label{app:voting-bound}

In Corollary~\ref{cor:voting-shared}, we showed that under exact no-arbitrage, frontier-matching models must each err on at least half of the disagreement set. Here we extend these shared-failure guarantees to groups with unequal error rates and nonzero arbitrage gaps.

Observe first that the proof of Theorem~\ref{thm:voting-emh} applies with any common lower bound $\underline p \ge 0$ on the error of every unanimous correction formed within $G$. Dropping the nonnegative term $\Pr(E_\cap)$ yields, for any group $G$ of $k \ge 1$ models,
\begin{equation}\label{eq:local-union}
    \Pr(E_\cup)
    \le \sum_{h\in G} p_h - (k-2)\underline p ,
\end{equation}
where $E_\cup = \bigcup_{h\in G} E_h$ (for $k=1$, the bound holds trivially since $\underline p \ge 0$).

\paragraph{Errors conditional on a group mistake.}
Let $G$ be a nonempty affordable group of $k$ models with $\Pr(E_\cup) > 0$, and let $\underline p \ge 0$ be a lower bound on the error of every affordable unanimous correction, as in~\eqref{eq:local-union}. Write $e_G = \sum_{h\in G}(p_h - \underline p)$ for the group's total excess error over $\underline p$, and $S = \sum_{h\in G}\1_{E_h}$ for the number of models in $G$ that err on the sampled query. Rewriting~\eqref{eq:local-union} gives $\Pr(E_\cup) \le 2\underline p + e_G$, which implies that all $k$ models are simultaneously correct on at least a $1 - 2\underline p - e_G$ fraction of the benchmark. Moreover, because $E_h \subseteq E_\cup$ and $\E[S] = \sum_{h\in G} p_h = k\underline p + e_G$, dividing by $\Pr(E_\cup) \le 2\underline p + e_G$ gives, for every $h \in G$,
\[
    \Pr(E_h\mid E_\cup) \ge \frac{p_h}{2\underline p + e_G}
    \qquad\text{and}\qquad
    \E[S\mid E_\cup] \ge \frac{k\underline p + e_G}{2\underline p + e_G}.
\]
In particular, when $G$ consists of $k \ge 2$ models that each match the frontier error $p_h = R(B) > 0$, setting $\underline p = R(B) - \Delta_{\rm UC}(B)$ (or directly applying~\eqref{eq:voting-emh} with $\Pr(E_\cap) \ge 0$) gives $\Pr(E_\cup) \le 2R(B) + (k-2)\Delta_{\rm UC}(B)$, and therefore
\[
    \Pr(E_h\mid E_\cup) \ge \frac{R(B)}{2R(B) + (k-2)\Delta_{\rm UC}(B)}
    \qquad\text{and}\qquad
    \E[S\mid E_\cup] \ge \frac{kR(B)}{2R(B) + (k-2)\Delta_{\rm UC}(B)}.
\]

\section{Omitted Proofs for Hard Cores}\label{app:multiclass}\label{sec:multi-proofs}

In this appendix, we present the full proofs of Theorems~\ref{thm:multi-core} and~\ref{thm:multi-price}.

\subsection{Proof of Theorem~\ref{thm:multi-core}}\label{sec:core-certificate}

\begin{proof}[Proof of Theorem~\ref{thm:multi-core}]
Following the sketch in Section~\ref{sec:multiclass}, we first express $\beta(G)$ as the minimum multiclass hinge loss of a generalized weighted vote on $G$ via LP duality, and then round a vote with small hinge loss to a deterministic vote with small $0\text{--}1$ error.

\proofstep{1. Hinge-loss duality}
To express the balance conditions of Definition~\ref{def:multi-core} linearly, we represent a weighting $w \in [0,1]^n$ and a randomized alternative key $Y' \ne Y$ together using nonnegative variables $\omega_{i,r} = w_i \Pr[Y' = r \mid X = x_i]$ for $i \in [n]$ and $r \in [K]$. Under this parameterization, the constraint $Y' \ne Y$ becomes $\omega_{i,y_i} = 0$, and $w_i \le 1$ becomes $w_i = \sum_{r \in [K]} \omega_{i,r} \le 1$. Conversely, any such $\omega$ with positive total weight recovers $w_i = \sum_{r \in [K]} \omega_{i,r}$ and $\Pr[Y' = r \mid X = x_i] = \omega_{i,r}/w_i$ on positive-weight queries. Let $\mathcal{W}$ denote the compact convex set of all such valid $\omega$.

By Definition~\ref{def:multi-core}, $\beta(G)$ is the maximum of the core mass $\frac{1}{n}\sum_{i=1}^n w_i$ over all $\omega \in \mathcal{W}$ satisfying the balance constraints
\begin{equation}\label{eq:linear-confusion}
    \sum_{i:\, h(x_i)=o,\, y_i=a} w_i - \sum_{i:\, h(x_i)=o} \omega_{i,a} = 0
    \qquad \text{for all } h \in G, o,a \in [K].
\end{equation}
Note that summing~\eqref{eq:linear-confusion} over $o \in [K]$ for any fixed $h \in G$ also implies the label-balance identities
\begin{equation}\label{eq:linear-label-balance}
    \sum_{i:\, y_i=a} w_i - \sum_{i=1}^n \omega_{i,a} = 0
    \qquad \text{for all } a \in [K].
\end{equation}
We now form the Lagrangian by introducing multipliers $\frac{1}{n}\lambda_h(o,a) \in \R$ for each $h \in G$ and $o,a \in [K]$. Writing $F_a(x) = \sum_{h\in G}\lambda_h(h(x), a)$ for the corresponding generalized weighted vote scores gives us
\[
    \sum_{h \in G}\sum_{o,a \in [K]} \lambda_h(o,a)
      \left(\sum_{i:\, h(x_i)=o,\, y_i=a} w_i - \sum_{i:\, h(x_i)=o} \omega_{i,a}\right)
    = \sum_{i=1}^n \sum_{r \in [K]} \omega_{i,r} \bigl(F_{y_i}(x_i) - F_r(x_i)\bigr).
\]
Since $\lambda$ is unconstrained, taking the infimum over $\lambda$ evaluates to $0$ when $\omega$ satisfies~\eqref{eq:linear-confusion}, and $-\infty$ otherwise. Applying strong LP duality therefore gives us
\begin{align*}
    \beta(G)
    &= \max_{\omega \in \mathcal{W}}\inf_{\lambda}
      \frac{1}{n}\sum_{i=1}^n \sum_{r \in [K]} \omega_{i,r} \bigl(1 - F_{y_i}(x_i) + F_r(x_i)\bigr) \\
    &= \inf_{\lambda}\max_{\omega \in \mathcal{W}}
      \frac{1}{n}\sum_{i=1}^n \sum_{r \in [K]} \omega_{i,r} \bigl(1 - F_{y_i}(x_i) + F_r(x_i)\bigr)
    = \inf_{\lambda} \frac{1}{n}\sum_{i=1}^n (1 - m_i)_+,
\end{align*}
where $(t)_+ = \max\{0,t\}$ and $m_i = F_{y_i}(x_i) - \max_{r \ne y_i} F_r(x_i)$ is the vote's margin on query $i$. Here the last equality holds because the inner maximum over $\omega \in \mathcal{W}$ decomposes across queries $i \in [n]$, attaining $(1 - m_i)_+$ on each query.

\proofstep{2. Random thresholding}
Fix any weights $\lambda$ with scores $F_a(x)$ and margins $m_i$. Since $\1\{m_i \le 0\} \le (1 - m_i)_+$, the $0\text{--}1$ error of $F$ is already upper-bounded by its hinge loss, which immediately gives $\beta(G) \ge R(B) - \Delta_{\rm GW}(B)$. To obtain the sharper factor $\frac{K}{K-1}$, we draw a label $J \in [K]$ and a shift $\tau \in (0,1)$ independently and uniformly at random, and add $\tau$ to $F_J(x)$ on every query. Because $G$ is nonempty, this shifted rule remains a generalized weighted vote on $G$ (implemented by adding $\tau$ to $\lambda_h(o, J)$ for one fixed $h \in G$ and all $o \in [K]$).

Fix a query $i$ and conservatively count any tie for the highest score as an error. If $J = y_i$, the shifted margin becomes $m_i + \tau$, so an error occurs only if $\tau \le -m_i$, which happens with probability $\min\{1, (-m_i)_+\} \le (-m_i)_+$. If $J \ne y_i$, increasing a single wrong label's score by $\tau$ reduces the margin by at most $\tau$, so an error occurs only if $\tau \ge m_i$, which happens with probability $(1 - m_i)_+ - (-m_i)_+$. Averaging over the uniform choice of $J \in [K]$ and using $K \ge 2$ gives us
\[
    \Pr_{J,\tau}[\text{shifted vote errs on query } i]
    \le \frac{1}{K}(-m_i)_+ + \frac{K-1}{K}\bigl((1 - m_i)_+ - (-m_i)_+\bigr)
    \le \frac{K-1}{K}(1 - m_i)_+.
\]
Averaging over $i \in [n]$ implies that there exists a deterministic choice of $(J,\tau)$ whose corresponding generalized weighted vote on $G$ has error at most $\frac{K-1}{K} \cdot \frac{1}{n}\sum_{i=1}^n (1 - m_i)_+$. Since $G$ is affordable at budget $B$, this vote belongs to $\mathcal{F}_{\rm GW}(B)$ and therefore has error at least $R(B) - \Delta_{\rm GW}(B)$. Taking the infimum over $\lambda$ yields
\[
    R(B) - \Delta_{\rm GW}(B) \le \frac{K-1}{K}\inf_{\lambda}\frac{1}{n}\sum_{i=1}^n (1 - m_i)_+ = \frac{K-1}{K}\beta(G),
\]
and rearranging gives~\eqref{eq:multi-size}.
\end{proof}

\begin{remark}\label{rem:gw-group}
For a fixed group $G$, the proof of Theorem~\ref{thm:multi-core} constructs a generalized weighted vote using only models in $G$. Letting $\alpha(G)$ denote the lowest error of any generalized weighted vote on $G$, the same argument gives
\[
    \beta(G) \ge \frac{K}{K-1}\,\alpha(G).
\]
Unlike~\eqref{eq:multi-size}, this bound can be computed directly from the predictions of models in $G$ without computing the marketwide arbitrage gap $\Delta_{\rm GW}(B)$. If $G$ is affordable at budget $B$, then $\alpha(G) \ge R(B) - \Delta_{\rm GW}(B)$, recovering~\eqref{eq:multi-size}.
\end{remark}

\paragraph{Tightness across error rates.}
The bound in Theorem~\ref{thm:multi-core} is tight at every rational core mass $t\in(0,1]$, even for a single model. To see this, partition the benchmark so that on a subset $T$ of mass $t$, all $K$ labels appear equally often and a model $h$ always outputs $1$; outside $T$, let both the true label and $h$'s output always be $2$. Any prediction rule that depends only on $h(x)$ must err on at least a $\frac{K-1}{K}$ fraction of $T$, so its overall error is at least $t\frac{K-1}{K}$, which the constant rule $2$ already achieves. Thus, in a market consisting of $h$ and the constant rules, we have $R(B) = t\frac{K-1}{K}$ and $\Delta_{\rm GW}(B) = 0$ whenever $c_h \le B$.

On the other hand, cyclically permuting the $K$ labels on $T$ makes $T$ a valid hard core of mass $t$. Moreover, no hard core can place positive weight outside $T$: outside $T$, $h$ always outputs $2$ and the true label is always $2$, whereas $Y' \ne Y$ can never equal $2$, so the balance condition~\eqref{eq:linear-confusion} for $(o,a)=(2,2)$ forces all weights outside $T$ to zero. Hence $\beta(\{h\}) = t = \frac{K}{K-1}[R(B)-\Delta_{\rm GW}(B)]$.

\subsection{Proof of Theorem~\ref{thm:multi-price}}\label{app:core-price-proof}

Fix a budget $B>0$ such that $R(B)-\Delta_{\rm GW}(B) > 0$. Write $s = \frac{K}{K-1}[R(B)-\Delta_{\rm GW}(B)]$ for the target core mass in~\eqref{eq:marketwide-mass}, and set $\kappa = 1 + 2\log\frac{K-1}{s}$, so that the right-hand side of~\eqref{eq:multi-price} equals $\sqrt{\kappa c_h / B}$. For probability distributions $q', q$ over the same finite set, we write $\KL(q'\Vert q) = \sum_{i:\, q'_i>0} q'_i\log(q'_i/q_i)$ for their KL divergence (using natural logarithms, with $\KL(q'\Vert q)=\infty$ if $q'$ is not supported on the support of $q$).

\paragraph{KL potential on query--wrong-label pairs.}
Let $P = \{(i,r) : i \in [n],\, r \in [K]\setminus\{y_i\}\}$ be the set of all $N = n(K-1)$ query--wrong-label pairs, and let $U_{\rm unif}$ denote the uniform distribution over $P$. Using the parameterization $\omega_{i,r}$ from Step~1 of Appendix~\ref{sec:core-certificate}, any hard core of mass $s$ induces a probability distribution $q_{i,r} = \omega_{i,r}/(ns)$ on $P$ satisfying the per-query cap $\sum_{r \ne y_i} q_{i,r} \le \frac{1}{ns}$. Conversely, any distribution $q$ on $P$ obeying this cap together with~\eqref{eq:linear-confusion}--\eqref{eq:linear-label-balance} defines a valid weighting $w_i = ns\sum_{r \ne y_i} q_{i,r} \in [0,1]$ of mass $s$ and an alternative key $Y' \ne Y$ with conditional probabilities $\Pr[Y'=r \mid X=x_i] = q_{i,r}/\sum_{a \ne y_i} q_{i,a}$ on positive-weight queries.

For any nonempty affordable group $G$, the set $\mathcal{K}_G$ of such feasible distributions $q$ is compact, convex, and nonempty (by Theorem~\ref{thm:multi-core} and scaling down the weights to mass $s$). For the empty group $G = \emptyset$, we define $\mathcal{K}_\emptyset$ by imposing only the per-query cap and the label-balance constraints~\eqref{eq:linear-label-balance}; observe that $\mathcal{K}_\emptyset$ is also nonempty because $\cM$ contains the zero-cost constant rules (Section~\ref{sec:setup}), and $\mathcal{K}_{\{h\}} \subseteq \mathcal{K}_\emptyset$ for any constant rule $h$. Thus, for every affordable $G$ (including $G = \emptyset$), the minimum KL divergence
\[
    D_G := \min_{q \in \mathcal{K}_G} \KL(q \Vert U_{\rm unif})
\]
is attained. Moreover, since the per-query cap implies $N q_{i,r} \le \frac{K-1}{s}$ for every $(i,r) \in P$, we have
\begin{equation}\label{eq:kl-range}
    0 \le D_G \le \log\frac{K-1}{s} = \frac{\kappa - 1}{2}.
\end{equation}

The next lemma shows that adding a linear constraint that shifts an expectation by $d$ increases this minimum KL divergence by at least $d^2/2$.

\begin{lemma}[KL potential increase]\label{lem:entropy}
Let $\mathcal K$ be a closed convex set of probability distributions on a finite set of $N$ elements, and let $q \in \mathcal K$ minimize $\Phi(p) = \KL(p \Vert U_{\rm unif}) = \sum_{j=1}^N p_j\log(Np_j)$ over $\mathcal K$ (with $0\log0=0$). Then for every $q'\in\mathcal K$ and every bounded vector $z\in[-1,1]^N$,
\[
    \Phi(q')-\Phi(q) \ge \frac12\bigl(\E_q[z]-\E_{q'}[z]\bigr)^2.
\]
\end{lemma}

\begin{proof}
By convexity, the segment $(1-t)q + tq'$ lies in $\mathcal K$ for all $t \in [0,1]$. If $q_j = 0 < q'_j$ for some $j$, then the right-hand derivative of $\Phi\bigl((1-t)q + tq'\bigr)$ at $t=0$ is $-\infty$, contradicting the optimality of $q$. Hence the support of $q'$ is contained in $I = \{j : q_j > 0\}$. First-order optimality of $q$ along this segment therefore gives
\[
    \left.\frac{d}{dt}\Phi\bigl((1-t)q + tq'\bigr)\right|_{t=0}
    = \sum_{j\in I}(q'_j - q_j)\log(Nq_j) \ge 0,
\]
where the $\sum_{j\in I}(q'_j - q_j)$ terms vanish because both $q$ and $q'$ sum to $1$. Rearranging $\Phi(q') - \Phi(q)$ and applying Pinsker's inequality gives us
\begin{align*}
    \Phi(q')-\Phi(q)
    &= \KL(q'\Vert q) + \sum_{j\in I}(q'_j - q_j)\log(Nq_j) \\
    &\ge \KL(q'\Vert q)
    \ge \frac12\lVert q'-q\rVert_1^2
    \ge \frac12\bigl(\E_q[z]-\E_{q'}[z]\bigr)^2.\qedhere
\end{align*}
\end{proof}

We now combine Lemma~\ref{lem:entropy} with the upper bound~\eqref{eq:kl-range} to prove Theorem~\ref{thm:multi-price}.

\begin{proof}[Proof of Theorem~\ref{thm:multi-price}]
Starting from $G = \emptyset$, we iteratively construct an affordable group $G \subseteq \cM$ while maintaining the invariant
\begin{equation}\label{eq:price-invariant}
    C(G) \le \frac{2B}{\kappa} D_G \le B - \frac{B}{\kappa},
\end{equation}
where the second inequality holds unconditionally by~\eqref{eq:kl-range}. For $G = \emptyset$, we have $C(\emptyset) = 0 \le \frac{2B}{\kappa} D_\emptyset$, so~\eqref{eq:price-invariant} holds initially. Note that~\eqref{eq:price-invariant} ensures at least $B/\kappa$ in remaining budget at every step.

At each step, let $q \in \mathcal{K}_G$ be the minimizer attaining $D_G$, and let $(w, Y')$ be the corresponding mass-$s$ weighting and alternative key. If every model $h \in \cM$ satisfies~\eqref{eq:multi-price} under $(w, Y')$, we terminate. Otherwise, pick some model $h \in \cM$ that violates~\eqref{eq:multi-price}, so that
\[
    d := \operatorname{TV}_w\bigl((h(X),Y),(h(X),Y')\bigr) > \sqrt{\frac{\kappa c_h}{B}}.
\]
Observe first that $h \notin G$, since every member of $G$ satisfies exact balance ($d=0$). Moreover, because $d \le 1$, we must have $c_h < B/\kappa$. Combining this with~\eqref{eq:price-invariant} gives $C(G \cup \{h\}) = C(G) + c_h < B$, so $G' = G \cup \{h\}$ is also affordable at budget $B$, and hence $\mathcal{K}_{G'}$ is nonempty.

Let $q' \in \mathcal{K}_{G'}$ be the minimizer attaining $D_{G'}$. By definition of total variation distance, there exists a subset $A \subseteq [K]\times[K]$ of answer--label pairs such that $|\Pr_w[(h(X),Y)\in A] - \Pr_w[(h(X),Y')\in A]| = d$. Defining $z \in [-1,1]^P$ by
\[
    z(i,r) = \1\{(h(x_i),y_i)\in A\} - \1\{(h(x_i),r)\in A\},
\]
we have $|\E_q[z]| = d$ on the current core $q \in \mathcal{K}_G$, whereas exact balance for $h$ on $q' \in \mathcal{K}_{G'} \subseteq \mathcal{K}_G$ forces $\E_{q'}[z] = 0$. Applying Lemma~\ref{lem:entropy} on $\mathcal K = \mathcal{K}_G$ therefore yields
\[
    D_{G'} - D_G \ge \frac{d^2}{2} > \frac{\kappa c_h}{2B}.
\]
Multiplying by $\frac{2B}{\kappa}$ and combining with~\eqref{eq:price-invariant} gives us
\[
    C(G') = C(G) + c_h < \frac{2B}{\kappa}D_G + \frac{2B}{\kappa}(D_{G'} - D_G) = \frac{2B}{\kappa}D_{G'},
\]
preserving the invariant~\eqref{eq:price-invariant} for $G'$.

Since $\cM$ is finite and each iteration adds a new model to $G$, this process must terminate at an affordable group $G$ whose minimizing distribution $q \in \mathcal{K}_G$ satisfies~\eqref{eq:multi-price} for every $h \in \cM$. Its induced weighting $w$ has mass $s$, and by~\eqref{eq:linear-label-balance} its alternative key $Y'$ preserves all label frequencies under $w$, completing the proof.
\end{proof}

\section{Experimental Details}\label{app:exp-details}

In this appendix, we explain how we compute each quantity in
Section~\ref{sec:empirical}. We ran every computation locally on a single
Apple M5 Pro with 24~GB of memory. The data, rules and code that we use in our experiments are in our code repository, \url{https://github.com/sophia-pi/aiemh-empirical}.

\subsection{Benchmark and model responses}\label{app:exp-data}

Our analysis needs the answer of every model to every question. We take
these answers from the MMLU leaderboard of HELM release
v1.13.0~\cite{liang2023helm}, which includes the individual response of
every evaluated model to every question, not only the scores. The
responses were generated as follows. Each prompt begins with five example
questions from the same subject, with their correct answers, followed by
the test question. The MMLU dataset contains these five examples for each
subject in a separate development split, so they are never test
questions.
Each response was generated at temperature zero, with at most one output
token.

We use the test split of MMLU, which has 14{,}042 questions. In four of
them, two identical answer options are both marked correct, so the
question has no single correct answer. We drop these four, which leaves
$n=14{,}038$ queries. We keep duplicate questions, since the leaderboard
also contains them.

To score a response, we first trim the whitespace around it. We count the
response as an answer only if it is then exactly one of the letters A, B,
C or D. We treat every other response as a fifth output, which we call
no-parse and always count as an error. To group the questions, we use the
57 subjects and the four supercategories (STEM, humanities, social
sciences and other) defined in the MMLU dataset.

\subsection{Markets}\label{app:exp-markets}

A market is the set of models that a buyer could purchase on a given date,
together with their prices on that date. We build five markets, one on the
first day of each quarter from January 2024 to January 2025. Our candidate
models are the 79 models on the MMLU leaderboard of HELM. None of them is a
reasoning model, that is, a model that writes out a chain of thought before
it answers. For each market date, we decide which of these models a buyer
could purchase on that date. We call these the commercial models of the market. We also add the four constant rules to every market, at price zero (Section~\ref{sec:exp-setup}). The rest of this subsection concerns the commercial models.

We use two terms throughout. A \emph{seller} is a company that sells access
to a model and charges a price for each token or character that the model
reads or writes. An \emph{offer} is one seller selling one model. Each offer
has a first day on which a customer can buy access to the model from that
seller, a last day on which a new customer can still buy access, and a
history of list prices together with the day on which each price took
effect. A model can have several offers, one from each of its sellers. We
include a model in a market if at least one offer that we consider is
available on the market date. In the rest of this subsection, we explain
which offers we consider and how we find their first and last days.
Appendix~\ref{app:exp-prices} explains how we turn the prices of these
offers into one price for each model. 

\paragraph{Sellers.}
The same model is often sold by several companies at different prices: the
developer of the model may sell access through its own API, and other
companies may host and sell the same model. We therefore need to decide
which sellers to consider. We consider two. The first is the developer of
the model, through its own API. For Google models, this includes both
Vertex AI (the model service of Google Cloud) and the Gemini API. The
second is the service that the HELM authors called to collect the responses
of the model. For most closed models, this service is the developer itself,
and for Google models it is Vertex AI. For 31 models, nearly all of them
open-weight models, it is Together AI, a company that hosts open-weight
models and sells access to them. We do not consider other hosts.
Another host might run a compressed copy of a model, and that copy could
answer differently from the copy that produced the responses we analyze.
We also consider only sellers that list public prices in dollars and that
sell to buyers outside China.

If neither of these two sellers sells a model on a market date, we use the
offer from Together AI instead, if there is one on that date. If Together
AI does not sell the model either, we leave the model out of that market.
In practice, we never need this fallback. Every model that we price through
Together AI is a model for which the HELM authors called Together AI to
collect the responses, so Together AI is already one of the two sellers we
consider.

For five models, the HELM authors did not call any seller. Instead, they
ran these models on their own computers. The five models are Phi-3 Small,
Phi-3 Medium, the base versions of Gemma~2 9B and 27B, and OLMo~1.7 7B.
We therefore include each of these models in a market only if its developer, or Together AI as the
fallback, sells it on the market date. Microsoft sold Phi-3 Medium from
1 June 2024 and Phi-3 Small from 25 July 2024 through its Azure AI service,
so these two models enter the markets from those dates. No seller ever sold
the other three.

We also leave out sales without a public price per token or per character.
Writer sold its two Palmyra models only to business customers who signed a
contract with Writer, at prices that Writer did not publish. Snowflake sold
access to its Arctic model in Snowflake credits, and the dollar value of a
credit depends on the contract between Snowflake and the customer, so we do
not count that offer either.

Together, these rules lead us to leave five models on the leaderboard out
of every market: the two Writer models, which have no public price, and the
base versions of Gemma~2 9B and 27B and OLMo~1.7 7B, which no seller ever
sold. Together AI sold the instruction-tuned versions of Gemma~2, but we do
not use those offers to price the base models, because they are different
models that give different responses.

\paragraph{First day of an offer.}
We take the first day of an offer to be the first day on which a customer
could use the model through that seller and pay a public price for each use. A paid preview counts, but an
announcement or a release of the weights alone does not. To find this
date, we first look for a dated announcement, changelog or release note
from the seller that shows paid availability. For Together AI, we also use
its dated model records and announcements by its staff. When these sources
do not give the first date of paid availability, we use the first dated
archived pricing page that lists the model, or another dated record. Free previews are an exception: we include
a model from the first day of its free preview, at its first paid price. We do
not count sellers that offer a model only through a free tier or a trial.

\paragraph{Last day of an offer.}
We take the last day of an offer to be the last day on which a new customer
could buy access to the model from that seller, before the model is retired, removed or closed to new
customers, whichever comes first. We do not treat a deprecation notice as
the end of an offer while new customers can still buy access. We keep a
model in the market as long as at least one offer that we consider is
active. We take
these dates from the official deprecation and retirement notices of the
sellers. When we know that an offer was withdrawn but not when, we use the
last dated record showing that it was still available. If we find no
evidence of withdrawal before a market date, we treat the offer as active
on that date. The October 2024 market has fewer models than the July 2024
market because Together AI removed 15 models on 22 August 2024, and none
of the 15 had another offer that we consider.

\subsection{Prices and budget levels}\label{app:exp-prices}

\paragraph{Prices.}
In our experiments, we compare models at a fixed price per query, so we
need one price for each model in each market. A model can have several
offers available on a market date. For each of these offers, we compute the
average cost of one query over the whole benchmark, as described under
``Cost per query'' below. We then use the offer with the lowest cost. If two
offers have the same cost, we use the offer from the service that the HELM
authors called.

We take historical rates first from the official pricing pages of the
sellers and their archived copies on the Wayback Machine, then from
announcements by the sellers, and finally from other dated records, such as
the price history kept by LiteLLM (an open-source library that tracks model
prices) or archived copies of the Together AI price list. If we do not know
when a price changed, we usually use the first dated record that shows the
new rate. When we cannot find a launch price, we use the earliest rate we
can find. When we cannot confirm a possible change in price, we keep the
previous documented rate.

We use public list rates, including paid introductory rates. We apply no
discounts for batch processing, prompt caching, volume or free tiers. When
a rate depends on the length of the prompt, we use the rate for short
prompts, because every prompt is below the threshold. We convert prices in
euros to dollars using the exchange rate of the European Central Bank on
the last business day before the market date. We convert other billing
units to dollars only when a fixed public conversion exists. We price free
previews at the first paid rate, as described above.

\paragraph{Cost per query.}
Most sellers charge two rates, both in dollars per million tokens: an
\emph{input rate} for the tokens in the prompt, and an \emph{output rate}
for the tokens that the model writes. To turn these rates into a cost per
query, we need the number of tokens in each prompt. When the HELM authors
collected the responses, they counted the tokens in every prompt with a
tokenizer for that model, and they published the count with each response.
For each model, we average these counts over the 14{,}038 questions. We
multiply the average by the input rate, and we add the output rate times
one token, since each response is at most one token long. For example,
GPT-4 (0613) cost \$30 per million input tokens and \$60 per million output
tokens, and its prompts average 695.58 tokens. One query therefore costs
$695.58\times30/10^6+60/10^6\approx\$0.0209$, or \$20.93 per 1{,}000
queries.

When the developer of a model does not publish its tokenizer, the HELM
authors counted tokens with the tokenizer of a related model, and we use
those counts. For example, they used an older Claude tokenizer for every
Claude model and the tokenizer of GPT-2 for the Amazon Nova models. 
We do not add the
few tokens that some sellers insert into each call to mark who is speaking
in a chat. These would add a handful of tokens to prompts of about 700.

The HELM release is missing the per-question token counts for one model on
one subject: AI21 Jamba 1.5 Mini on the subject ``miscellaneous''. For these
questions, we use the counts of Jamba 1.5 Large instead. The two models have
the same count on every one of the 13{,}259 questions in the other
subjects. The average count that the HELM authors published for
Jamba 1.5 Mini on ``miscellaneous'' also equals the average of the counts of
Jamba 1.5 Large there.

Vertex AI charged per character rather than per token for PaLM~2 and
Gemini~1.0 and 1.5. For these offers, we count the characters in each
prompt, excluding whitespace as Vertex AI did when billing, and we add one
output character. This gives a cost per query in dollars, as for offers
charged per token, so we can compare the two kinds of offers directly. For
each model, we pick the offer with the lowest cost over the whole
benchmark, and we use that offer for every subject and supercategory, even
when another offer would be cheaper on some of them. This happens only for
Gemini models, which both Vertex AI and the Gemini API sold.

\paragraph{Budget levels.}
Each frontier, and so each arbitrage gap, is defined at every budget, but we
can compute it at only finitely many budgets. This is not a problem,
because each frontier changes its value at only a few budgets and stays the
same between them. If we compute every frontier at every budget where some
frontier changes, we therefore know every frontier and every gap exactly at
all budgets in between as well. For each market $t$, we call this finite set
of budgets $\mathcal B^t$. Below, we explain which budgets $\mathcal B^t$
must contain for each class.

For the single-model frontier and for the routers, it suffices to use the
prices of the models in $\cM^t$. Both frontiers depend on the budget only
through the set of affordable models. The single-model frontier is the
lowest error of an affordable model, and a router frontier is built from
the lowest error of an affordable model on the queries with each signal
value. The set of affordable models changes only when the budget reaches
the price of some model. So between two consecutive model prices, both
frontiers stay constant, and their values at the model prices give their
values at every budget.

For the unanimous-correction frontier, the model prices are not enough,
because a group can cost any sum of model prices. The unanimous-correction
frontier at budget $B$ is the lowest error of any group that costs at most
$B$. It therefore changes only at the price of a group that has fewer
errors than every cheaper group. We find all such groups, and their prices,
with the search described below, and we add their prices to $\mathcal B^t$.
The arbitrage gap of a class is the difference between two frontiers, so it
can change only where one of them changes. Between two consecutive budgets
in $\mathcal B^t$, no frontier changes, so no gap changes either.

We keep only the budgets between the prices of the cheapest and the most
expensive commercial model in $\cM^t$. This gives 27, 68, 82, 71 and 61 budgets in the
five markets, in order of date. We do not consider budgets below the price of the cheapest commercial model, where only the constant rules are affordable. We do not consider budgets above the price
of the most expensive model. Above that price, the single-model frontier no
longer changes, while unanimous correction can keep improving by adding
models.

\paragraph{Search for unanimous correction.}
To find the unanimous-correction frontier, we need the lowest error of any
group at every budget. Checking every group is not possible. A group
consists of a default model $d$ and a panel $S$ of at least two other models,
so a market with $m$ models has $m(2^{m-1}-m)$ groups, which is more than
$9\times10^{17}$ for the 55 models of the January 2025 market (51 commercial models and the four constant rules). We therefore
use a branch-and-bound search. The search builds each panel $S$ one model at
a time, and it stops extending a panel as soon as it can prove that no
extension gives a group with fewer errors than a cheaper group it has
already found.

On each query, a group gives the answer of $d$, unless every member of $S$
gives the same answer, in which case the group gives that answer. The price
of a group is the sum of the prices of its members. A constant rule in $S$ restricts the correction to one answer option: for example, with the rule that always answers B in $S$, the group overrides $d$ only on queries where every other member of $S$ answers B. We do not include a rule that always gives no parse, since it is never correct. Let $A(S)$ be the set of
queries on which every member of $S$ gives the correct answer. On these
queries the group is correct, whatever $d$ answers. Outside $A(S)$, the
group can be correct only when $d$ is correct. Adding a model to $S$ can
only shrink $A(S)$.

The search keeps a list of the best groups found so far. The list is sorted
by price, and each group on it has fewer errors than every cheaper group on
it. Among listed groups costing at most $c$, the smallest number of errors is the \emph{best known error} at $c$. The best known error
can only fall as $c$ rises. At the end of the search, the list is the
unanimous-correction frontier. The search runs as follows.
\begin{enumerate}
 \item We sort the models by their number of errors on the benchmark, from
 fewest to most.
 \item We start the list with every single model and every group with
 exactly two models in $S$.
 \item We visit panels $S$ starting from the empty panel. We extend a panel only
 by models that come after all of its members in the sorted order, so that
 we visit each panel once. We visit all the extensions of a panel before we
 move on to the next panel of the same size.
 \item At each panel $S$ with at least two models, we count the errors of the
 group with panel $S$ and default $d$, for every model $d$ not in $S$. We add
 a group to the list if it has fewer errors than the best known error at
 its price.
 \item Before we extend $S$, we decide which models are worth adding. We
 call the models that could still be added to $S$ the \emph{candidates}.
 For each candidate $k$ and each possible default $d$, we compute a lower
 bound on the number of errors of every group with default $d$ and a panel
 that contains both $S$ and $k$. Such a group errs on at least the
 following queries:
 \begin{enumerate}
  \item[(a)] the queries outside $A(S)$ on which $d$ errs, since $A(S)$ can
  only shrink and the group can be correct outside it only when $d$ is;
  \item[(b)] the queries in $A(S)$ on which both $d$ and $k$ err, since
  these queries leave $A(S)$ once $k$ is added;
  \item[(c)] the queries on which $d$ is correct but every member of $S$,
  and every candidate that the larger panel could contain, gives the same
  wrong answer, since there the larger panel still agrees on that wrong
  answer and the group gives it instead of the answer of $d$.
 \end{enumerate}
 We make this bound tighter as follows. For the default $d$, we sort the
 candidates by term (b), from smallest to largest, and write $b_i$ for term
 (b) of the candidate in position $i$. Consider a larger panel that contains
 $k$, and let $i$ be the last position among the candidates it adds. Then
 $i$ is at least the position of $k$. The panel contains the candidate in
 position $i$, so it errs on at least $b_i$ queries of type (b). Every
 candidate in the panel is among the first $i$ candidates, so in term (c) we
 need agreement only from the first $i$ candidates. Write $c_i$ for term
 (c) computed this way. The group then errs on at least
 $a+\min_i(b_i+c_i)$ queries, where $a$ is term (a) and the minimum runs
 over the positions $i$ at or after the position of $k$.
 \item Such a group also costs at least the combined price of $S$, $d$
 and $k$. If, for every default $d$, the lower bound is at least the best
 known error at this price, we drop $k$ from the candidates of $S$. Since
 the best known error can only fall as the price rises, no group with a panel
 that contains both $S$ and $k$ can then improve the list.
 \item Dropping candidates can only increase term (c), because fewer
 candidates must agree. We therefore repeat steps 5 and 6 until no more
 candidates are dropped.
 \item We extend $S$ by each remaining candidate in turn, and return to
 step 4 for each extended panel.
\end{enumerate}
A dropped candidate can never lead to a group that improves the list, so
the search returns the exact frontier. We also check this directly: on
small sets of models drawn from every market, the search finds the same
frontier as checking every group. Finally, we recount the errors of every
group on the final list directly from the responses, query by query.

\subsection{Arbitrage gaps}\label{app:exp-gaps}

\paragraph{Unanimous correction.}
We compute the exact frontier $R_{\mathcal F}(B)$ for
$\mathcal F=\mathcal F_{\rm UC}$, over groups of every size, with the
search in Appendix~\ref{app:exp-prices}. On a fixed set of three models,
unanimous correction is the same as the weighted plurality vote with
weights $(3,2,2)$ (Proposition~\ref{prop:unanimous-plurality}). To speed up the search, we store the answers of the models in a form
that a computer can combine quickly. For each model and each of the five
outputs (A, B, C, D and no-parse), we store a list of $n$ bits, one for each
query. A bit is 1 if the model gave that output on that query and 0
otherwise, so each model has five such lists. To find the queries on
which every model in a set gives the answer A, we combine the A lists of
those models with a bitwise AND: a bit of the result is 1 exactly when
every model in the set answered A on that query. We do the same for the
other four outputs. Combining the five results with a bitwise OR gives the
queries on which all models in the set give the same answer, and counting
the 1 bits gives the number of such queries. A computer applies each of
these operations to 64 queries at once, which makes counting the errors of
a group fast.

\paragraph{Routing.}
To route queries, we need a signal about each query. We use either the
supercategory of the query (4 values) or its subject (57 values). Both are
part of the benchmark, so determining the signal costs nothing ($d=0$). At budget $B$,
we compute the router frontier as
\[
 R_{\mathcal F_{\text{router}}}(B)=\sum_v\Pr[V=v]\,\min_{h\in\cM_B}\err(h\mid v),
\]
the weighted sum, over the signal values, of the lowest error of an affordable model on the queries with that value. Note that, because $\cM_B=\{h\in\cM:c_h\le B\}$, this definition of the router frontier restricts routers to choosing models which are individually affordable at $B$ on average \textit{across the entire benchmark}. Such a router would therefore be unable to, for instance, choose a model with (average) cost greater than $B$ for one subject while routing to cheaper models for other subjects. 
A router may assign a different
model to each signal value. On the queries with value $v$, the lowest error
that any affordable router can achieve is the lowest error of an
affordable model on those queries. So no affordable router has a lower
error than this weighted sum, which is therefore the router frontier.
Computing it takes one minimum for each signal value.

\subsection{Error concentration}\label{app:exp-concentration}

For the group $G$ of the eight most accurate models in each market (Figures~\ref{fig:exp-concentration} and~\ref{fig:app-top8-union}), we count the error spread $\Pr(E_\cup)$ directly and compare it against two baselines: the bound of Theorem~\ref{thm:voting-emh} evaluated at budget $B = C(G)$, and the independent-errors spread of Proposition~\ref{prop:independent-spread} below.

Substituting $p_h = R(B) + \delta_h(B)$ and $\Delta_{\rm UC}(B) = R(B) - R_{\mathcal{F}_{\rm UC}}(B)$ into Theorem~\ref{thm:voting-emh} gives
\[
    \sum_{h\in G} p_h - (k-2) R_{\mathcal{F}_{\rm UC}}(B) - \Pr(E_\cap)
\]
with $k = 8$. To compute $R_{\mathcal{F}_{\rm UC}}(B)$, we extend the branch-and-bound search of Appendix~\ref{app:exp-prices} up to $B = C(G)$, beyond the usual cap.

\begin{proposition}[Independent errors]\label{prop:independent-spread}
If the error events $\{E_h\}_{h\in G}$ are mutually independent when the query is drawn uniformly from the benchmark, then
\[
    \Pr\Bigl(\bigcup_{h\in G}E_h\Bigr) = 1 - \prod_{h\in G}(1 - p_h).
\]
\end{proposition}

\begin{proof}
The complement of $\bigcup_{h\in G}E_h$ is the event that every model in $G$ answers correctly, which by mutual independence has probability $\prod_{h\in G}(1 - p_h)$.
\end{proof}

\subsection{Hard cores}\label{app:exp-cores}

\paragraph{Groups.}
Figure~\ref{fig:exp-hardcore} reports the largest hard core for two model groups in the January 2025 market, and Figures~\ref{fig:app-top8-cores} and~\ref{fig:app-thm-cores} report the analogous plots for the four earlier markets. The left panel uses the eight most accurate models in the market (matching Figure~\ref{fig:exp-concentration}). The right panel uses a three-model group constructed by ranking providers by their most accurate model in the market and selecting the best model from each of the top three providers (breaking ties in favor of the cheaper model).

\paragraph{Computing the largest hard core.}
For each group $G$, we compute the maximum hard-core mass $\beta(G)$ by solving the linear program in Step~1 of Appendix~\ref{sec:core-certificate} subject to~\eqref{eq:linear-confusion}. We treat \emph{no-parse} as a fifth label ($K=5$). Because no query has $y_i = 5$,~\eqref{eq:linear-confusion} automatically prevents the alternative key $Y'$ from assigning \emph{no-parse}. We solve the LP using HiGHS~\cite{huangfu2018highs} via SciPy (v1.18.1) with default primal and dual feasibility tolerances ($10^{-7}$), and independently verify every constraint on the returned solution up to tolerance $10^{-6}$ per query weight and $10^{-6}n$ per balance sum. Because any hard core for $G$ is also a hard core for each individual member $h \in G$, we also solve the same LP for the single most accurate model $h^\star \in G$ on its own; its core mass $\beta(\{h^\star\})$ (gray dotted line) upper-bounds $\beta(G)$.

\paragraph{Best generalized weighted vote on three models.}
In the right panel of Figure~\ref{fig:exp-hardcore} (and Figure~\ref{fig:app-thm-cores}), we also plot the answers of the optimal generalized weighted vote on the three-model group $G$ alongside the group-level lower bound $\frac54\alpha(G)$ from Remark~\ref{rem:gw-group}, where $\alpha(G)$ is the minimum $0\text{--}1$ error of a generalized weighted vote on $G$. We plot Remark~\ref{rem:gw-group} rather than Theorem~\ref{thm:multi-core} because computing the marketwide gap $\Delta_{\rm GW}(B)$ would require optimizing over exponentially many affordable groups.

To compute $\alpha(G)$ for $|G|=3$, we formulate a mixed-integer linear program (MILP) over weights $\lambda_h(o,a)$ and explicit label offsets $b_a$ for $a \in [4]$ (note that for nonempty $G$, adding offsets $b_a$ leaves the class $\mathcal{F}_{\rm GW}$ unchanged, as $b_a$ can be absorbed into $\lambda_h(o,a)$ for any single $h\in G$; we omit $a=5$ since outputting \emph{no-parse} is always an error). Because the three models take $5^3 = 125$ possible output profiles, the objective depends only on the $125 \times 4$ contingency table counting how often each output profile co-occurs with each true answer in $[4]$. For each output profile and candidate answer $a \in [4]$, we introduce a binary indicator variable specifying whether the vote predicts $a$ (enforcing that exactly one answer is chosen per profile). To ensure the selected answer strictly maximizes the total score (conservatively counting ties as errors), we restrict all weights and offsets to $[-100, 100]$ (bounding any score difference by $800$) and use a big-$M$ relaxation with $M = 801$ to require the chosen label's score to exceed every other label's score by at least $1$. Since positive rescaling of $(\lambda, b)$ leaves predictions unchanged, bounding the parameters only excludes votes requiring extreme dynamic range; we verify on every plotted group that varying the box bound to $10$, $10^3$, or $10^4$ yields the exact same optimum. We solve each MILP to zero optimality gap in HiGHS (all instances finish within ten minutes) and independently verify the resulting vote's error query-by-query.

\subsection{Specialization}\label{app:exp-spec}

To compare specialists with the best model overall, we set the budget equal to
the price of the most expensive model in the market. Then every
model is affordable, and the best model overall is the most accurate model
in the market. For each value $v$ of the signal, we define the advantage
$\eta_v$ as the error of the best model overall on the queries with value
$v$, minus the lowest error of any model in the market on those queries.
The bound of Proposition~\ref{prop:specialists} is then the gap of the
router at this budget divided by $\Pr[V=v]$, since $d=0$ and
$R(B-d)=R(B)$. In Figure~\ref{fig:exp-specialization}(b), we name the
four subjects with the largest advantages.

\section{Additional Empirical Illustrations}\label{app:earlier-markets}

We provide additional empirical illustrations, building on the methodology in Section \ref{sec:empirical}.
While  Section~\ref{sec:empirical} primarily focused on the January 2025 market, we also conduct the analogous analysis on the four earlier markets: January,
April, July and October 2024. Appendix~\ref{app:earlier-gaps} covers the arbitrage gaps of
Section~\ref{sec:exp-gaps}, and Appendix~\ref{app:earlier-structure} covers
the consequences of AIEMH of Section~\ref{sec:exp-structure}.

\subsection{Arbitrage gaps}\label{app:earlier-gaps}

\begin{figure}[tbp]
  \centering
  \begin{subfigure}[t]{0.49\linewidth}
    \centering
    \includegraphics[width=\linewidth]{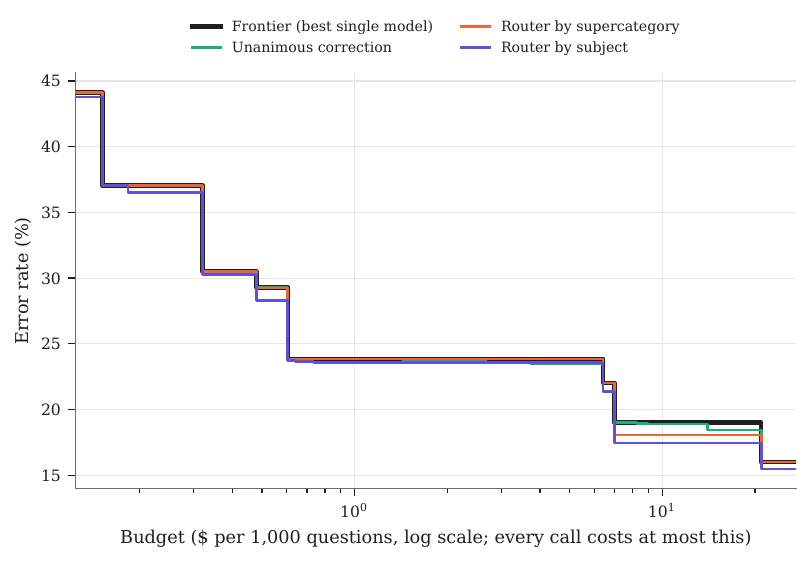}
    \caption{January 2024 (15 commercial models).}
  \end{subfigure}\hfill
  \begin{subfigure}[t]{0.49\linewidth}
    \centering
    \includegraphics[width=\linewidth]{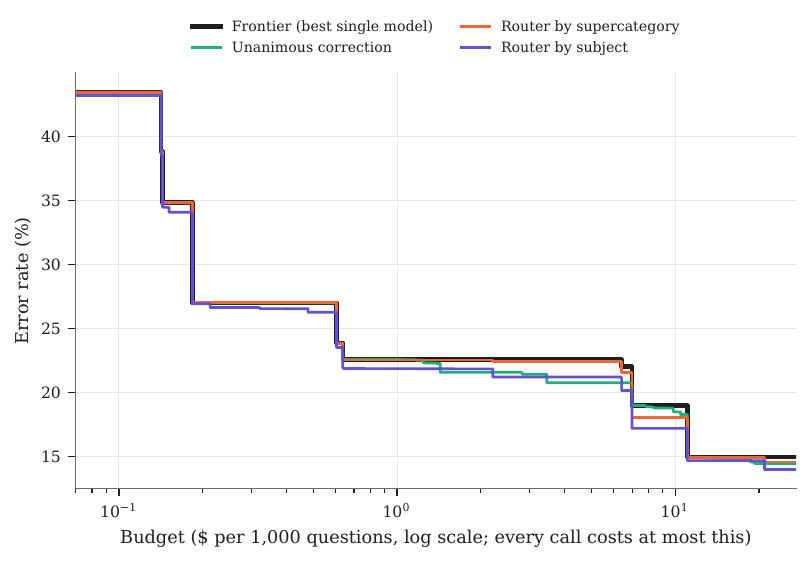}
    \caption{April 2024 (29 commercial models).}
  \end{subfigure}

  \vspace{0.8em}

  \begin{subfigure}[t]{0.49\linewidth}
    \centering
    \includegraphics[width=\linewidth]{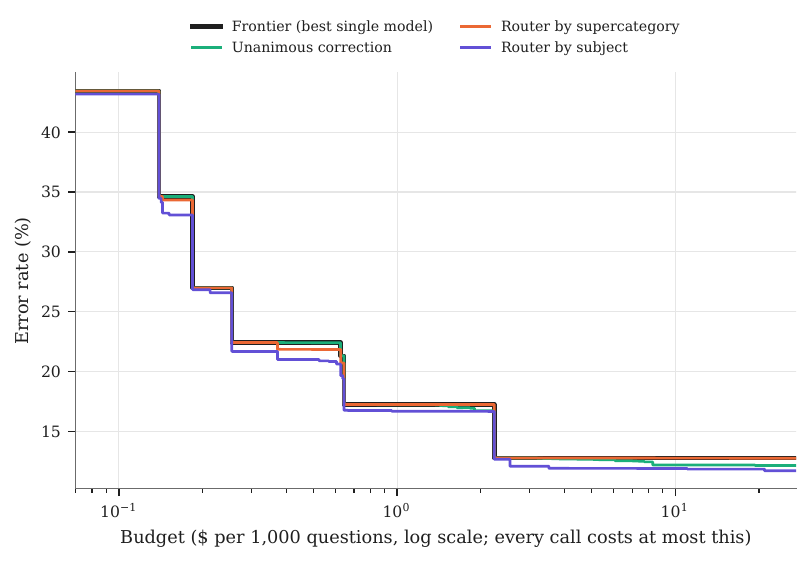}
    \caption{July 2024 (46 commercial models).}
  \end{subfigure}\hfill
  \begin{subfigure}[t]{0.49\linewidth}
    \centering
    \includegraphics[width=\linewidth]{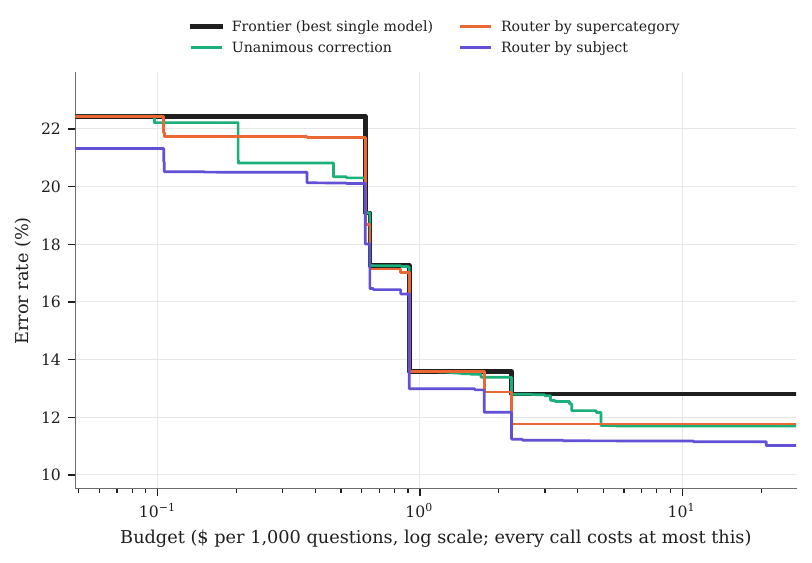}
    \caption{October 2024 (43 commercial models).}
  \end{subfigure}
  \caption{Variant of the left panel of Figure~\ref{fig:exp-gaps} for the four earlier market dates. Error rate at each budget of the best single model and of the best ensemble in each class. Budgets are in dollars per 1{,}000 queries (using benchmark-average query costs, log scale).}
  \label{fig:app-gap-lines}
\end{figure}

Figure~\ref{fig:app-gap-lines} shows an analogous version of the left panel
of Figure~\ref{fig:exp-gaps} for each earlier market.\footnote{The right panel of
Figure~\ref{fig:exp-gaps} already covers all five markets.} Apart from January 2024, we find that at high budgets, the router by subject tends to achieve the largest arbitrage gap, followed by unanimous correction, followed by the router by supercategory. However, there appears to be greater variation across budgets.

\clearpage
\subsection{Consequences of AIEMH}\label{app:earlier-structure}
We repeat the analysis of Section \ref{sec:exp-structure} for the other markets.

\begin{figure}[tbp]
  \centering
  \begin{subfigure}[t]{0.49\linewidth}
    \centering
    \includegraphics[width=\linewidth]{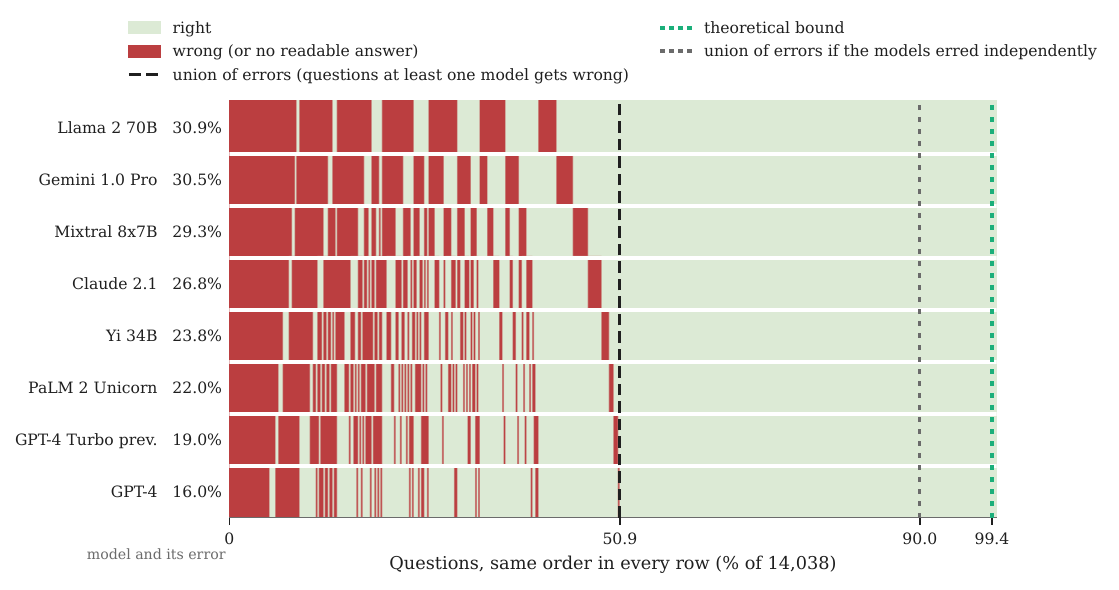}
    \caption{January 2024 (15 commercial models).}
  \end{subfigure}\hfill
  \begin{subfigure}[t]{0.49\linewidth}
    \centering
    \includegraphics[width=\linewidth]{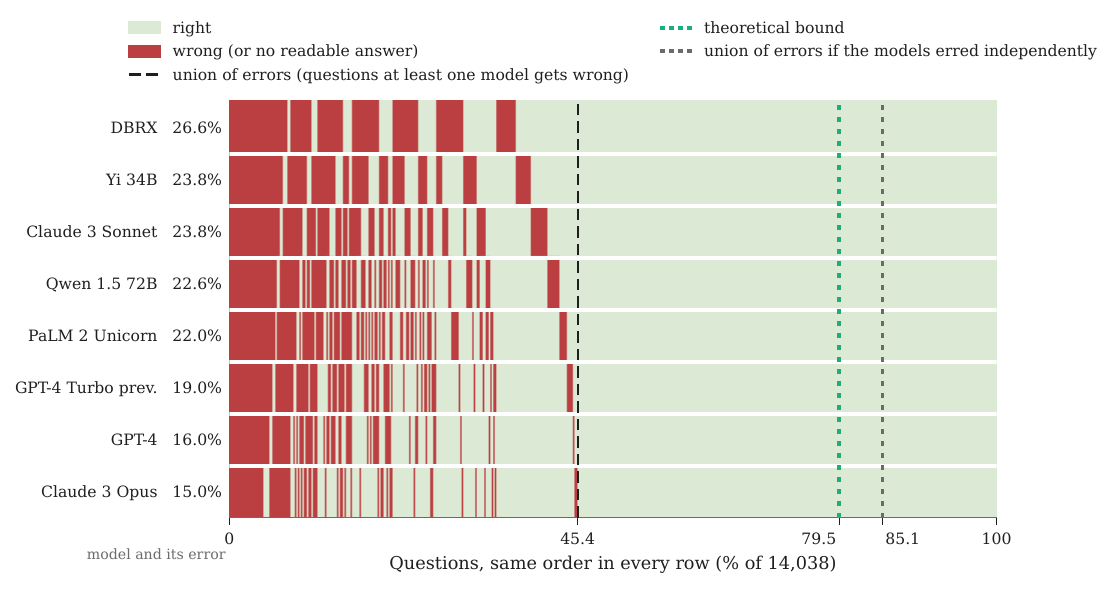}
    \caption{April 2024 (29 commercial models).}
  \end{subfigure}

  \vspace{0.8em}

  \begin{subfigure}[t]{0.49\linewidth}
    \centering
    \includegraphics[width=\linewidth]{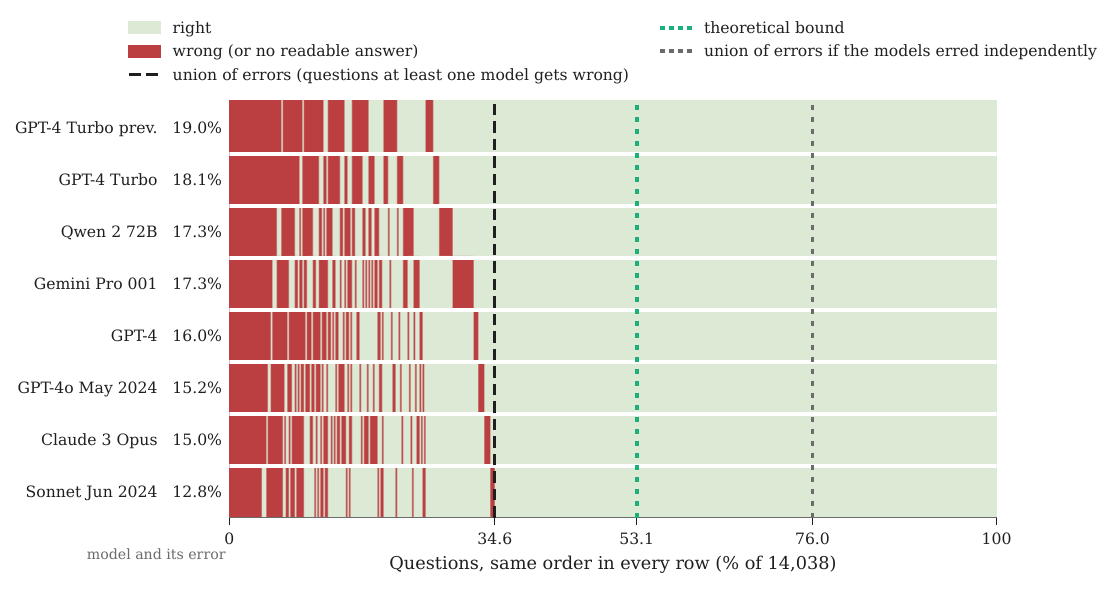}
    \caption{July 2024 (46 commercial models).}
  \end{subfigure}\hfill
  \begin{subfigure}[t]{0.49\linewidth}
    \centering
    \includegraphics[width=\linewidth]{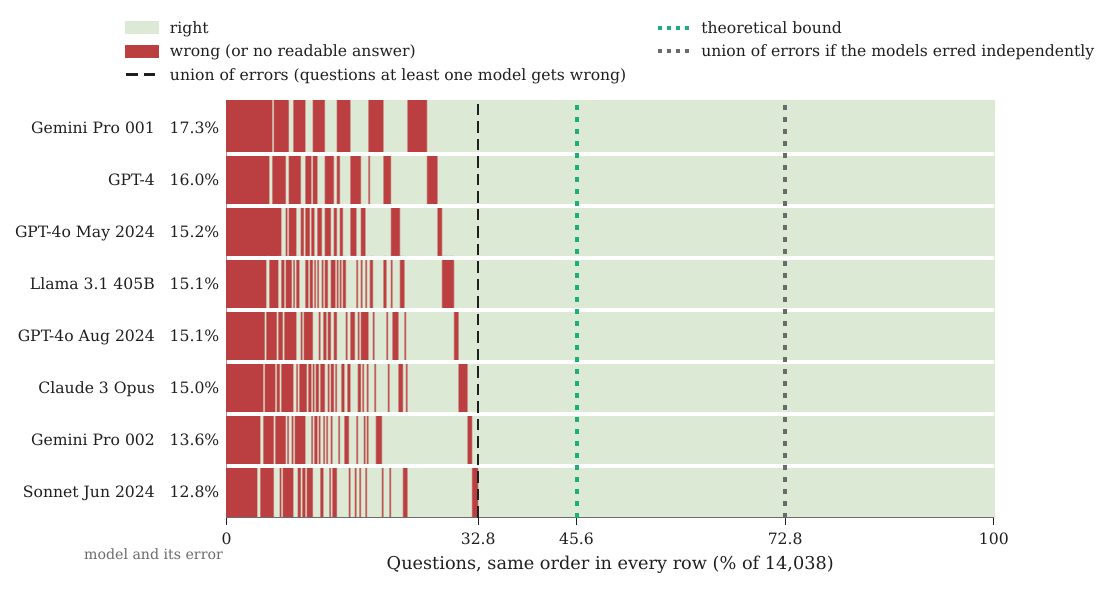}
    \caption{October 2024 (43 commercial models).}
  \end{subfigure}
  \caption{Variant of Figure~\ref{fig:exp-concentration} for the four earlier market dates. Errors of the eight most accurate models in each market. The queries on which at least one of the eight errs come first, up to the dashed line. The green dotted line marks the theoretical bound of Theorem~\ref{thm:voting-emh} at the combined price of the eight models, and the gray dotted line the error spread under independent errors (Proposition~\ref{prop:independent-spread}).}
  \label{fig:app-top8-union}
\end{figure}

\paragraph{Error concentration.} Figure~\ref{fig:app-top8-union} shows an analogous version of
Figure~\ref{fig:exp-concentration}.  We again find that the errors of near-frontier models are far more concentrated than they would be if the models erred independently. The error concentration is again noticeably stronger than what Theorem \ref{thm:voting-emh} would imply. 

\begin{figure}[tbp]
  \centering
  \begin{subfigure}[t]{0.49\linewidth}
    \centering
    \includegraphics[width=\linewidth]{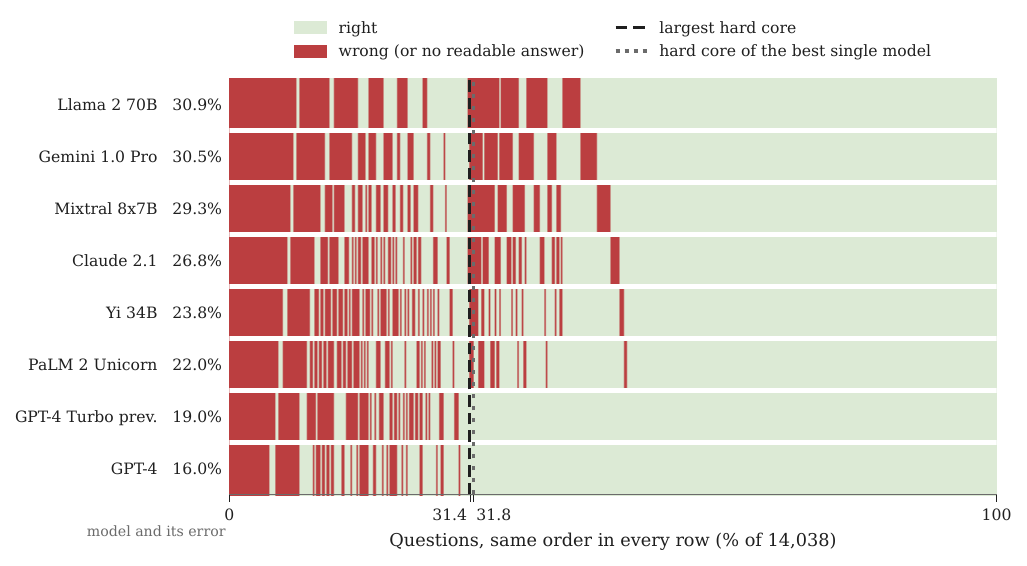}
    \caption{January 2024 (15 commercial models).}
  \end{subfigure}\hfill
  \begin{subfigure}[t]{0.49\linewidth}
    \centering
    \includegraphics[width=\linewidth]{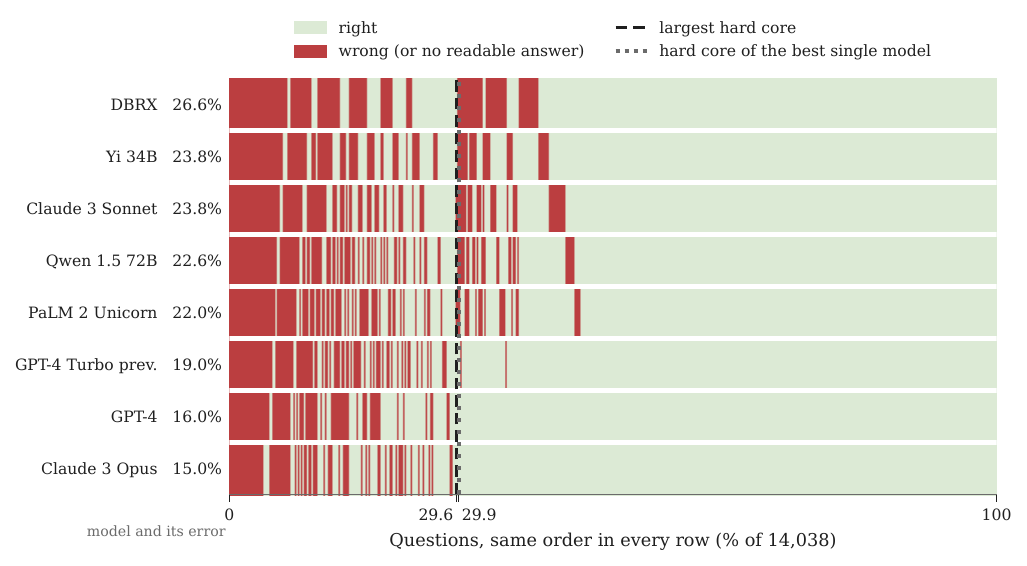}
    \caption{April 2024 (29 commercial models).}
  \end{subfigure}

  \vspace{0.8em}

  \begin{subfigure}[t]{0.49\linewidth}
    \centering
    \includegraphics[width=\linewidth]{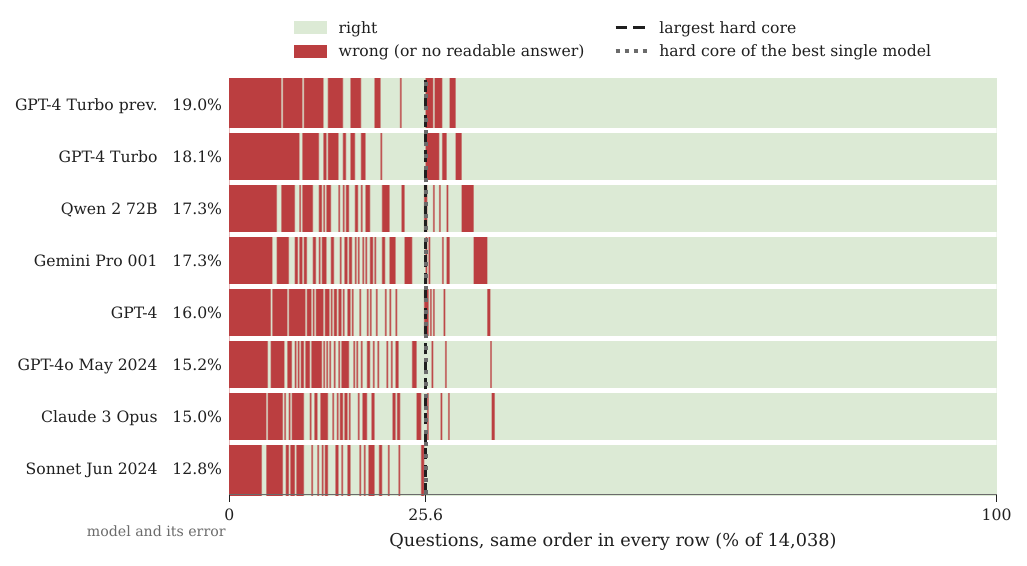}
    \caption{July 2024 (46 commercial models).}
  \end{subfigure}\hfill
  \begin{subfigure}[t]{0.49\linewidth}
    \centering
    \includegraphics[width=\linewidth]{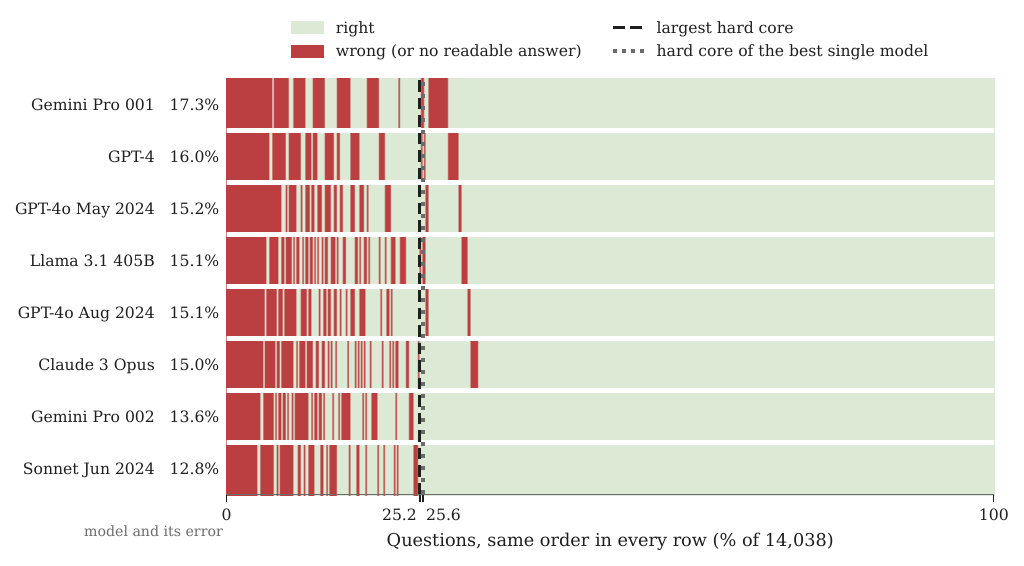}
    \caption{October 2024 (43 commercial models).}
  \end{subfigure}
  \caption{Variant of the left panel of Figure~\ref{fig:exp-hardcore} for the four earlier market dates. Largest hard core of the eight most accurate models in each market (the models of Figure~\ref{fig:app-top8-union}). The dashed line marks the mass of the hard core, and the gray dotted line the hard core of the best single model.}
  \label{fig:app-top8-cores}
\end{figure}

\begin{figure}[tbp]
  \centering
  \begin{subfigure}[t]{0.49\linewidth}
    \centering
    \includegraphics[width=\linewidth]{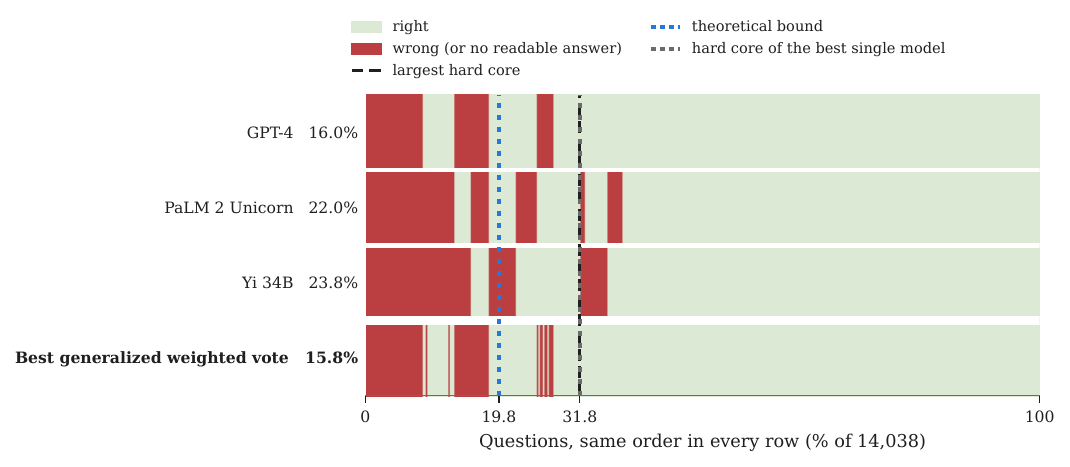}
    \caption{January 2024: GPT-4 (0613), PaLM~2 Unicorn and Yi 34B, at \$27.95.}
  \end{subfigure}\hfill
  \begin{subfigure}[t]{0.49\linewidth}
    \centering
    \includegraphics[width=\linewidth]{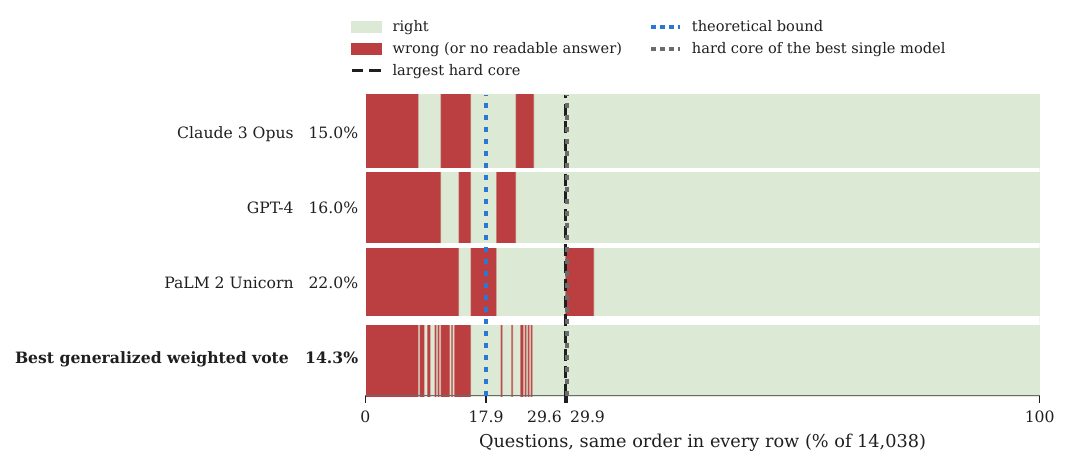}
    \caption{April 2024: Claude 3 Opus, GPT-4 (0613) and PaLM~2 Unicorn, at \$38.38.}
  \end{subfigure}

  \vspace{0.8em}

  \begin{subfigure}[t]{0.49\linewidth}
    \centering
    \includegraphics[width=\linewidth]{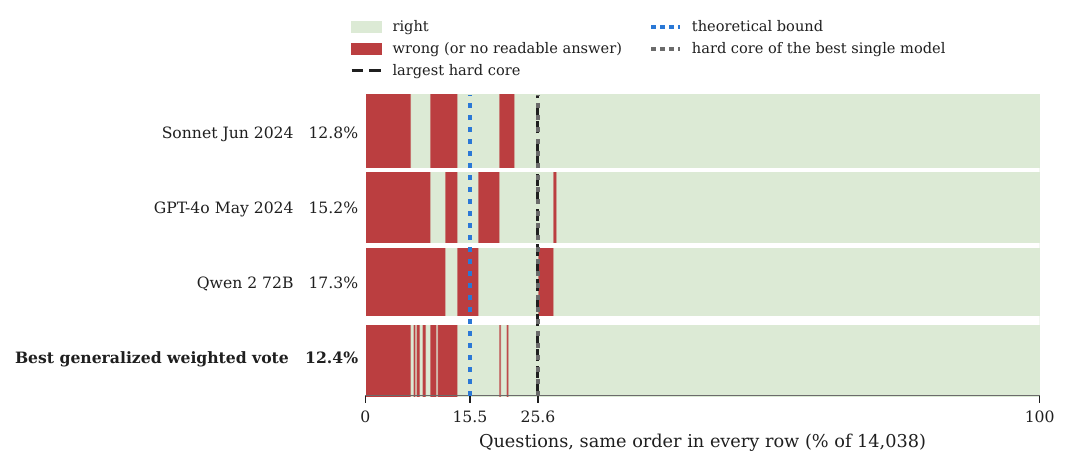}
    \caption{July 2024: Claude 3.5 Sonnet (June 2024), GPT-4o (May 2024) and Qwen~2 72B, at \$6.39.}
  \end{subfigure}\hfill
  \begin{subfigure}[t]{0.49\linewidth}
    \centering
    \includegraphics[width=\linewidth]{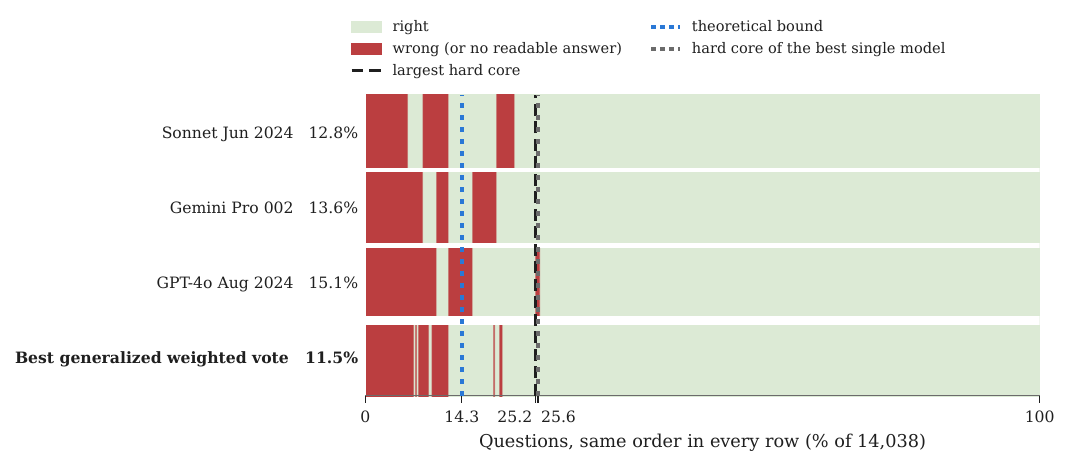}
    \caption{October 2024: Claude 3.5 Sonnet (June 2024), Gemini 1.5 Pro 002 and GPT-4o (August 2024), at \$4.90.}
  \end{subfigure}
  \caption{Variant of the right panel of Figure~\ref{fig:exp-hardcore} for the four earlier market dates. Largest hard core of one group of three models in each market, at the combined price of the group (in dollars per 1{,}000 queries), against the theoretical bound $\frac54\alpha(G)$ of Remark~\ref{rem:gw-group}. The bottom row is the best generalized weighted vote on the three models. The dashed line marks the mass of the hard core, the blue dotted line the theoretical bound, and the gray dotted line the hard core of the best single model.}
  \label{fig:app-thm-cores}
\end{figure}

\paragraph{Hard core.} Figures~\ref{fig:app-top8-cores}
and~\ref{fig:app-thm-cores} show analogous versions of the left and right
panels of Figure~\ref{fig:exp-hardcore}. We again find that groups of near-frontier models have a hard core which is almost as large as the hard core of a single frontier model on its own. Moreover, the measured hard core for the case of 3 models is far larger than what the theoretical bound would imply. 

\begin{figure}[tbp]
  \centering
  \begin{subfigure}[t]{0.49\linewidth}
    \centering
    \includegraphics[width=\linewidth]{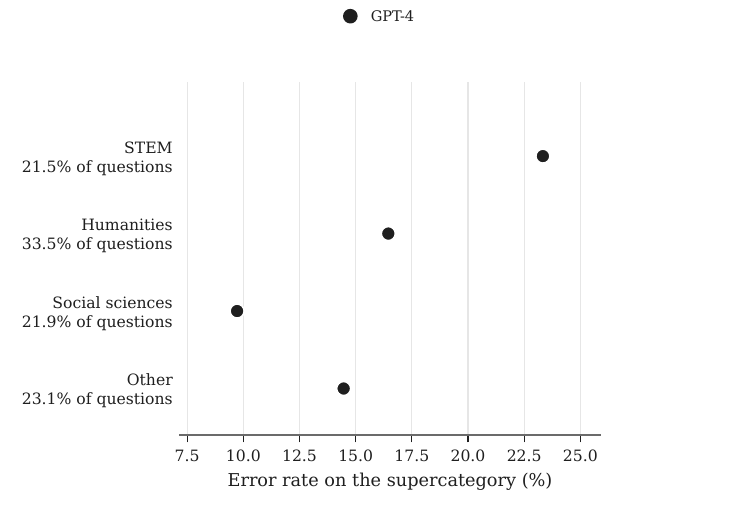}
    \caption{January 2024 (15 commercial models).}
  \end{subfigure}\hfill
  \begin{subfigure}[t]{0.49\linewidth}
    \centering
    \includegraphics[width=\linewidth]{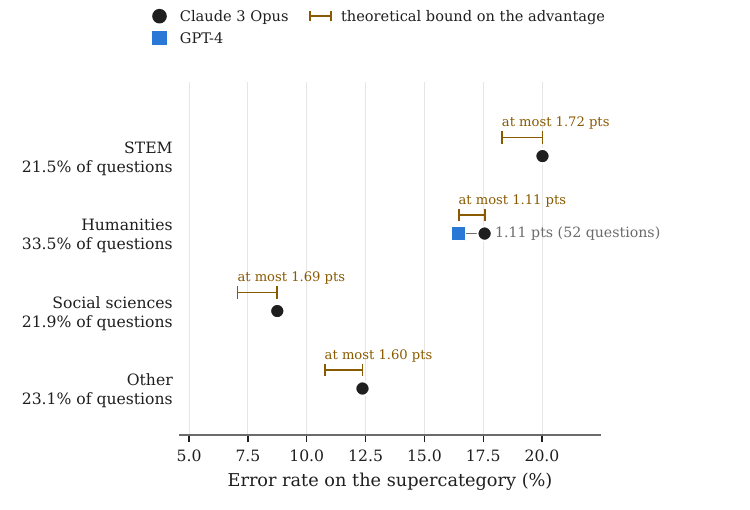}
    \caption{April 2024 (29 commercial models).}
  \end{subfigure}

  \vspace{0.8em}

  \begin{subfigure}[t]{0.49\linewidth}
    \centering
    \includegraphics[width=\linewidth]{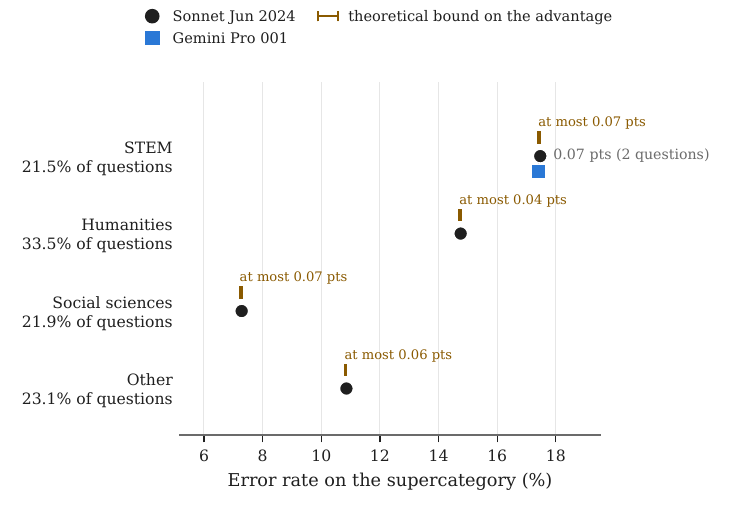}
    \caption{July 2024 (46 commercial models).}
  \end{subfigure}\hfill
  \begin{subfigure}[t]{0.49\linewidth}
    \centering
    \includegraphics[width=\linewidth]{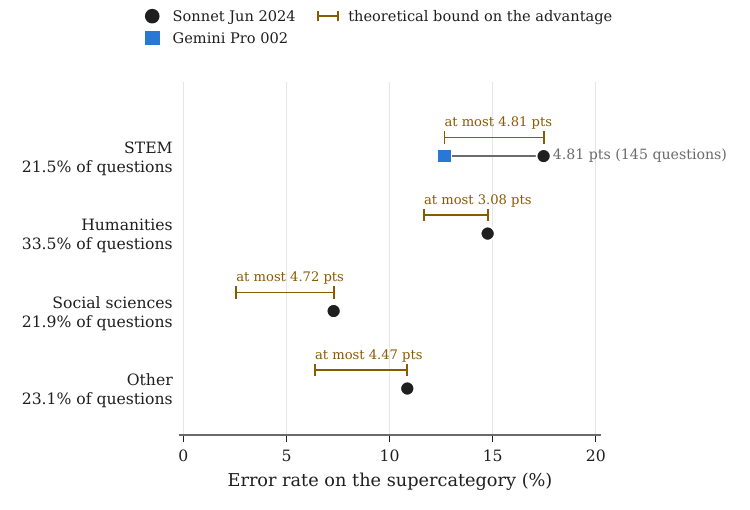}
    \caption{October 2024 (43 commercial models).}
  \end{subfigure}
  \caption{Variant of Figure~\ref{fig:exp-specialization}(a) for the four earlier market dates. Specialization by supercategory at a budget equal to the price of the most expensive model. The bracket marks the bound of Proposition~\ref{prop:specialists} on the advantage in each supercategory. In January 2024 the gap of the supercategory router is zero, so no bracket is drawn. The bound is attained on humanities in April 2024 and on STEM in July and October 2024, where only one supercategory has a better model than the best model overall.}
  \label{fig:app-supercategories}
\end{figure}

\begin{figure}[tbp]
  \centering
  \begin{subfigure}[t]{0.49\linewidth}
    \centering
    \includegraphics[width=\linewidth]{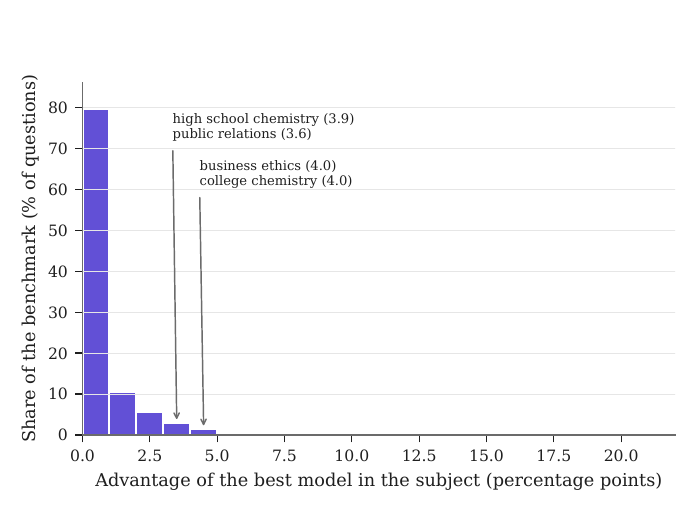}
    \caption{January 2024 (15 commercial models).}
  \end{subfigure}\hfill
  \begin{subfigure}[t]{0.49\linewidth}
    \centering
    \includegraphics[width=\linewidth]{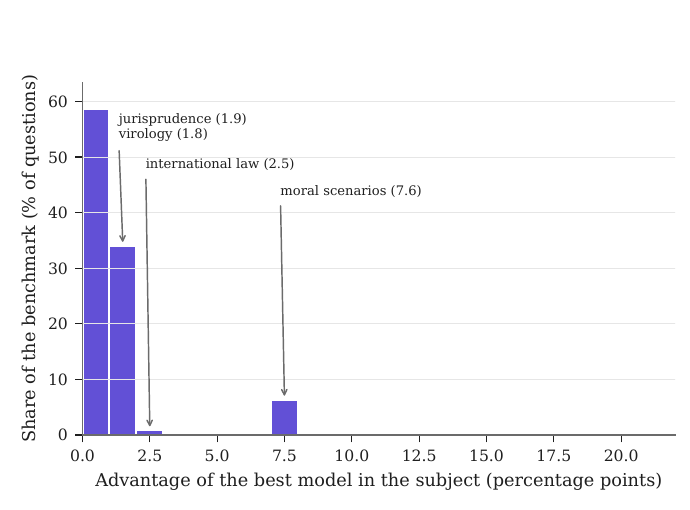}
    \caption{April 2024 (29 commercial models).}
  \end{subfigure}

  \vspace{0.8em}

  \begin{subfigure}[t]{0.49\linewidth}
    \centering
    \includegraphics[width=\linewidth]{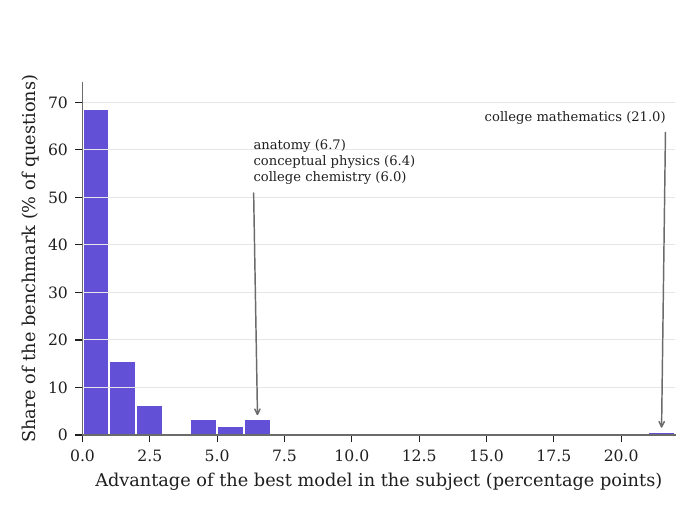}
    \caption{July 2024 (46 commercial models).}
  \end{subfigure}\hfill
  \begin{subfigure}[t]{0.49\linewidth}
    \centering
    \includegraphics[width=\linewidth]{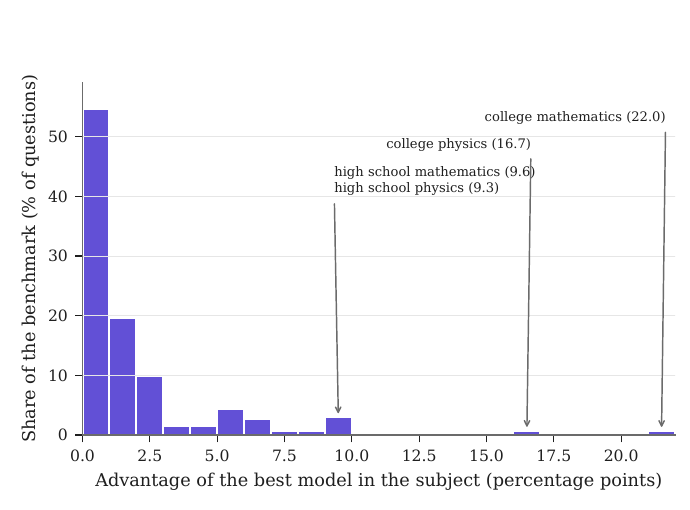}
    \caption{October 2024 (43 commercial models).}
  \end{subfigure}
  \caption{Variant of Figure~\ref{fig:exp-specialization}(b) for the four earlier market dates. Histogram over the 57 subjects of the advantage of the best model in each subject over the best model overall, with each subject weighted by its share of the queries, at a budget equal to the price of the most expensive model.}
  \label{fig:app-subjects}
\end{figure}

\paragraph{Specialization.} Figures~\ref{fig:app-supercategories}
and~\ref{fig:app-subjects} show analogous versions of
Figure~\ref{fig:exp-specialization}(a) and~(b). We again find that on most types of questions, the best model overall performs as well as the best model for that type of question. That being said, in April 2024, there is a slightly greater gap for humanities than in January 2025. Additionally, a few of the subjects with larger advantages in April 2024 were non-STEM, and two of the subjects with the largest advantages in January 2024 are also non-STEM.

\clearpage

\end{document}